\pdfoutput=1
\documentclass{article}
\usepackage{microtype,graphicx,subcaption,booktabs}
\usepackage{xurl}
\pdftrailerid{}
\usepackage[hyperfootnotes=false,pdfauthor={Yuyang Wu},pdftitle={The Price of Switching and Adaptation in Sequential Predictive Audits}]{hyperref}

\usepackage[preprint]{icml2027}
\hypersetup{pdfsubject={Preprint}}
\usepackage{amsmath,amssymb,mathtools,amsthm,algorithm,algorithmic}
\usepackage{array,tabularx,xcolor,accsupp}
\newtheorem{theorem}{Theorem}
\newtheorem{lemma}{Lemma}
\newtheorem*{ratelemma}{Lemma (Monotonicity of the optimized score)}
\newtheorem{corollary}{Corollary}
\newtheorem{proposition}{Proposition}
\theoremstyle{remark}
\newtheorem*{remark}{Remark}
\newcommand{\E}{\mathbb E}
\newcommand{\Prob}{\mathbb P}
\newcommand{\HH}{\mathcal H}
\newcommand{\OO}{\mathcal O}
\newcommand{\risk}{\mathcal R}
\newcommand{\ip}[2]{\langle #1,#2\rangle}
\newcommand{\ind}{\mathbf 1}
\newcommand{\dd}{\mathrm d}
\newcommand{\Be}{\operatorname{Bern}}
\newcommand{\TV}{\operatorname{TV}}
\newcommand{\step}{\operatorname{step}}
\newcommand{\Zg}{Z_g}
\newcommand{\Yt}{Y_t^{(q)}}
\newcommand{\pos}[1]{[#1]_+}
\newcommand{\floor}[1]{\left\lfloor #1\right\rfloor}
\newcommand{\ceil}[1]{\left\lceil #1\right\rceil}
\newcommand{\Rtil}{\widetilde R}

\newcommand{\lstar}{\ell_t^*}
\newcommand{\etal}{\eta_g}
\newcommand{\etaf}{\eta_f}
\newcommand{\yef}{y_{\mathrm{eff}}}
\newcommand{\Vef}{V_{\mathrm{eff}}}

\newcommand{\mainresult}[2]{\lowercase{\refstepcounter{#1}}\label{#2}}
\makeatletter
\newcommand{\result}[3]{\par\medskip\noindent\mainresult{#1}{#2}%
  \textbf{#1~\@currentlabel} \emph{(#3).}\enspace\ignorespaces}
\makeatother
\newcommand{\framednote}[1]{\par\medskip\noindent\begingroup\setlength{\fboxsep}{6pt}%
\fbox{\begin{minipage}{\dimexpr\linewidth-2\fboxsep-2\fboxrule\relax}#1\end{minipage}}\endgroup\par\medskip}
\allowdisplaybreaks[2]
\newcommand{\ev}[1]{\csname ev@#1\endcsname}
\newcommand{\scicell}[2]{\makebox[5.9em][l]{\BeginAccSupp{method=escape,ActualText={#1e#2}}$#1\times10^{#2}$\EndAccSupp{}}}
\expandafter\def\csname ev@survv43\endcsname{5.65\times 10^{-14}}
\expandafter\def\csname ev@reduction\endcsname{42.50}
\expandafter\def\csname ev@starred\endcsname{28.14}
\expandafter\def\csname ev@saving\endcsname{24{,}047}
\expandafter\def\csname ev@nwin\endcsname{2{,}048}
\expandafter\def\csname ev@winboot\endcsname{50{,}000}
\expandafter\def\csname ev@passes\endcsname{1{,}939}
\expandafter\def\csname ev@width\endcsname{26{,}785}
\expandafter\def\csname ev@cutoff\endcsname{1{,}434}
\expandafter\def\csname ev@wK\endcsname{27}
\expandafter\def\csname ev@wseed\endcsname{20270104}
\expandafter\def\csname ev@aligned\endcsname{47{,}338}
\expandafter\def\csname ev@alignment\endcsname{100}
\expandafter\def\csname ev@wins\endcsname{10}
\expandafter\def\csname ev@kernel\endcsname{192}
\expandafter\def\csname ev@speed\endcsname{5.88}
\expandafter\def\csname ev@nplans\endcsname{3{,}008}
\expandafter\def\csname ev@nscale\endcsname{512}
\expandafter\def\csname ev@nboot\endcsname{10{,}000}
\expandafter\def\csname ev@early\endcsname{358}
\expandafter\def\csname ev@reached\endcsname{154}
\expandafter\def\csname ev@extraexhaustion\endcsname{2{,}192}
\expandafter\def\csname ev@extrawait\endcsname{-251}
\expandafter\def\csname ev@heldDepleted\endcsname{252}
\expandafter\def\csname ev@heldsave\endcsname{971}
\expandafter\def\csname ev@commonsave\endcsname{253}
\expandafter\def\csname ev@histories\endcsname{256}
\expandafter\def\csname ev@futures\endcsname{32}
\expandafter\def\csname ev@nnull\endcsname{4{,}096}
\expandafter\def\csname ev@panel\endcsname{4{,}194{,}304}
\expandafter\def\csname ev@alarms\endcsname{47{,}338}
\expandafter\def\csname ev@decisions\endcsname{577{,}536}
\expandafter\def\csname ev@exhausted\endcsname{12{,}288}
\expandafter\def\csname ev@grid\endcsname{-0.256}
\expandafter\def\csname ev@ds0\endcsname{0.530}
\expandafter\def\csname ev@ds1\endcsname{1.001}
\expandafter\def\csname ev@r10lift\endcsname{+14.89}
\expandafter\def\csname ev@i10lift\endcsname{+14.03}
\expandafter\def\csname ev@trialsA\endcsname{4{,}096}
\expandafter\def\csname ev@trialsB\endcsname{1{,}024}
\expandafter\def\csname ev@horizonB\endcsname{32{,}768}
\expandafter\def\csname ev@diagB\endcsname{16{,}384}
\expandafter\def\csname ev@adjSlope\endcsname{-4.000}
\expandafter\def\csname ev@outcomes\endcsname{16}
\expandafter\def\csname ev@seedA\endcsname{602027}
\expandafter\def\csname ev@dictA\endcsname{4{,}096}
\expandafter\def\csname ev@rowsA\endcsname{96}
\expandafter\def\csname ev@prefixA\endcsname{96}
\expandafter\def\csname ev@drawsA\endcsname{4{,}096}
\expandafter\def\csname ev@seedB\endcsname{620064}
\expandafter\def\csname ev@seedC\endcsname{602019}
\expandafter\def\csname ev@intervals\endcsname{819}
\expandafter\def\csname ev@runsControl\endcsname{1024}
\expandafter\def\csname ev@gapControl\endcsname{0.09}
\expandafter\def\csname ev@holdTime\endcsname{10{,}000}
\expandafter\def\csname ev@qACS\endcsname{10}
\expandafter\def\csname ev@bootACS\endcsname{10{,}000}
\expandafter\def\csname ev@seedACS\endcsname{20270104}
\expandafter\def\csname ev@controlEnd\endcsname{65{,}536}
\expandafter\def\csname ev@nominalCI\endcsname{95}
\expandafter\def\csname ev@expB\endcsname{16}
\expandafter\def\csname ev@controlSpan\endcsname{64}
\expandafter\def\csname ev@postLift\endcsname{+12.97}
\expandafter\def\csname ev@waitGain\endcsname{-75.13}
\expandafter\def\csname ev@crossXLeft\endcsname{9.71}
\expandafter\def\csname ev@clockedLeft\endcsname{183{,}581}
\expandafter\def\csname ev@ordinaryLeft\endcsname{309{,}115}
\expandafter\def\csname ev@crossXRight\endcsname{16}
\expandafter\def\csname ev@clockedRight\endcsname{183{,}378}
\expandafter\def\csname ev@ordinaryRight\endcsname{172{,}387}
\expandafter\def\csname ev@noiseEnd\endcsname{1{,}280}
\expandafter\def\csname ev@freshN\endcsname{512}
\expandafter\def\csname ev@noiseRatio\endcsname{7.51}
\expandafter\def\csname ev@sharedD\endcsname{215{,}391}
\expandafter\def\csname ev@sumD\endcsname{1{,}285{,}144}
\expandafter\def\csname ev@longer\endcsname{56.6}
\expandafter\def\csname ev@survShare\endcsname{0.852}
\expandafter\def\csname ev@survSame\endcsname{0.664}
\expandafter\def\csname ev@noiseStart\endcsname{1.26}
\expandafter\def\csname ev@phaseRuns\endcsname{32{,}272{,}542}
\expandafter\def\csname ev@phaseN\endcsname{4{,}096}
\expandafter\def\csname ev@phaseLast\endcsname{368}
\expandafter\def\csname ev@phaseLevel\endcsname{224}
\expandafter\def\csname ev@freshLow\endcsname{0.93}
\expandafter\def\csname ev@freshHigh\endcsname{1.05}
\expandafter\def\csname ev@freeRatio\endcsname{9}

\icmltitlerunning{The Price of Switching and Adaptation in Sequential Predictive Audits}
\begin{document}
\twocolumn[
\icmltitle{The Price of Switching and Adaptation in Sequential Predictive Audits}
\begin{icmlauthorlist}
\icmlauthor{Yuyang Wu}{shu}
\end{icmlauthorlist}
\icmlaffiliation{shu}{Shanghai University, Shanghai, China}
\icmlcorrespondingauthor{Yuyang Wu}{1946929704@shu.edu.cn}
\icmlkeywords{sequential change detection, predictive audits, tracking, minimax delay}
\vskip 0.3in
]
\printAffiliationsAndNotice{}
\raggedbottom
\begin{abstract}
How fast an audit can detect a change depends on two quantities. How long can a legal null imitate the changed stream? How much of the required waiting time can fall on the rare histories that survive without an alarm? We answer both questions for audits that compare free predictions with predictions using paid information. Even with full feedback, a mean false-alarm constraint permits a square-root cost for switches among free predictors, while switches among paid predictors cost linearly. Protecting every deadline restores a linear cost on both sides. We give matching delay bounds across purchase budgets, identify when randomization is essential, and determine how the smallest target gain controls the price of adaptation. With independent rows we also quantify how far statistical identifiability can precede useful detection.
\end{abstract}

\section{Introduction}
A service can order an extra measurement for each prediction. During an audit it buys some measurements to learn whether the improvement in prediction justifies the expense. Would collecting occupation and education improve income prediction enough to justify asking everyone? A false alarm could commit the service to buying measurements it does not need.

Suppose a cheap predictor always performs just as well as the best paid one. Its identity can rotate. Each time it changes, the auditor must work out which cheap predictor can explain away the apparent gain. While that search continues, a stream of legitimate observations can look like evidence for buying the measurement.

A long average run length (ARL) before a false alarm can hide early stops on almost every such stream. Long waits on a few surviving histories can sustain the average.

\paragraph{Why the two sides differ.}
Imagine buying every measurement during evaluation. Now both families reveal all their losses. Give them equally many predictors and equally many chances to switch. Should a switch cost the same number of observations on either side?

Under the null, a free \emph{witness} explains why the measurement is unnecessary. After a change, a paid \emph{winner} certifies its advantage. Hiding the witness makes many nulls resemble one change. Hiding the winner makes many changes resemble one null. Only the first comparison lets the audit use long waits on rare null histories to pay for fast detection.

Theorem~\ref{thm:main} quantifies the difference. Before saturation, quadrupling the allowed number of runs doubles the free contribution to the ARL delay rate and quadruples the paid contribution. We obtain both rates with one detector that learns most from blocks that can move it toward an alarm.

\paragraph{How fast can the audit detect a gain?}
Four questions connect detection speed to the information available and the protection against false alarms.

\emph{What does switching cost?} Under ARL the free cost grows as a square root and the paid cost grows linearly. Protecting every deadline makes both linear (Theorem~\ref{thm:main}). The saving forces exponentially small early survival on some nulls (Corollary~\ref{cor:collapse}).

\emph{What if the gain is unknown?} A weak change may arrive on the few histories still waiting. Raising the smallest target gain lets survivors wait longer and can reduce the price of adaptation to a constant (Theorem~\ref{thm:adapt}).

\emph{How can a detector keep the saving?} At full feedback and fixed gap, deterministic policies pay the Deadline rate (Theorem~\ref{thm:det}). Even with random stopping, retaining full updates regardless of their influence on stopping can lose the saving (Proposition~\ref{prop:fixed}(b)).

\emph{Can independent rows replace a switch bound?} With two free rules and one paid rule, order $\log(1/d)$ rows per block separate the hypotheses at gap $d$. Yet delay can approach the full horizon even at $d^{-2+\eta}$ rows for fixed $\eta\in(0,2)$ (Theorem~\ref{thm:sampling}).

\clearpage
\section{Setup and Asymmetric Switching Frontier}\label{sec:setup}
\paragraph{Observation and risk.}
In block $t$, a conditional law given public history $\HH_{t-1}$ generates $L$ rows of losses in $[0,1]$. Write $A_t(h)$ for rule $h$'s block average and $\risk_t(h)=\E_{t-1} A_t(h)$ for its conditional risk. The auditor sees all losses for $m$ free rules $f_i$. It can buy up to $q$ distinct rows, $1\le q\le L$, each revealing all $H$ paid losses $g_j$. Purchases can respond to earlier reveals. Later data can respond to all public actions and draws.

Let $F_t$ and $P_t$ be the minimum free and paid risks. The gain is $(F_t-P_t)_+$. Fix $0\le b\le1/4$ and $0<d\le1/4$.
A null has gain at most $b$ and a predictable free minimizer switching at most $K$ times. A change at deterministic $\nu$ has a legal null prefix, then gain at least $b+d$ and a predictable paid minimizer switching at most $J$ times thereafter. Only the indicated side needs a path in each phase.

\paragraph{Concentration class.}
A centered variable $X$ has proxy $\sigma^2$ if $\log\E_{t-1}e^{uX}\le u^2\sigma^2/2$ for all real $u$. Let $Y_{t,j}^{(q)}$ average paid losses on an independent uniform $q$-subset. We require centered $A_t(f_i)-Y_{t,j}^{(q)}$ to have proxy $4/q$ throughout and centered free averages to have proxy $1/L$ after change. These requirements allow dependence. Uniform sampling realizes the stated contrast with the right conditional mean.

\paragraph{False-alarm contract.}
For $A\ge2$ and $r\in[0,\infty]$, policies in $\Pi_{r,q}(A)$ satisfy on each null, for every integer $n\ge1$,
\[
 \E_\infty\tau\ge A,\qquad
 \Prob_\infty(\tau>n)\ge e^{-r}(1-n/A)_+ .
\]
We call $r=0$ \emph{Deadline} and $r=\infty$ \emph{ARL}. The first changed block counts in Lorden's delay \citep{lorden1971procedures},
\[
 D(\pi)=\sup_{\nu,P}\operatorname*{ess\,sup}_{P}
 \E_P[(\tau-\nu+1)_+\mid\HH_{\nu-1}],
\]
over changed laws $P$. Write $D^*_{r,q}=\inf_{\pi\in\Pi_{r,q}(A)}D(\pi)$.

\paragraph{Notation roadmap.}
Delay combines a baseline cost $v$, uncertainty $W_r(y)$ about the free witness and uncertainty $z$ about the paid winner. Measure time in units of $\Delta=qd^2$ per block. Write $x=A\Delta$, $v=\log(1+x)$ and $s=K+1$. The free and paid path complexities are
\[
 y=(q/L)s\log m,\qquad z=(J+1)\log H.
\]
Observing all $L$ free rows discounts $y$ by $q/L$. Thus
\begin{align*}
 W_r(y)&=\max\{\sqrt y,\min(x,y)/(1+r)\},\\
 M_r(y)&=\min\{x,v+z+W_r(y)\}.
\end{align*}

For $x\ge y\ge1$, raising $r$ reduces only the free term, until $1+r$ reaches $\sqrt y$.

\paragraph{Lower-bound conditions.}
The same dictionaries must realize the binary experiments in Appendix~\ref{sec:model}, with no extra information about hidden labels. For each nonsingleton size $M$ write $a_M=(1-M^{-1/3})^{-1}$. Require $a_Md\le1/4$ and, on the respective sides,
\[
 La_m^2d^2\le\tfrac{\log m}{16},\qquad
 qa_H^2d^2\le\tfrac{\log H}{4}.
\]
Singletons incur no such restriction. The observation kernels may reveal the public actions and losses but cannot leak a hidden winner through other channels.

\result{Theorem}{thm:main}{Asymmetric switching frontier}
For every purchase budget and contract, set $B_r(d)=1\vee[M_r(y)/\Delta]$. Then
\[
 \boxed{\qquad B_r(d)/400\le D^*_{r,q}\le 200 B_r(d).\qquad}
\]
The lower bound allows adaptive purchases and uses only changes with tied free risks. The upper bound uses uniform purchases and $O(m+H)$ state, without the lower-bound conditions. At full feedback the bounds still hold when all centered column averages have proxy $1/L$ on both sides.

\framednote{\centering\textbf{The price of switching}\par
\smallskip
\begin{tabular*}{\linewidth}{@{\extracolsep{\fill}}lcc@{}}
\toprule
Contract & Free witness & Paid winner\\\midrule
ARL & $\sqrt y$ & $z$\\
Intermediate & $\sqrt y\vee y/(1+r)$ & $z$\\
Deadline & $y$ & $z$\\\bottomrule
\end{tabular*}\par\smallskip
\raggedright\small Contributions for $x\ge y\ge1$. Add $v$, cap at $x$, divide by $\Delta$ and allow at least one block.}

\mainresult{Corollary}{cor:collapse}%
\paragraph{Corollary~\thecorollary.} \emph{Necessary exponential survival collapse.}
Assume free richness and locality. Even without the contract, if $x\ge y\ge49$ and tied-free delay is at most $c_0\sqrt y/\Delta$ for fixed $c_0>0$, then at
\[
 n=\left\lfloor\frac{s\log m}{150Ld^2}\right\rfloor\le A/150
\]
the worst null survival satisfies
\[
 \inf_{P_\infty}\Prob_\infty(\tau>n)
 \le 1\wedge\big(e^{1-\sqrt y/(150c_0)}+e^{-Ly/(6q)}\big).
\]
At $q=L$, the horizon depends on the free budget even though the detector sees both families in full. For fixed $c_0$ and growing $y$, survival decays exponentially in $\sqrt y$ or faster on the least protected streams.

The deadline contract would require survival at least $149/150$ at the same time. This gives a direct test of whether a fast audit can meet a proposed service requirement.

\clearpage
\section{Why the Lower Bounds Differ}\label{sec:why}
Imagine observing a column that wins by chance, then another, and so on. Until enough evidence accumulates about the current winner, the same observations can also come from a succession of genuinely better columns. We build this ambiguity once and change which family contains the winner. The direction of the comparison determines which false-alarm constraint matters.

\paragraph{A balanced hidden winner.}
Start with a uniform label among $M$ columns. Let $p$ be its posterior just before a block. Given label $j$, draw independent bits with means
\[
 \mu_{ji}=\tfrac12+d\,\frac{p_i-\ind\{i=j\}}{1-p_i}.
\]
Column $j$ has mean $1/2-d$. Raising the others by just enough makes $\sum_jp_j\mu_{ji}=1/2$ for \emph{each} column. After the block, update by Bayes. If the largest posterior exceeds $M^{-1/3}$, request an independent uniform successor and reset the posterior. The threshold keeps denominators away from zero.

Compare this public mixture $Q$ to a list of $k$ labels drawn in advance. A fixed list uses at most $k-1$ switches, keeping its last winner when no successor remains. Averaging the lists reproduces $Q$ through the first unfilled request. No choice of which losses to buy can distinguish the two experiments before that point.

\paragraph{How long does a list last?}
Let $V(p)=M\sum_i p_i^2$ measure concentration. A request spends at least $\omega=(\log M)/3$ in $\log V$, since the posterior before reset has $V>M^{1/3}$ and resets to one. Denote the number of requests through $t$ by $N_t$. Appendix~\ref{sec:lower} bounds the one-block expected growth factor of $V$ before reset by $e^\gamma$, with
\[
 \gamma\le25Ld^2\ \text{(free)},\qquad
 \gamma\le(128/3)qd^2\ \text{(paid)}.
\]
Only two coordinates differ between label laws. Keeping the posterior weights in their pairwise comparison cancels the large inverse factors $1/(1-p_i)^2$ in aggregate, as shown in \eqref{eq:cancel}. Each purchased row adds at most one row of information even for adaptive choices. Padding unused purchases bounds the likelihood without revealing extra data.

The process $V(p_{t+1})e^{\omega N_t-\gamma t}$ is a nonnegative supermartingale. Thus at bounded stopping times $T$ and deterministic horizons $n$,
\[
 \omega\E_QN_T\le\gamma\E_QT,\qquad
 \Prob_Q(N_n\ge k)\le e^{\gamma n-k\omega}.
\]

The first inequality prices requests in expected time. The second controls the chance of exhausting a list early.

\paragraph{Paid lists are changes.}
Set free means to $1/2+b$ and hide the paid winner. The mixture is a null. Every fixed list with $J+1$ entries is a change. Restart the mixture in successive windows of length $n<A$. By ARL, some window has conditional alarm probability at most $n/A$ given survival to its start, or summing the geometric survival bound would give mean below $A$.

Start a paid list there. Stop the comparison at the alarm, exhaustion or the window end. Its expected duration is at most the changed delay $D$. With $n$ of order $\min(x,z)/\Delta$, the small alarm probability forces the comparison to reach the end or consume the list. The first event costs time directly, the second costs time by the stopped request bound. Together they give $\min(x,z)\le160\Delta D$.

\paragraph{Free lists are nulls.}
Now set the paid mean to $1/2-b-d$ and hide the free winner. Each fixed list of length $s$ gives gain $b$, while the mixture gives $b+d$. Under $Q$, the conditional delay bound from each surviving history implies survival at most $e^{1-(n+1)/D}$. At $n=\floor{y/(150\Delta)}$, early exhaustion costs probability at most $e^{-Ly/(6q)}\le e^{-y/6}$. This proves the survival comparison behind Corollary~\ref{cor:collapse}.

To use the mean, switch each null to a common tied reference null at exhaustion or $n$, whichever comes first. This splice preserves its last witness. The expected time spent before the splice is at most $D$. On survival, a reference change alarms within $u=\floor{2D}$ blocks with probability at least half. Its likelihood second moment is at most $e^{4u\Delta}$, so Cauchy--Schwarz bounds the reference null's residual mean by $4u e^{4u\Delta}$. Consequently
\[
 A\le D+4u e^{4u\Delta}\big(e^{1-(n+1)/D}+e^{-y/6}\big).
\]

The same likelihood calculation without the hidden list gives $A\le4ue^{4u\Delta}$, hence $v\le16D\Delta$. This accounts for the baseline detection cost even when neither predictor can switch. The additional cost depends on how much null probability reaches the splice.

\framednote{\textbf{Stopped-splice balance.} For $D\ll A$, rare survivors must carry the null mean. The residual growth and survival decay balance at the critical order
\[
 u\Delta\asymp n/u \quad\Longrightarrow\quad u\Delta\asymp\sqrt y.
\]
A deadline instead directly limits the survival decay.}

If weak signals cap the conditional residual mean at $FA$, at least order $1/F$ of the histories must survive when $D\ll A$. For a positive minimum signal, we follow the first stage with a weaker gap on the same list of winners to bound how long those survivors can wait (Appendix~\ref{sec:twogaps}).

\clearpage
\section{One Shared Potential and Sensitivity-Matched Learning}\label{sec:detector}
To achieve $\sqrt y$, the detector must conserve its witness budget on blocks that barely affect stopping. Before sampling, $\bar w_t$ caps the proposal rate, and afterward $w_{t,j}$ sets the retained fraction $w_{t,j}/\bar w_t$.

\paragraph{One score for each family.}
On the $M$-simplex use the shifted entropy divergence
\[
 D_M(w,p)=\sum_i(w_i+1/M)\log\frac{w_i+1/M}{p_i+1/M}.
\]
Let $\step(p,l,\eta)$ return the minimizer and minimum of $\ip{w}{l}+D_M(w,p)/\eta$. Index gap scales by $j$ with masses $\pi_j>0$ summing to one and common $\rho_F=\lambda_j/\eta_{f,j}$. Write $A_t,Y_t$ for the free and purchased loss vectors.

\begin{algorithm}[H]
\caption{Shared free state across $N_g$ scales}\label{alg:audit}
\begin{algorithmic}[1]
\STATE Start $p_1,p^g_{1,j}$ uniform and $R_{0,j}=0$.
\FOR{each block $t$ before alarm}
\STATE Set $\bar w_t=H^+/(C+H^+)$ before sampling, with
\[
 H^+=\sum_j(\pi_j+R_{t-1,j})e^{\lambda_j(1-b)-\psi_j}.
\]
\STATE Buy one uniform $q$-subset for all scales.
\FOR{each scale $j$}
\STATE $(\widehat p_{t,j},a_{t,j})=\step(p_t,A_t,\eta_{f,j}\bar w_t)$
\STATE $(p^g_{t+1,j},c_{t,j})=\step(p^g_{t,j},Y_t,\eta_{g,j})$
\STATE $\ell_{t,j}=\lambda_j(a_{t,j}-c_{t,j}-b)-\psi_j$
\STATE $\Rtil_{t,j}=(\pi_j+R_{t-1,j})\exp(\ell_{t,j})$
\ENDFOR
\STATE Set $\Rtil_t=\sum_j\Rtil_{t,j}$ and compute
\[
 \Phi_t=\log(C+\Rtil_t),\qquad w_{t,j}=\Rtil_{t,j}e^{-\Phi_t}.
\]
\STATE Share the update
\[
 p_{t+1}=p_t+\sum_j\frac{w_{t,j}}{\bar w_t}(\widehat p_{t,j}-p_t).
\]
\STATE Apply the stopping and retention rule below.
\ENDFOR
\end{algorithmic}
\end{algorithm}

\paragraph{Stopping and retention.}
For Deadline ($C=0$), keep $R_{t,j}=\Rtil_{t,j}$ and stop when $R_t=\sum_jR_{t,j}\ge Ae^{B_F}$ for a known gap. For ARL ($C>0$), set $R_{t,j}=\Rtil_{t,j}/(1\vee(\Rtil_t/C))$ and continue with fresh probability $e^{-U_t/h}$, where
\[
 U_t=\Phi_t-\log(C+R_t).
\]
Section~\ref{sec:price} adapts the threshold or coin to unknown gaps.

\paragraph{Why the state can be shared.}
Differentiating gives $\partial\Phi_t/\partial\ell_{t,j}=w_{t,j}$. Since $\Rtil_t\le H^+$, the retained fractions sum to at most one. For every free vertex $e_i$, the three-point inequality for each proposal and convexity of $D_m(e_i,\cdot)$ give
\[
 \boxed{\begin{aligned}
 &\eta_{f,j}\bar w_t\,(w_{t,j}/\bar w_t)=\eta_{f,j}w_{t,j},\\
 &\sum_j\lambda_j w_{t,j}(a_{t,j}-A_t(f_i))\\
 &\qquad\le\rho_F[D_m(e_i,p_t)-D_m(e_i,p_{t+1})].
 \end{aligned}}
\]
Summing along a null path costs at most $B_F=\rho_F s d_m$, where $d_m=\log(m+1)$ for $m>1$ and $d_1=0$. There is no multiplier for the number of scales. Accumulating the weighted proposals uses $O(m+(H+1)N_g)$ words.

\paragraph{Known gap.}
Use $\lambda=qd/80$, $\eta_f=12\lambda L/q$, $\eta_g=qd/20$ and $\psi=20\lambda^2/q$. Replace $a_t$ by the true witness loss to get $\ell_t^0$. Replacing $c_t$ instead by the paid winner's observed loss gives $\lstar$. Equation~\eqref{eq:two} gives
\[
 \E_{t-1}e^{\ell_t^0}\le1,\qquad
 \E_{t-1}e^{-\lstar/2}\le e^{-\Delta/320}
\]
on the null and after change, respectively.

For ordinary continuation, convexity and the null moment give
$\E_\infty^\circ\sum_{t\le n}U_t\le B_F+n/C$ on paths forced to continue. Jensen's inequality gives ARL at least $Ch e^{-B_F/h}$. Balancing $h$ against $B_F/h$ gives the square-root cost. For ARL use $h=1\vee(\sqrt y/3)$ and $C=1\vee[(A/h)e^{B_F/h}]$ in the monitoring branch. Appendix~\ref{sec:cal} specifies $C,h$, an initial constant hazard for intermediate protection and the scheduled stop at $\ceil A$ near saturation.

\paragraph{Delay from one negative moment.}
Let $Z_n$ sum a matching scale's exponentiated scores over all suffixes of $n$ changed blocks. Comparing with the paid path costs $B_P\le2z/5$. For $0<\alpha\le1/2$, Jensen's inequality with weights proportional to $e^{k\Delta/160}$ for length $k$ gives
\[
 \E Z_n^{-\alpha}\le
 \left(e^{-B_P}\sum_{k=1}^n e^{k\Delta/160}\right)^{-\alpha}.
\]
Proportional clipping gives $e^{2\sum U_t}\ge\pi_j Z_n/C$. Taking $\alpha=1/(2h)$ therefore bounds survival directly. With $\delta=\Delta/160$ and $T_0=C/\pi_j$, summing this tail bounds the conditional wait by
\[
 1+\frac{\log(1+\delta T_0 e^{B_P})+2h}{\delta}.
\]
The argument needs no independence across overlapping suffixes. See \eqref{eq:window} for the uncapped case.

\clearpage
\section{Adaptation and the Role of Randomization}\label{sec:price}
A null can imitate a strong signal until few histories survive. Detecting a weak change on those histories limits how long the audit can wait to meet the null mean.

\paragraph{One rule for an interval.}
Fix $0\le d_{\min}\le\bar d\le1/4$ with $\bar d>0$. One policy knows $I=[d_{\min},\bar d]\setminus\{0\}$ and covers all of $I$. Its minimax price relative to Theorem~\ref{thm:main} is
\[
 \mathfrak A_r(I)=\inf_{\pi\in\Pi_{r,q}(A)}\sup_{d\in I}
 \frac{D_d(\pi)}{B_r(d)} .
\]
Write $x_-=Aqd_{\min}^2$, $x_{\max}=Aq\bar d^2$, $S=1+\sqrt y+z$, $T=y/S$ and $l=\log(e+T)$. Read $S/0=\infty$.

\result{Theorem}{thm:adapt}{Unified exact adaptation frontier}
Under the richness and locality conditions of Section~\ref{sec:setup} at $\bar d$,
\[
 \begin{aligned}
 &R_I=1\vee\min\left\{A,1+r,\frac{x_{\max}}S,\frac{T}{\log(e+T)},\frac S{x_-}\right\},\\
 &\qquad R_I/4800\le\mathfrak A_r(I)\le24000 R_I .
 \end{aligned}
\]
The upper bound uses concentration alone. Deadline gives constant price on every interval.

\framednote{\textbf{Three ARL phases}\par\smallskip
\small For large $y$, $z=O(\sqrt y)$ and $A,x_{\max}/S\gtrsim T/l$, write $g=\log(e+y)$. Up to constants,\par\smallskip
\begin{tabular*}{\linewidth}{@{\extracolsep{\fill}}llr@{}}
\toprule
& Minimum strength & Price\\\midrule
I & $x_-\lesssim g$ & $\sqrt y/g$\\
II & $g\lesssim x_-\lesssim\sqrt y$ & $\sqrt y/x_-$\\
III & $x_-\gtrsim\sqrt y$ & $\Theta(1)$\\\bottomrule
\end{tabular*}\par\smallskip
Above the last threshold, knowing the gap buys at most a constant factor.}

\paragraph{Two gaps, one list.}
If the ratio is at most $F$ down to arbitrarily small gaps, continuity on finite prefixes bounds the reference null's residual mean by $FA$. For $x_->0$ and $R_I>2$, the null first imitates a change at $x_+=R_I S$, then the weakest target. Keeping the same winner and posterior costs no extra switch. One collision bound covers both stages (Appendix~\ref{sec:twogaps}).

With stage survival bounds $p_\pm$ from \eqref{eq:twotails}, exhaustion bound $p_E$ and final residual bound $B$, we get
\[
 A\le D_++p_+D_-+B(p_+p_-+p_E).
\]
Only first-stage survivors incur the weak-gap delay $D_-$.

\newpage
\paragraph{One state, two continuation rules.}
Use Algorithm~\ref{alg:audit} at $d_j=2^j/\sqrt{Aq}\le\bar d$, $j\ge0$, with masses proportional to $(1+\log 4^j)^{-2}$. For Deadline cross $A$ with $(t+e^{-B_F}R_t)/2$. For the $T/l$ branch with $a=l/2\le r$, set $h=1\vee(B_F/a)$ and $C=1\vee(2Ae^a/h)$. Multiplying continuation by $e^{-1/(2Ae^a)}$ bounds each survivor's conditional mean wait by $1+2Ae^a$.

For the minimum-gap bound with $x_-,r\ge1$, put $n_0=\ceil A-1$, $h_0=1\vee\sqrt y$, $h_E=h_0\vee(2B_F/r)$ and $a=r/2$ if $r\le2h_0$, otherwise $a=0$. Keep one cap $C=Ae^{a+B_F/h_0}$ and continue with probability
\[
 \begin{cases}
 e^{-U_t/h_E-a/n_0}, & t\le n_0,\\
 e^{-U_t/h_0}, & t>n_0 .
 \end{cases}
\]
Only the coin changes after $n_0$ (Appendix~\ref{sec:phases}).

Both continuation rules exploit random stopping. Can a deterministic audit achieve the same saving under an ARL constraint?

\result{Theorem}{thm:det}{Deterministic collapse to Deadline}
Assume binary richness with deterministic observations as in Appendix~\ref{sec:model}. For all finite $K,J$, all $H$ and all $q$, set $N=\ceil{e^{16Ld^2}}$. Under ARL alone,
\[
 \begin{aligned}
 D_{\rm det}^*&\ge\min\{\ceil A,1+sk\},\\
 k&=\max\{\floor{(\log_2 m)/L},\floor{\log_N m}\}.
 \end{aligned}
\]
For $m\ge N$ this gives
\[
 D_{\rm det}^*\gtrsim 1\vee\min\{A,s\log m/(1+Ld^2)\}.
\]
Under locality \eqref{eq:local}, at each fixed $d>0$,
\[
 \boxed{q=L\quad\Longrightarrow\quad D_{\rm det}^*\asymp_d D_{0,L}^*.}
\]

A null can reproduce short deterministic paths by encoding a winning column in each segment. Appendix~\ref{sec:separate} gives both encodings and the obstruction from unvisited rows.

Random stopping alone is insufficient. Even with ordinary cap coins, retaining every full-rate free update can lose the square-root advantage.

\par\medskip\noindent\mainresult{Proposition}{prop:fixed}\textbf{Proposition~\theproposition(b)} \emph{(Fixed retention).}\enspace
Assume binary richness, $H=1$, $K=J=b=0$, fixed $L,q,d$ and $A=(\log m)^3$. Use uniform purchases, uniform initialization, $R_0=0$, full fixed-rate free updates and ordinary cap coins. For arbitrary positive deterministic sequences $(\lambda_m,\psi_m,\eta_m,C_m,h_m)$ constant over time, uniform ARL forces delay $\Omega_L(\log m)$ versus optimal $\Theta_{L,q,d}(\sqrt{\log m})$. See Proposition~\ref{prop:fixed-a} for $C_*$ and Proposition~\ref{prop:rates} for practical rates.

\clearpage
\section{Detection Without a Common Switch Bound}\label{sec:sampling}
The preceding results assume a common upper bound on free switches. Without it, a null can imitate a change for arbitrarily many blocks. Under concentration alone, a data-independent clock is then minimax optimal for $m\ge2$ with binary richness and locality \eqref{eq:local} (Theorem~\ref{thm:unknown}). Can independent observations within each block recover useful detection?

Given the public past, let the $L$ row vectors be i.i.d., allowing dependence within rows. Write $D_{\rm iid}^{*,\cup}$ for minimax delay at fixed $J$ with delay and validity uniform over finite $K$. Assume the binary experiments of Appendix~\ref{sec:iid}.

\result{Theorem}{thm:sampling}{Sampling boundary for every contract}

\paragraph{(a) Two rows and finite budgets.}
For $L=m=2$, $H=1$ and $d\le1/64$, even full feedback gives $D_{\rm iid}^{*,\cup}=A$. For specified finite $K,J$, fixed $L$ and any purchase budget,
\[
 c_L B_r(d)\le D_{\rm iid}^*(K,J)\le200 B_r(d)
\]
for $d\le d_L=1/[64(1+101^{2L})]$, with $c_L>0$ independent of dictionary sizes. One may take $d_2=1/64$.

Independent rows reveal products of means, but two rows can still fail. In our binary construction each row probability is affine in two free risk offsets. Two three-point priors put the smaller offset at or below zero under the null and at least one after change. Yet their moments agree through degree two, so every ordered pair of rows has the same probability (Appendix~\ref{sec:iid}). Freeze draws to obtain i.i.d.\ rows within blocks. Splice each finite null prefix to a reference null and let its length grow as in Section~\ref{sec:why}. A geometric clock of mean $A$ attains equality.

\paragraph{(b) Compact convex hulls.}
Take $q=L$, $H=1$ and the full bounded-loss model with every binary row law and no extra information. Let $\mathcal C_{0,L}$ and $\mathcal C_{1,L}(d)$ be the compact convex hulls of the corresponding binary laws $P^{\otimes L}$. Then
\[
 D_{\rm iid}^{*,\cup}=
 \begin{cases}
 A & \text{at intersection},\\
 \Theta_{L,m,d,b}(\log A) & \text{if disjoint, as } A\to\infty .
 \end{cases}
\]
The separator applies after independent Bernoulli rounding, which preserves all conditional means.

\citet[Cor.~3.9, Prop.~3.10, Thm.~4.6 and Cor.~4.15]{ramdas2026testability} links finite-block separation to pointwise and uniform testing and detection for i.i.d.\ streams. Here laws may vary predictably by block, even under the null.

\newpage
\paragraph{(c) Critical row count.}
In (b) with $m=2$, the first disjoint row count satisfies, uniformly in $b$ as $d\downarrow0$,
\[
 \boxed{L_{\rm critical}(d)=\Theta(\log(1/d)).}
\]
Clearing positive denominators in a rational sign approximation \citep{newman1964rational,beigel1995pp} gives a polynomial separator with one row per factor. The converse uses the intersection of two majorities \citep[Theorem~1.10]{sherstov2013}. See the finite dual certificate in Appendix~\ref{sec:finite-dual}.

Separation guarantees logarithmic delay for fixed hypotheses as $A\to\infty$. The operational question is whether detection becomes useful before the horizon runs out as $d\downarrow0$.

\paragraph{(d) Separation and near-saturation.}
In (c), let $J_0=\ceil{\log_2(4/d)}$. Fix $\eta\in(0,2)$ and $C_\eta>0$. As $d\downarrow0$, uniformly over $b\in[0,1/4]$ and
\[
 \boxed{4(J_0+1)\le L\le C_\eta d^{-2+\eta}},
\]
the hull distance satisfies
\[
 \operatorname{dist}_{\TV}(\mathcal C_{0,L},\mathcal C_{1,L}(d))
 =\exp[-\Theta_\eta(\log^2(1/d))].
\]
Mixtures at distance $\delta_d$ of this order give $D_{\rm iid}^{*,\cup}\ge A/(1+A\delta_d)$. For every fixed $p>0$, uniformly over $2\le A\le d^{-p}$,
\[
 D_{\rm iid}^{*,\cup}=(1-o(1))A .
\]
Near-saturation persists for every fixed polynomial exponent below the single-block statistical scale $L\asymp d^{-2}$.

\paragraph{Tied changes.}
When the changed free risks agree, a product across independent halves estimates squared heterogeneity. For $q=L\ge2$, $m=2$ and $H=1$, Proposition~\ref{prop:tie} gives $I_{\rm tie}=Ld^2\wedge L^2d^4$ and $D^*_{\rm tie}\asymp1\vee[\log(1+AI_{\rm tie})/I_{\rm tie}]$.

\paragraph{Related work.}
\citet{ramdas2026arl} separates ARL, added horizon protection \citep{yakir} and strong e-detectors in a countable model. Here stronger protection raises only the free switching cost.

Moving anomalies \citep{rov} and score-based detection via expert tracking \citep{mp2024} motivate tracking a changing winner. We also track a null witness, weighting expert updates \citep{herbster1998tracking,lz,gk} by their influence on stopping.

Algorithm~\ref{alg:audit} combines Shiryaev--Roberts starts \citep{shiryaev,roberts} with e-detector aggregation \citep{shin2024edetectors,saha2026common} and shares one free state across scales. Appendix~\ref{app:related} gives the full comparison.

\clearpage
\twocolumn[{
\section{How False-Alarm Protection and Adaptation Affect Delay}\label{sec:empirical}
\centering
\includegraphics[width=\textwidth]{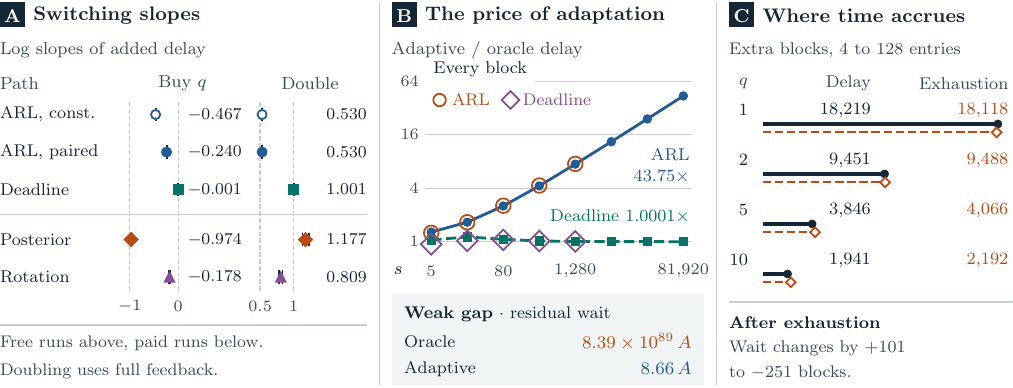}\par
{\captionof{figure}{\textbf{A} Log slopes with paired $\ev{nominalCI}\%$ intervals. \textbf{B} Noise in three blocks (filled) or every block (open). The inset conditions on survival at the largest $s$ in the full sweep. \textbf{C} Added delay (solid) and time to list exhaustion (dashed) on the same $\ev{exhausted}$ posterior paths as A.}\label{fig:scale}}\par\medskip
\captionof{table}{\textbf{Matched changes and rotating-null survival.} Delay saved by Algorithm~\ref{alg:audit} relative to each comparator at $s=\ev{runsControl}$. Brackets give paired $\ev{nominalCI}\%$ intervals where estimated. Windows uses the first-window pass fraction. Its null survival was not measured.}\label{tab:controls}
\small
\begin{tabular*}{\textwidth}{@{\extracolsep{\fill}}llrrr@{}}
\toprule
Method & Comparison & Delay (blocks) & Null survival & Saved (\%)\\\midrule
Algorithm 1 & Predictable proposal & {\boldmath $32{,}534$} & \scicell{5.65}{-14} & --- \\
Fixed, $C_*$ & Common ARL target & $45{,}274$ & \scicell{1.33}{-6} & $28.14\;[27.91,\, 28.36]$ \\
Fixed, same cap & Full retention & $50{,}384$ & \scicell{1.57}{-6} & $35.43$ \\
Post-evidence damped & Full-rate proposal & $53{,}470$ & \scicell{1.32}{-13} & $39.15$ \\
ARL Windows & Disjoint windows & $56{,}581$ & --- & $42.50\;[40.69,\, 44.29]$ \\
\bottomrule
\end{tabular*}\par\medskip
}]
\paragraph{What a long mean can hide.}
On the null in Table~\ref{tab:controls} the witness rotates every $\ev{controlSpan}$ blocks. Algorithm~\ref{alg:audit} has survival $\ev{survv43}$ at block $\ev{controlEnd}$ with $A=10^7$. Deadline requires at least
\[
 1-\ev{controlEnd}/10^7=0.9934464\approx\mathbf{0.9934}.
\]
This comparison illustrates the gap between the two contracts at the end of the rotation. Corollary~\ref{cor:collapse} bounds survival at a different horizon.

\paragraph{Switching costs.}
In Figure~\ref{fig:scale}A the free log slope rises from $\ev{ds0}$ under ARL to $\ev{ds1}$ under Deadline ($L=10$, $m=H=4$, $\ev{nscale}$ paired changes per setting). Only $\ev{reached}/\ev{nscale}$ fixed rotations reached the longest paid list's last label at full feedback. With posterior replacement, extending the list delayed exhaustion by $\ev{extraexhaustion}$ blocks and changed the subsequent wait by $\ev{extrawait}$ blocks (panel C).

\paragraph{The price of covering weak gains.}
At $L=q=\ev{rowsA}$ and $m=\ev{dictA}$ with noise every block, Shared ARL rose from $\ev{noiseStart}$ to $\ev{noiseRatio}$ times Oracle over $s=5$ to $\ev{noiseEnd}$. Deadline stayed within $[\ev{freshLow},\ev{freshHigh}]$ (Table~\ref{tab:freshchange}). In Figure~\ref{fig:scale}B's constant-loss residual experiment, a quarter-gap oracle has zero log drift, leaving survivors waiting far longer than under adaptation.

\paragraph{Where the policy changes.}
Raising the minimum gain changes which continuation rule wins (Figure~\ref{fig:sampling}B). At $x_-=S/R_*\approx\ev{crossXLeft}$, Clocked had the lower worst delay ratio to the frontier ($\ev{clockedLeft}$ vs.\ $\ev{ordinaryLeft}$). At $x_-=\ev{crossXRight}$, Ordinary took over ($\ev{ordinaryRight}$ vs.\ $\ev{clockedRight}$). Its ratio fell to $\ev{phaseLast}$ in phase II and leveled off at $\ev{phaseLevel}$ in III.

\paragraph{What sharing saves.}
At $s=\ev{noiseEnd}$, Shared took $\ev{sharedD}$ blocks versus $\ev{sumD}$ for Separate with the sufficient summed charge. Sharing uses one free vector instead of $\ev{freeRatio}$. The large delay saving depends on calibration. At Shared's cap, uncertified for Separate, mean delays differed by under two blocks, while rotating-null survival at $\floor A$ fell from $\ev{survShare}$ to $\ev{survSame}$. Under Deadline, Shared took $\ev{longer}$ blocks longer.

\paragraph{Matched controls.}
On $\ev{nwin}$ changes with $q=L=H=1$, $m=4$ and $d=\ev{gapControl}$, Algorithm~\ref{alg:audit} saved $\ev{reduction}\%$ over ARL Windows and $\ev{starred}\%$ over Fixed $C_*$ (Table~\ref{tab:controls}).

\paragraph{Delayed onset.}
With $m=1024$, after $\ev{holdTime}$ null blocks the fixed update had depleted the witness in $\ev{heldDepleted}$ of $\ev{histories}$ histories. We retained all histories and saved $\ev{heldsave}$ blocks on average, including $\ev{commonsave}$ at the common cap (Table~\ref{tab:delayed}).

\clearpage
\twocolumn[{
\section{When Independent Rows Help and How Census Alarms Change}\label{sec:replay}
\centering
\includegraphics[width=\textwidth]{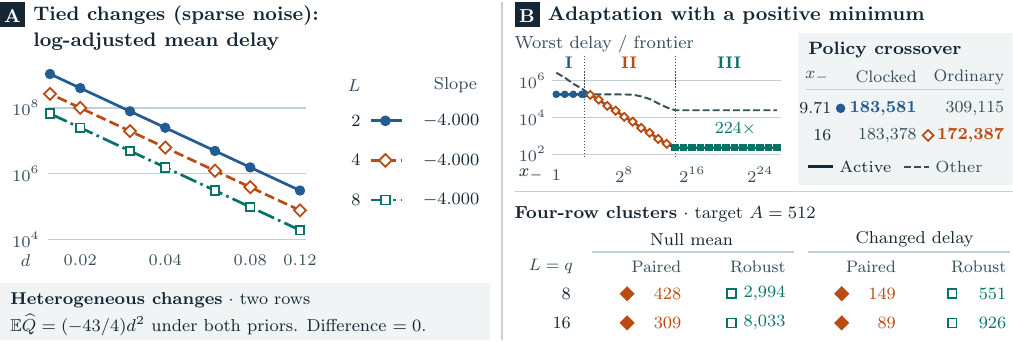}\par
{\captionof{figure}{\textbf{A} Mean delay divided by $\log[1+A(1-e^{-I_{\rm tie}/256})]$ before fitting log slopes. The inset uses the priors in Appendix~\ref{sec:iid}. \textbf{B} Each point gives the largest mean delay relative to $B_\infty(d)$ over a suffix of the $28$ gaps. The solid curve switches from Clocked to Ordinary after $S/R_*$, where $R_*=T/\log(e+T)$. Dotted lines mark $S/R_*$ and $S$. Below, each four-row cluster shares one draw.}\label{fig:sampling}}\par\medskip
\captionof{table}{\textbf{American Community Survey (ACS) replays at $q=\ev{qACS}$.} A refits annually and B keeps the 2019 predictors. Pure uses evidence alone and Half adds an equal-weight clock. Fixed uses $d=0.03$. Second-year alarms count all $\ev{nplans}$ plans. Waits use $N$ common survivors, charging a year for no alarm. Brackets give paired $\ev{nominalCI}\%$ jurisdiction intervals.}\label{tab:acs}
\small
\begin{tabular*}{\textwidth}{@{\extracolsep{\fill}}lllrrrr@{}}
\toprule
Task & Year & Annual comparison & Plans & Frozen & Updated & Lift (pp)\\\midrule
Remote & Annual $2019$ & Update vs. frozen & $3{,}008$ & $0$ & $0$ & $0.00\;[0.00,\, 0.00]$ \\
Remote & Annual $2021$ & Update vs. frozen & $3{,}008$ & $0$ & $448$ & $+14.89\;[6.38,\, 25.53]$ \\
Income & Annual $2019$ & Update vs. frozen & $3{,}008$ & $1{,}262$ & $1{,}536$ & $+9.11\;[2.39,\, 17.62]$ \\
Income & Annual $2021$ & Update vs. frozen & $3{,}008$ & $1{,}228$ & $1{,}650$ & $+14.03\;[5.45,\, 23.87]$ \\
\bottomrule
\end{tabular*}\par\smallskip
\begin{tabular*}{\textwidth}{@{\extracolsep{\fill}}lllrrrrr@{}}
\toprule
Task & Protocol & Clock & Shared & Separate & Fixed & $N$ & Wait, Shared minus Separate\\\midrule
Remote & A & pure & $64$ & $64$ & $448$ & $3{,}008$ & $-1.68\;[-5.05,\, 0.00]$ \\
Remote & A & half & $64$ & $64$ & $448$ & $3{,}008$ & $-1.68\;[-5.03,\, 0.00]$ \\
Remote & B & pure & $0$ & $0$ & $0$ & $3{,}008$ & $0.00\;[0.00,\, 0.00]$ \\
Remote & B & half & $0$ & $0$ & $0$ & $3{,}008$ & $0.00\;[0.00,\, 0.00]$ \\
\addlinespace[3pt]
Income & A & pure & $748$ & $761$ & $707$ & $1{,}426$ & $-12.35\;[-19.75,\, -6.15]$ \\
Income & A & half & $768$ & $765$ & $618$ & $1{,}472$ & $-9.19\;[-13.81,\, -4.91]$ \\
Income & B & pure & $916$ & $951$ & $780$ & $1{,}426$ & $-12.42\;[-18.21,\, -7.25]$ \\
Income & B & half & $932$ & $897$ & $768$ & $1{,}472$ & $-13.27\;[-19.98,\, -7.42]$ \\
\bottomrule
\end{tabular*}\par\medskip
}]
\paragraph{Identifiability and dependence.}
Figure~\ref{fig:sampling}A shows fourth-power scaling for tied changes (Proposition~\ref{prop:tie}), with adjusted slopes of $\ev{adjSlope}$. For heterogeneous changes, delay can approach $A$ even after separation (Theorem~\ref{thm:sampling}(d)).

With four-row clusters, paired calibration misses the ARL target at both full-feedback settings. Robust calibration exceeds it but slows detection.

\paragraph{Annual replays.}
Updating paid predictors raised 2021 alarm rates by $\ev{r10lift}$ and $\ev{i10lift}$~pp on ACS Remote Work and reduced-feature Income, respectively \citep{census,ding2021retiring}.

\paragraph{Continuous monitoring.}
With state carried across years, Shared shortened restricted waits relative to Separate on Income in all four comparisons. All four alarm-rate difference intervals include zero. Remote B had no alarms.

Among $1{,}426$ common survivors on Income B with pure evidence, Shared and Fixed recorded $916$ and $731$ alarms ($\ev{postLift}$~pp, $\ev{waitGain}$ blocks in restricted wait, Table~S12). These retrospective replays measure sensitivity to a calendar boundary with no labeled onset.

\paragraph{Conclusion.}
A mean false-alarm constraint lets an audit learn a switching free witness at square-root cost by concentrating long waits on rare surviving histories. Protecting every deadline removes this advantage. The smallest target gain governs how much survives adaptation. Without a common switch bound, even distinguishable observations can leave detection little faster than a data-independent clock. Choose the deadline and smallest worthwhile gain together.

\clearpage
\section*{Impact Statement}
An alarm can prompt a costly or intrusive expansion of data collection. A long mean time to false alarm can coexist with frequent early alarms on a legitimate stream. Operators should state a deadline risk tolerance, disclose randomization and review consent, subgroup effects and acquisition costs before acting. The Census replays simulate access to existing public records.
\bibliographystyle{icml2027}
\bibliography{references_aligned}
\clearpage
\onecolumn
\appendix
\numberwithin{equation}{section}
% BEGIN APPENDIX A
\section{Observation model and a shared sensitivity detector}\label{sec:model}
\subsection{Histories, uniform purchases and lower experiments}
\noindent\textbf{Proof of Theorem~\ref{thm:main} (upper bound).}
Use Section~\ref{sec:setup} with natural logarithms, integer $L,m,H\ge1$, $1\le q\le L$ and $K,J\ge0$.
Write $A_t(h)=L^{-1}\sum_{u=1}^L\ell_{t,u}(h)$ for losses fixed before purchases,
$\E_{t-1}=\E[\,\cdot\mid\HH_{t-1}]$ and $\OO_t$ for history through purchases.
All actions and revealed draws enter $\HH_t$ after the alarm decision. The initial public law on $\HH_0$ is common.
Use standard Borel spaces with specified kernels continued legally after hypothetical alarms. Predictability means $\HH_{t-1}$-measurability. Constraints hold at feasible histories under every legal policy. Common dictionaries may use public history. Each purchase can use free observations, earlier reveals, history and fresh randomness. Unbought paid losses remain hidden.
For an independent uniform $q$-subset $Q_t$, put $Y_{t,j}^{(q)}=q^{-1}\sum_{u\in Q_t}\ell_{t,u}(g_j)$ and $C_{t,ij}=A_t(f_i)-Y_{t,j}^{(q)}$. Inclusion probability $q/L$ gives $\E_{t-1}Y_{t,j}^{(q)}=\risk_t(g_j)$, potentially lost under adaptive purchases. We implement this uniform experiment.

Write $H_t=\min(F_t,P_t)$ and $G_t=F_t-H_t$. Under the null the exact free witness $i_t^*$ satisfies $\risk_t(f_{i_t^*})=F_t\le\risk_t(g_j)+b$ for every $j$, with at most $K$ switches almost surely. After deterministic change $\nu\ge1$, $F_t\ge P_t+b+d$ and the paid minimizer $j_t^*$ switches at most $J$ times on $[\nu,\infty)$. The concentration requirements are, for all real $u$, all $i,j$, respectively after change and throughout (including prefixes),
\begin{equation}\label{eq:free}
 \log\E_{t-1}\exp\{u(\risk_t(f_i)-A_t(f_i))\}\le u^2/(2L).
\end{equation}
\begin{equation}\label{eq:contrast}
 \log\E_{t-1}\exp\{u(C_{t,ij}-\E_{t-1}C_{t,ij})\}\le 2u^2/q.
\end{equation}
No joint independence is imposed. Boundedness gives common versions for all
real arguments by continuity from rationals. The conditional inequalities
therefore hold at finite predictable arguments too. For later use, a variable in
an interval of length $w$ has centered proxy $w^2/4$. Indeed the second
derivative of its log moment generating function is a tilted variance, bounded
by $w^2/4$ by centering at the midpoint. Integrate twice at zero.
A sum of centered variables with scales $\sigma_i$ has scale at most
$\sum_i\sigma_i$ by H\"older with weights proportional to the scales
(zero scales give zero variables). Independent terms add proxies.

\begin{lemma}[Paired rows]\label{lem:paired}
Conditionally i.i.d.\ rows allow arbitrary within-row dependence. They give
free proxy $1/(4L)$ and contrast proxy $1/(4q)+3/(4L)$. At $q=1$ the
contrast restriction is automatic for all bounded blocks.
\end{lemma}
\begin{proof}
Conditional on $Q_t$, independent purchased row contributions have range length
at most $1/L+1/q$ and the others at most $1/L$. The mean is independent of
$Q_t$ by identical laws. Thus the proxy is
$\tfrac14\{q(1/L+1/q)^2+(L-q)/L^2\} =\tfrac1{4q}+\tfrac3{4L}\le 1/q\le4/q$.
Free averages use $L$ lengths $1/L$. At $q=1$, $C_{t,ij}\in[-1,1]$ already gives proxy one.
\end{proof}
A fair free bit and its paid complement attain the paired proxy as their
contrast variance. At $q=L$, if every centered column average on both
hypotheses has proxy $1/L$, the scale triangle bound gives \eqref{eq:contrast}.
For this symmetric subclass, Section~\ref{sec:sym} verifies membership of
the lower experiments and Sections~\ref{sec:paid-switch}--\ref{sec:invert}
derive the switching bounds and complete the converse.

For $A=A_0\ge2$, $r\in[0,\infty]$ and $\tau\in\{1,2,\ldots,\infty\}$ the contract on every global null is
\begin{equation}\label{eq:contract}
 \E_\infty\tau\ge A,\qquad
 \Prob_\infty(\tau>n)\ge e^{-r}(1-n/A)_+ \quad(n=1,2,\ldots).
\end{equation}
At $r=0$ this adds the fixed-horizon inequality (FHI) to average run length (ARL) control. At $r=\infty$ only ARL remains. Use $D(\pi),D^*_{r,q},s,\Delta,x,y,z,v$ as in Section~\ref{sec:setup}, with $e^{-\infty}=1/(1+\infty)=0$ and
$W_r(\zeta)=\max\{\sqrt{\zeta},\min(x,\zeta)/(1+r)\}$, $M_r(\zeta)=\min\{x,v+z+W_r(\zeta)\}$ for general free complexity $\zeta$.
\par\noindent\textbf{Lower experiments.}\enspace
For necessity assume binary richness. With a constant label, the same
prediction maps can realize the binary experiments below conditionally on
the public history, with separately variable binary losses. Free coordinates
are observed without charge. Paid coordinates are revealed only on purchased
rows. Each lower experiment must admit observation kernels common across
hypotheses. At each reveal the kernel depends only on the public past,
the actions and the losses revealed so far, with no further dependence on
hidden coordinates or latent winners. For Theorem~\ref{thm:det} we also
require a realization with no additional random observations given
$\HH_0$ and the revealed binary prefix.
For $M\ge2$ put $a_M=(1-M^{-1/3})^{-1}$ and impose
\begin{equation}\label{eq:local}
 \begin{aligned}
 a_m d\le1/4,\qquad L a_m^2d^2\le(\log m)/16 &\quad(m\ge2),\\
 a_H d\le1/4,\qquad q a_H^2d^2\le(\log H)/4 &\quad(H\ge2).
 \end{aligned}
\end{equation}
A singleton has no hidden-winner condition. We never evaluate $a_1$.

With tied free risks even on the null prefix of a changed law, Appendix~\ref{sec:lower} supplies the left inequality in
\begin{equation}\label{eq:main}
 B_r(d)/400\le D^*_{r,q}\le200 B_r(d).
\end{equation}
\subsection{Shifted entropy and pathwise comparison}\label{sec:steps}
On $\Delta_M$ let $\mathbf u_i=1/M$, $D_M(w,p)=\sum_i(w_i+\mathbf u_i)\log\frac{w_i+\mathbf u_i}{p_i+\mathbf u_i}$. This is twice relative entropy of $(w+\mathbf u)/2$ to $(p+\mathbf u)/2$, nonnegative by $-\log t\ge1-t$. For $\eta>0$, $\step(p,l,\eta)$ returns the minimizer $p^+$ and value $a$ of $\ip{w}{l}+D_M(w,p)/\eta$ on $\Delta_M$, and returns $(p,\ip{p}{l})$ at zero. Compactness and strict convexity ensure existence and uniqueness. Equal derivatives on positive coordinates and no smaller derivatives elsewhere are necessary and sufficient by convexity. Thus $p_i^+=\pos{\kappa(p_i+\mathbf u_i)e^{-\eta l_i}-\mathbf u_i}$ with $\sum_i p_i^+=1$. The sum increases continuously from zero to infinity, strictly once positive, giving measurability by rational bisection. Sorting activation thresholds solves the piecewise linear equation in $O(M\log M)$ time and linear space. Alternatively test the median, accumulating active affine terms if the sum is low, discarding inactive terms if high. This halves remaining size. Groups of five and a median-of-medians pivot leave $\le7M/10+O(1)$ per strict side. Selection is linear by induction since $1/5+7/10<1$, so summing rounds remains linear.

Put $d_1=0$, $d_M=\log(M+1)$ for $M\ge2$. By negative-log convexity $D_i(p)=D_M(e_i,p)$ is convex, hence $\le d_M$ by vertex values zero and $(1+1/M)\log(M+1)-\log(M+1)/M$.
\begin{lemma}[Damped comparison]\label{lem:path}
For any possibly data-dependent $\xi\in[0,1]$ set $p'=(1-\xi)p+\xi p^+$. Then $\min_i l_i\le a\le\ip p l$ and $\eta\xi(a-l_i)\le D_i(p)-D_i(p')$. Starting each step at the preceding $p'$, the left side sums to at most $(k+1)d_M$ along any path with $k$ internal switches on a finite interval.
\end{lemma}
\begin{proof}
Use feasibility and nonnegativity for the range. For $\phi(w)=\sum_i(w_i+\mathbf u_i)\log(w_i+\mathbf u_i)$ the simplex Bregman divergence is $D_M$. Optimality gives $\eta\ip{p^+-e_i}{l}\le\ip{e_i-p^+}{\nabla\phi(p^+)-\nabla\phi(p)}=D_i(p)-D_i(p^+)-D_M(p^+,p)$. Move the last term left, multiply by $\xi$, use convexity and telescope per run. At zero rate equality holds in the comparison.
\end{proof}
\begin{ratelemma}
For fixed $p,l$, $a(p,l,\eta)\ge a(p,l,\etaf)$ whenever $0\le\eta\le\etaf$.
\end{ratelemma}
\begin{proof}
For positive rates every feasible objective increases by $(1/\eta-1/\etaf)D_M(w,p)\ge0$. Take minima. At zero use feasibility of $p$.
\end{proof}

\subsection{One recursion for one or many scales}
Take $N_g\ge1$ scales $j$ with positive masses $\pi_j$ summing to one, positive rates with common $\rho_F=\lambda_j/\eta_{f,j}$, and offsets $\psi_j$. Initialize uniform $p_1,p^g_{1,j}$, $R_{0,j}=0$ and write $R_t=\sum_jR_{t,j}$. Use $C=0$ for deadlines or $C>0$ for caps. Choose predictable $0<\bar w_t\le1$ bounding total sensitivity, e.g.\ $\bar w_t=H_t^+/(C+H_t^+)$ with $H_t^+=\sum_j(\pi_j+R_{t-1,j})e^{\lambda_j(1-b)-\psi_j}$. On common uniform purchases with $A_t=(A_t(f_i))_i$ and $\Yt=(Y_{t,k}^{(q)})_k$ compute
\begin{equation}\label{eq:algorithm}
 \begin{aligned}
 \eta_{f,j,t}&=\eta_{f,j}\bar w_t,&
 (\widehat p_{t,j},a_{t,j})&=\step(p_t,A_t,\eta_{f,j,t}),\\
 (p^g_{t+1,j},c_{t,j})&=\step(p^g_{t,j},\Yt,\eta_{g,j}),&
 \ell_{t,j}&=\lambda_j(a_{t,j}-c_{t,j}-b)-\psi_j,\\
 \Rtil_{t,j}&=(\pi_j+R_{t-1,j})e^{\ell_{t,j}},&
 \Rtil_t&=\sum_j\Rtil_{t,j},\qquad \Phi_t=\log(C+\Rtil_t).
 \end{aligned}
\end{equation}
Here $\ell_{t,j}$ denotes log evidence. Set
\begin{equation}\label{eq:interp}
 w_{t,j}=\frac{\Rtil_{t,j}}{C+\Rtil_t},\quad
 \xi_{t,j}=\frac{w_{t,j}}{\bar w_t},\qquad
 p_{t+1}=p_t+\sum_j\xi_{t,j}(\widehat p_{t,j}-p_t).
\end{equation}
Score ranges ensure $\Rtil_t\le H_t^+$ and $\sum_jw_{t,j}\le\bar w_t$ for this choice. Deadlines set $\bar w_t=1$, $R_{t,j}=\Rtil_{t,j}$. Otherwise use
\begin{equation}\label{eq:cap}
 G_t^{\rm clip}=\max(1,\Rtil_t/C),\qquad
 R_{t,j}=\Rtil_{t,j}/G_t^{\rm clip},\qquad
 U_t=\log\frac{C+\Rtil_t}{C+R_t}.
\end{equation}
Ordinary continuation has probability $e^{-U_t/h}$, $h\ge1$. Only coins change for a flat phase or extra clock. For one scale suppress $j$, so $\pi_1=1$, $\eta_{f,t}=\etaf\bar w_t$, $\xi_t=w_t/\bar w_t$ and capped $R_t=\min(C,\Rtil_t)$.

\begin{lemma}[Multivariate sensitivity comparison]\label{lem:multi}
For every vertex $e_i$, simultaneously and pathwise,
\begin{equation}\label{eq:multi}
 \sum_j\lambda_j w_{t,j}(a_{t,j}-A_t(f_i))
 \le\rho_F[D_m(e_i,p_t)-D_m(e_i,p_{t+1})].
\end{equation}
\end{lemma}
\begin{proof}
Apply Lemma~\ref{lem:path} to each full proposal, including faces. Multiply the comparison by $\rho_F\xi_{t,j}$ and sum, using $\lambda_j w_{t,j}=\rho_F\eta_{f,j,t}\xi_{t,j}$. Since the coefficients $\xi_{t,j}$ are nonnegative and sum to at most one, convexity gives $(1-\sum_j\xi_{t,j})D_i(p_t)+\sum_j\xi_{t,j}D_i(\widehat p_{t,j})\ge D_i(p_{t+1})$.
\end{proof}
Accumulate $\sum_j\Rtil_{t,j}(\widehat p_{t,j}-p_t)$ before division, using $O(m+HN_g+N_g)$ words and $O((m+H)N_g)$ operations per block excluding predictors and acquisition. Sampling with remaining quota divided by remaining rows gives each subset probability $q!(L-q)!/L!$.

\subsection{Moment signs and constants}\label{sec:moments}
For predictable $p$ set $P=(p+\mathbf u)/2$ and $\Gamma_\eta(p,X)=\max_{w\in\Delta_M}\{\ip w X-D_M(w,p)/\eta\}$. Write $W=(w+\mathbf u)/2$, so $\ip w X=2\ip W X-\ip{\mathbf u}X$. Relaxing the lower bounds on $W$ gives optimizer proportional to $P_i e^{\eta X_i}$ since the gap is $2/\eta$ times relative entropy to these weights. Thus
\begin{equation}\label{eq:gamma}
 \Gamma_{\eta}(p,X)\le-\ip{\mathbf u}{X}
          +\frac2\eta\log\sum_i P_i e^{\eta X_i},\qquad
 a(p,l,\eta)=-\Gamma_{\eta}(p,-l).
\end{equation}
\begin{lemma}[Shared conditional bound]\label{lem:moment}
Let $X_i$ and $V_0-\ip{\mathbf u}X$ be conditionally centered with proxies $\sigma^2$ and $\sigma_0^2$ respectively. For $\eta\ge4\lambda>0$,
\begin{equation}\label{eq:shared}
 \log\E_{t-1}e^{\lambda(V_0+\Gamma_{\eta}(p,X))}
 \le\lambda^2\sigma_0^2+\lambda \eta\sigma^2 .
\end{equation}
\end{lemma}
\begin{proof}
Set $S=\sum_i P_i e^{\eta X_i}$. Conditional Cauchy--Schwarz bounds the expectation by
\[
 (\E_{t-1}e^{2\lambda(V_0-\ip{\mathbf u}X)})^{1/2}(\E_{t-1}S^{4\lambda/\eta})^{1/2}\le e^{\lambda^2\sigma_0^2}(\E_{t-1}S)^{2\lambda/\eta}\le e^{\lambda^2\sigma_0^2+\lambda\eta\sigma^2}
\]
by concavity at $4\lambda/\eta\le1$ and the proxies.
\end{proof}
For each scale suppress its index and use the design gap $d$ even when the actual gap is larger. Take
\begin{equation}\label{eq:mainrates}
 \lambda=qd/80,\qquad \etaf=12\lambda L/q,\qquad
 \etal=qd/20,\qquad \psi=20\lambda^2/q .
\end{equation}
For predictable witness $i_t$ set $B_F=(\lambda/\etaf)s d_m$, $\Zg=(J+1)d_H$, $B_P=(\lambda/\etal)\Zg$, $\ell_t^0=\lambda(A_t(f_{i_t})-c_t-b)-\psi$ and $\lstar=\lambda(a_t-Y_{t,j_t^*}^{(q)}-b)-\psi$. For exact witnesses and changed paid minimizers we claim
\begin{equation}\label{eq:two}
 \E_{t-1}e^{\ell_t^0}\le1\quad\text{on the null},\qquad
 \log\E_{t-1}e^{-\beta\lstar}\le-2\theta\Delta
 \quad\text{after change},\quad
 (\beta,\theta)=(1/2,1/640).
\end{equation}
\textbf{Null.}
Write $\delta_t=\risk_t(f_{i_t})-F_t$. By nonnegative weights and the mean bound,
$A_t(f_{i_t})-c_t-b-\delta_t=\Gamma_{\etal}(p_t^g,(C_{t,i_tj}-b-\delta_t)_j)\le\Gamma_{\etal}(p_t^g,X)$
for centered contrasts $X_j=C_{t,i_tj}-\E_{t-1}C_{t,i_tj}$. With $V_0=0$ both proxies are $\le4/q$ by \eqref{eq:contrast} and convexity of the exponential. As $\etal=4\lambda$, \eqref{eq:shared} costs $(4+16)\lambda^2/q=\psi$, giving $\E_{t-1}e^{\ell_t^0-\lambda\delta_t}\le1$ even with excess.

\textbf{Change.}
At the same predictable state monotonicity gives $a_t\ge a_t^{\rm full}=a(p_t,A_t,\etaf)\ge F_t-\Gamma_{\etaf}(p_t,X)$ for $X_i=\risk_t(f_i)-A_t(f_i)$ since any weighted risk is $\ge F_t$. Put $V_0=Y_{t,j_t^*}^{(q)}-P_t$. Thus $-\lstar\le-\ell_t^{*,\rm full}\le-\lambda d+\psi+\lambda(V_0+\Gamma_{\etaf}(p_t,X))$, where full replaces $a_t$ by $a_t^{\rm full}$. Centered contrasts $-X_i-V_0$ give $V_0+\ip{\mathbf u}X$ scale $\le2/\sqrt q$. Subtracting $2\ip{\mathbf u}X$ gives the required sign at scale $\le2/\sqrt q+2/\sqrt L\le4/\sqrt q$. As $\etaf\ge4\beta\lambda$, \eqref{eq:free} and \eqref{eq:shared} give
$\log\E_{t-1}e^{-\beta\lstar}\le-\beta\lambda d+\beta\psi+16\beta^2\lambda^2/q+\beta\lambda\etaf/L=(-40+10+4+6)\Delta/6400=-\Delta/320$.
On every finite changed interval $I$, Lemma~\ref{lem:path} gives pathwise
\begin{equation}\label{eq:paid}
 \sum_{t\in I}(c_t-Y_{t,j_t^*}^{(q)})\le\Zg/\etal,\qquad
 \sum_{t\in I}\ell_t\ge\sum_{t\in I}\lstar-B_P,\qquad B_P=\Zg/4\le 2z/5.
\end{equation}
Here $d_M\le(8/5)\log M$ by $(3/2)^5<2^3$ and $1+1/M\le3/2$ for $M\ge2$. Generally use $B_P=(\lambda/\etal)\Zg$.

\subsection{Witness compensation and continuation}\label{sec:null}
Allow a predictable path $i_t$ with at most $K$ switches and $\sum_{t\ge1}\delta_t\le V<\infty$ almost surely. Set $\Vef=V\ind_{\{m\ge2\}}$ since singleton excess vanishes. Zero budget gives $i_t^*$. Use this same witness for all scales, with $\ell_{t,j}^{0,V}=\ell_{t,j}^0-\lambda_j\delta_t$ and $B_F=\rho_Fs d_m+(\max_j\lambda_j)\Vef$. The policy needs neither path nor excesses. At actual incoming levels define $g_t(u)=\log(C+\sum_j(\pi_j+R_{t-1,j})e^{u_j})$ and $\Rtil_t^0=\sum_j(\pi_j+R_{t-1,j})e^{\ell_{t,j}^{0,V}}$. The Hessian of $g_t$ at gradient $w$ is $\operatorname{diag}(w)-ww^\top\succeq0$ by weighted Cauchy--Schwarz since $\sum_jw_j\le1$. The supporting plane at actual evidence and \eqref{eq:multi} give
\begin{align}
 \Phi_t-\log(C+\Rtil_t^0)
 &\le\sum_jw_{t,j}\lambda_j(a_{t,j}-A_t(f_{i_t})+\delta_t)\nonumber\\
 &\le\rho_F[D_{i_t}(p_t)-D_{i_t}(p_{t+1})]+(\max_j\lambda_j)\delta_t .
 \label{eq:tangent}
\end{align}
Under the null $\E_{t-1}\Rtil_t^0\le1+R_{t-1}$ by compensation.

\textbf{Deadlines.}
At $C=0$ let $k_t$ count switches through $t$, $b_t^F=\rho_F(k_t+1)d_m+(\max_j\lambda_j)\sum_{u\le t}\delta_u$, $M_t^0=R_t\exp(\rho_F D_{i_t}(p_{t+1})-b_t^F)$ and $M_0^0=0$. Exponentiating \eqref{eq:tangent} gives $e^{-B_F}R_t\le M_t^0\le l_t\Rtil_t^0$ with predictable $l_t=\exp\{\rho_F[D_{i_t}(p_t)-(k_t+1)d_m]-(\max_j\lambda_j)\sum_{u<t}\delta_u\}\le1$. Switching adds at most $d_m$ to divergence, so $l_tR_{t-1}\le M_{t-1}^0$ including initialization. Thus $M_t^0$ and $(t+M_t^0)/2$ have conditional drift $\le1$. Cross $A$ with $e^{-B_F}R_t$ or $(t+e^{-B_F}R_t)/2$. The respective dominating process is nonnegative and integrable at finite times by bounded factors. Summing increments predictably to $\tau\wedge\sigma\wedge n$ for any stopping time $\sigma$ gives $A\Prob(\tau\le\sigma\wedge n)\le\E(\tau\wedge\sigma\wedge n)$, hence by monotone convergence
\begin{equation}\label{eq:optional}
 A\Prob_\infty(\tau\le\sigma,\ \tau<\infty)
 \le \E_\infty(\tau\wedge\sigma).
\end{equation}
Constant horizons give FHI, $\sigma=\infty$ gives ARL if $\tau$ is finite almost surely and otherwise its mean is infinite.

\paragraph{Continuation.}\label{sec:continuation}
For $\OO_t$-measurable $0<\pi_t^{\rm c}\le1$ continue exactly when a conditionally uniform $D_t\le\pi_t^{\rm c}$. Reveal $D_t$ publicly. Only these coins stop capped mode. Under $\Prob^\circ$ keep the initial law and kernels from $\HH_{t-1}$ to $\OO_t$, replacing only the draw by $\ind\{u\le\pi_t^{\rm c}\}\dd u/\pi_t^{\rm c}$. Future kernels still use the realized draw. From $L_0=1$ put $L_n=\prod_{t\le n}\frac{\ind\{D_t\le\pi_t^{\rm c}\}}{\pi_t^{\rm c}}=\ind\{\tau>n\}\prod_{t\le n}(\pi_t^{\rm c})^{-1}$. Each multiplier has mean one given $\OO_t$. Successive integration gives consistent densities $L_n$ on $\HH_n$ and $L_{t-1}$ on $\OO_t$. Thus for bounded $Z,T$ measurable on $\OO_t,\HH_{t-1}$ respectively, $\E^\circ[TZ]=\E[L_{t-1}T\E_{t-1}Z]$. This and cancellation in $L_n$ give
\begin{equation}\label{eq:density}
 \E^\circ[Z\mid\HH_{t-1}]=\E_{t-1} Z\quad\Prob^\circ\text{-a.s.},
 \qquad \Prob(\tau>n)=\E^\circ\prod_{t=1}^n\pi_t^{\rm c}.
\end{equation}
Finite-prefix absolute continuity transfers switch and excess restrictions by countable intersection of partial bounds. On $[k,T]$ the same product density from almost every actual surviving history in $\HH_{k-1}$ gives the conditional survival identity and local absolute continuity, also after change. This preserves each pre-coin kernel, unlike conditioning on terminal survival.

\textbf{Clipping.}
For $C>0$, split $U_t=\Phi_t-\log(C+\Rtil_t^0)+\log\frac{C+\Rtil_t^0}{C+R_{t-1}}+\log\frac{C+R_{t-1}}{C+R_t}$. First terms sum to $\le B_F$ over runs by \eqref{eq:tangent}. Under null continuation the middle log ratio has conditional mean $\le\log(1+1/(C+R_{t-1}))\le1/C$ by Jensen and \eqref{eq:density}. Last terms telescope to $\log(C/(C+R_n))\le0$ even after declines. Thus for arbitrary such coins
\begin{equation}\label{eq:budget}
 \boxed{\E_\infty^\circ\sum_{t=1}^n U_t\le B_F+n/C.}
\end{equation}
For ordinary coins use \eqref{eq:density}, Jensen and tail summation to obtain
\begin{equation}\label{eq:survival}
 \Prob_\infty(\tau>n)\ge e^{-B_F/h-n/(Ch)},\qquad
 \E_\infty\tau\ge\frac{e^{-B_F/h}}{1-e^{-1/(Ch)}}\ge Ch e^{-B_F/h}.
\end{equation}
Thus $B_F/h\le r$ and $Ch\ge A e^{B_F/h}$ suffice for \eqref{eq:contract},
using $e^{-u}\ge(1-u)_+$ for $u\ge0$.

\subsection{Delay by negative moments}\label{sec:delay}
Start from any surviving changed history outside the conditional exceptional
set at a deterministic time. Renumber the next $n$ blocks locally. Fix a
scale $j$ and suppress this index on evidence. Write
$Z_n=\sum_{k=1}^n e^{S_k},$ $S_k=\sum_{t=n-k+1}^n\ell_t,$ $\delta=2\theta\Delta/\beta,$ $H_n^\delta=\sum_{k=1}^ne^{\delta k}$.
Here $\Delta$ is at the design gap. Under local continuation for caps,
or the actual legally continued law for deadlines, \eqref{eq:paid},
iteration of \eqref{eq:two} and conditional concavity at power
$\alpha/\beta$ give $\E e^{-\alpha S_k}\le e^{\alpha(B_P-\delta k)}$
for $0<\alpha\le\beta$. All expectations here condition on the start.
For $n\ge1$ use $b_k=e^{\delta k}/H_n^\delta$. Applying convexity of
$x^{-\alpha}$ to $\sum_k b_k(e^{S_k}/b_k)$ gives
\begin{equation}\label{eq:neg}
 \E Z_n^{-\alpha}\le\sum_k b_k^{1+\alpha}\E e^{-\alpha S_k}
 \le(e^{-B_P}H_n^\delta)^{-\alpha}.
\end{equation}
No independence between suffixes is used.

For proportional clipping let $G_t^{\rm clip}$ be as in \eqref{eq:cap}.
By induction, $R_{n,j}\prod_{t\le n}G_t^{\rm clip}\ge\pi_j Z_n$,
since the incoming level is nonnegative and each new injection is multiplied
by a product at least one. On a clipping step $e^{U_t}=(1+G_t^{\rm clip})/2$
and otherwise both sides equal one. Arithmetic--geometric mean gives
\begin{equation}\label{eq:amgm}
 \exp\Big(2\sum_{t\le n}U_t\Big)\ge\prod_{t\le n}G_t^{\rm clip}
 \ge\pi_j Z_n/R_{n,j}\ge\pi_j Z_n/C .
\end{equation}
This holds for every $C>0$. The square cannot simply be dropped in
favor of the ratio $(C+Z_n)/(C+R_n)$. For one scale from zero,
$C=2$ and two factors both equal to $4$ give $Z_2=20$, $R_2=2$ and
$e^{U_1+U_2}=(6/4)(14/4)=21/4<22/4$.
For ordinary or smaller continuation probabilities take
\begin{equation}\label{eq:clip-power}
 T_0=C/\pi_j,\qquad \alpha=\min(\beta,1/(2h)).
\end{equation}
For a deadline implying $Z_n<T_0$ on survival use $\alpha=\beta$.
Indeed $R_t\ge\pi_j Z_n$ at the endpoint without clipping.
By \eqref{eq:density}, \eqref{eq:amgm} and \eqref{eq:neg}, or directly by
Markov for deadlines, the residual tail is at most
\[
 \min\{1,(T_0 e^{B_P}/H_n^\delta)^\alpha\}.
\]
For caps, this uses that a survival product is at most one as well.
Since $H_n^\delta\ge(e^{\delta n}-1)/\delta$ by integration,
for $n\ge t_0=\delta^{-1}\log(1+\delta T_0 e^{B_P})$ the bound is
at most $e^{-\alpha\delta(n-t_0)}$. Including time zero, the sum is
at most one plus the integral of this nonincreasing envelope extended
by one on $[0,t_0]$. The conditional expected wait is thus at most
\begin{equation}\label{eq:window}
 1+\frac{\log(1+\delta T_0e^{B_P})+1/\alpha}{\delta}.
\end{equation}
In particular the bound with leading $2$ holds as well. For the main rates
$\delta=\Delta/160$ and $1/\alpha=2h$ (take $h=1$ for deadlines).

\subsection{Calibration including saturation}\label{sec:cal}
Write $\zeta=\yef=y+qd\Vef$, $W=W_r(\zeta)$ and $P=v+z+W$.
By \eqref{eq:mainrates} and the bound on $d_M$,
\begin{equation}\label{eq:budgetcompare}
 B_F\le2\zeta/15,\qquad B_P\le2z/5 .
\end{equation}
All branch choices are made before sampling.

\par\noindent\textbf{Schedule.}\enspace
If $x<160$, $P\ge x$, or $\zeta>x$ and $r<1$, stop at $\ceil A$.
The contract holds and $\Delta D\le3x/2$. In the first case
$x/v\le160/\log161$ by concavity. In the others $M_r(\zeta)=x$ or
$M_r(\zeta)\ge x/2$, respectively. These suffice for the multiplier $200$.
Henceforth $x\ge160$ and $M_r(\zeta)=P$.

\par\noindent\textbf{Deadline.}\enspace
If $r<1$, necessarily $\zeta\le x$. Cross $T_0=Ae^{B_F}$, valid by
\eqref{eq:optional}. Then $B_F\le4W/15$.

\par\noindent\textbf{Capped monitoring.}\enspace
For $r\ge1$ take $h=\max(1,W/3)$.
If $B_F/h\le r$ use ordinary coins and $a=0$. Otherwise set $a=r/4$.
In both cases take
$C=\max\{1,(A/h)e^{a+B_F/h}\}$.
In the ordinary branch \eqref{eq:survival} applies. In the other branch
$r<B_F/h\le2W/5$ (the zero case is immediate), hence $a\le W/10$.
Here $\zeta>x$, since otherwise $B_F/h\le(2/5)(1+r)\le r$.
Set $n_0=\ceil A-1$ and use continuation $e^{-a/n_0}$ for the first
$n_0$ blocks, then ordinary coins, without restarting. Survival through
$n\le n_0$ is $e^{-an/n_0}\ge e^{-r}$, and later the floor vanishes.
Throughout, \eqref{eq:budget} with the actual coins gives survival
at least $e^{-a-B_F/h-n/(Ch)}$, hence mean at least $Ch e^{-a-B_F/h}\ge A$.
On change the remaining flat portion costs at most
$(1-e^{-a/n_0})^{-1}\le1+n_0/a\le1+8W/\Delta$ in expectation,
since $x/r\le2W$. Apply \eqref{eq:window} on survival at the later of
the change and the first ordinary block, then average.

\par\noindent\textbf{Assembly.}\enspace
For either cap $T_0=C\le A e^{a+B_F/h}$ and
$a+B_F/h+2h\le2+7W/6$. The analogous deadline bound holds with
$B_F+2$ in place of that sum. For $x\ge160$,
$\log(1+x/160)+2\le v$ since $(1+x)/(1+x/160)\ge161/2>e^2$.
Thus even with the looser leading $2$ in \eqref{eq:window},
$\Delta D\le3\Delta+160(v+2z/5+7W/6)+8W \le200\max(\Delta,P)$,
as $3+160(7/6)+8<200$. These arguments include $d_1=0$ for either
dictionary and require no positive lower bound on $\Delta$.

\par\noindent\textbf{A calibration for other rates.}\enspace
Suppose $B_F\le6\zeta$, $B_P\le8z$, $1/10\le\beta\le1$,
$\theta\ge1/B$ in \eqref{eq:two}, $B\in\{400,4000\}$.
We may weaken $\theta$ to $1/B$, so $2\Delta/B\le\delta\le\Delta$.
Keep the schedule and deadline tests above. For $r\ge1$ use
$h=\max(1,\sqrt{B_F},B_F/r)$ if $\zeta\le x$ or $r\ge\sqrt{B_F}$,
with ordinary coins. Otherwise take $h=\max(1,\sqrt{B_F})$ and flat
coins with $a=\min(r,\sqrt\zeta)$, with the same $n_0,C$ formulas
($a=0$ for ordinary coins). The preceding survival proof applies.
In the flat case $x/a\le2W$, so the early cost is at most $1+2W/\Delta$.
For both caps $B_F/h\le3W$, $a\le W$, $h\le1+12W$ by
$\zeta/r\le2W$ when $\zeta\le x$ or $B_F/r\le\sqrt{B_F}$ otherwise
in ordinary mode. The deadline has $B_F\le12W$.
Thus $1/\alpha\le10+24W$ and the numerator in \eqref{eq:window}
is at most $v+8z+36W+10\le40P$ since $v\ge\log161$.
Consequently $100B$ is a valid multiplier, including the schedule.
% END APPENDIX A

% BEGIN APPENDIX B
\section{Converse by stopped posterior comparisons}\label{sec:lower}
\textbf{Proof of Theorem~\ref{thm:main} (lower bound).}
For $\pi\in\Pi_{r,q}(A)$ take worst delay $D$ with free risks tied throughout, including prefixes. Assume $1\le D<\infty$ by onset at one and triviality otherwise. Compare full continued transcripts, including requests, observations, actions, draws and decisions, in $\TV(P,Q)=\sup_E|P(E)-Q(E)|$.

\begin{lemma}[Residual tail with sharp additive exponent offset]\label{lem:tail}
For a positive integer-valued stopping time (possibly infinite), suppose
$\E[(\tau-t)_+\mid\HH_t]\le D<\infty$ almost surely for each integer $t\ge0$.
Then $D\ge1$ and
\begin{equation}\label{eq:tail}
 S(n)=\Prob(\tau>n)\le\min\{1,e^{1-(n+1)/D}\},\qquad n\ge0.
\end{equation}
\end{lemma}
\begin{proof}
At $t=0$, $D\ge1$. Since residuals vanish off survival, $F(n)=\sum_{j\ge n}S(j)\le DS(n)$. Linear interpolation has slope $-S(n)\le-F(t)/D$ on $(n,n+1)$, so $e^{t/D}F(t)\le F(0)\le D$. For $n+1\ge D$, integrate the negative slope over $[n+1-D,n+1]$ to get $DS(n)\le F(n+1-D)$ by monotonicity of $S$. Otherwise use one. This covers $n=0,D=1$ and is sharp at $n=D-1$ for deterministic integer wait $D$.
\end{proof}

\subsection{A reference law with full support}\label{sec:bits}
Under $P^0$ use independent bits throughout with free and paid means $1/2+b,1/2$. Under $P^1$ lower only the first paid mean to $1/2-d$, increasing gain from $b$ to $b+d$ with constant optimizers. Given free data and past reveals, each distinct purchase contributes likelihood $1-2d$ at one or $1+2d$ at zero from this bit, with null second moment $1+4d^2$. Pad to $q$ with unused rows in fixed order hidden from policy and future kernels. Common action and coin kernels cancel successively. Integrating against transcript events identifies observable likelihood as the conditional expectation of augmented likelihood. Thus Jensen bounds its conditional second moment over $u$ blocks by $(1+4d^2)^{qu}\le e^{4u\Delta}$, with the first bound exact at full quota.

Every finite binary prefix here is dominated by $P^0$ because all arrays have positive reference probability and common kernels preserve domination even for atomless seeds. Attach the specified changed continuation to this reference prefix. The conditional residual obtained by integrating future kernels for truncations and taking monotone limits is measurable and bounded almost surely by $D$, hence also under each dominated past. This covers past-selected starts by countability. The same transfer applies to a specified reference continuation. Neither the residual transfer nor the collision argument requires a false-alarm contract.

On survival, no alarm in $u=\floor{2D}$ blocks requires residual $\ge u+1>2D$. For the complementary event $E$, Markov under $P^1$ and conditional Cauchy--Schwarz give $1/2\le\E_0[\Lambda\ind_E\mid\HH_{\rm past}]\le\sqrt{e^{4u\Delta}\Prob_0(E\mid\HH_{\rm past})}$ with likelihood $\Lambda$. Each surviving reference window thus alarms with conditional probability $\ge e^{-4u\Delta}/4$. Geometric summation bounds the conditional residual, also on dominated histories, by
\begin{equation}\label{eq:res}
 B_D=4u e^{4u\Delta}.
\end{equation}
Initially $A\le B_D$ by ARL, so $t=4u\Delta$ gives $1+x\le1+te^t\le e^{2t}$ by $1+t\le e^t$, hence
\begin{equation}\label{eq:base}
 D\ge v/(16\Delta).
\end{equation}
More generally, second moment $\le e^{Iu}$ and null mean $\ge A$ give $\log(1+AI)\le5uI\le10DI$ by $1+4uI e^{uI}\le e^{5uI}$.

\subsection{A hidden winner and the collision process}\label{sec:collision}
Take $M\ge2$, $\vartheta=M^{-1/3}$, $\omega=(\log M)/3$, $1<a_M\le a_2<5$ since $2^{-1/3}<4/5$. Given public $p$ with $\max p_i\le\vartheta$ and label $j$ common to the block, draw independent bits across rows and coordinates with means
\begin{equation}\label{eq:hidden}
 \mu_{ji}=\tfrac12+d\,\frac{p_i-\ind\{i=j\}}{1-p_i}.
\end{equation}
One hidden index applies to all rows. The winner has mean $1/2-d$, others lie in $[1/2,3/4]$ by locality, and $\sum_jp_j\mu_{ji}=1/2$. Start uniformly. With component transcript laws $Q_i$ and $Q=\sum_i p_iQ_i$ update $\tilde p_i=p_i\,\dd Q_i/\dd Q$. If $\max\tilde p_i>\vartheta$, request a fresh uniform label for next block and reset $p$ uniformly. Otherwise retain the index and set $p=\tilde p$, including equality. Inductively this is the unrestricted posterior, so fresh public mixtures with these weights give the same transcript law, also denoted $Q$.

For free winners observe $l=L$ informative rows with common remaining kernels. For paid winners free data are independent of the index and selections precede each reveal, leaving unused rows independent given the index. Thus $l=q$ purchases give the product likelihood even adaptively. With fewer purchases pad and project as above for moment bounds only, updating on actual observations.

Write $V_M(p)=M\sum_i p_i^2\ge1$, $a_i'=1/(1-p_i)\le a_M$. For $i\ne j$ either directional $\chi^2(P,Q)=\int(P-Q)^2/Q$ between components is at most $D_{ij}=e^{(16/3)ld^2((a_i')^2+(a_j')^2)}-1$. Indeed Bernoulli likelihood second moments $1+(\theta_1-\theta_2)^2/[\theta_2(1-\theta_2)]$ multiply, with only coordinates $i,j$ differing by $da_i',da_j'$, denominators $\ge3/16$ and $1+t\le e^t$. Since $Q_i-Q=(1-p_i)(Q_i-Q_{-i})$ with $Q_{-i}=\sum_{j\ne i}p_jQ_j/(1-p_i)$, convexity of $v^2/w$ applied to $Q_i-Q_j$ and $p_iQ_i+(1-p_i)Q_j$, then reciprocal convexity, give $\chi^2(Q_i,Q)\le(1-p_i)\sum_{j\ne i}p_jD_{ij}$. Now
\begin{equation}\label{eq:cancel}
 \sum_i p_i^2(1-p_i)\sum_{j\ne i}p_j((a_i')^2+(a_j')^2)
 \le2\sum_i p_i^2.
\end{equation}
The first contribution equals $\sum_i p_i^2$ and is at least the second since each pair contributes $p_ip_j(p_i-p_j)(1-p_i-p_j)[(a_i')^2-(a_j')^2]\ge0$ to their difference. The chord of $e^t-1$ on $[0,U]$, $U=(32/3)la_M^2d^2$, gives
\begin{equation}\label{eq:collision}
 \E_Q[V_M(\tilde p)\mid\HH_{t-1}]
 =M\sum_i p_i^2(1+\chi^2(Q_i,Q))\le e^\gamma V_M(p),
 \quad\gamma=\log(1+(e^U-1)/a_M^2).
\end{equation}
With $u=1/a_M$, $\gamma(0)=0$ and $\gamma'=u^2/[u^2+(1-u^2)e^{-U}]$ increases. For free data $U\le(2/3)\log M$, so $e^{-U}\ge(1-u)^2$. The denominator is at least $u^2+(1-u^2)(1-u)^2$, which exceeds or equals $7/16$ since the difference is $(u-1/2)^2(9/4+u-u^2)\ge0$. Integrating gives $\gamma\le(16/7)u^2U=(512/21)Ld^2$, hence
\begin{equation}\label{eq:free-collision}
 \gamma\le25Ld^2 .
\end{equation}
For paid data $\gamma\le U\le(128/3)qd^2$ if $M\ge8$. Otherwise convexity reduces the same bound to $\gamma((8/3)\log M)\le(32/3)u^2\log M$. For $M=2,\ldots,7$ respectively take $1000l_M=206,306,370,415,449,477$, $h_M=l_M+1/1000$. Cubing gives $l_M\le u\le h_M$. With $w=(M-1)/(M+1)$, integrating the geometric series gives $t=(64/3)l_M^2\sum_{j=0}^{12}w^{2j+1}/(2j+1)\le(32/3)u^2\log M$. Rational substitution in each case yields $\sum_{k=0}^{16}t^k/k!-\{1+h_M^2[M^2/(1-h_M)^2-1]\}>1/20$, with braces dominating $e^{\gamma((8/3)\log M)}$.

At each request $V_M(\tilde p)>M\vartheta^2=e^\omega$ resets to one, so for request count $N_n$, $V_M(p_{n+1})\exp(\omega N_n-\gamma n)$ is a nonnegative supermartingale from one. Summing predictable increments to bounded stopping time $T$ bounds expectation by one. Since $V_M\ge1$, Jensen at $T$ and Markov at $n$ give
\begin{equation}\label{eq:requests}
 \omega\E_Q N_T\le\gamma\E_Q T,\qquad
 \Prob_Q(N_n\ge k)\le e^{\gamma n-k\omega}.
\end{equation}
Presample $k\ge1$ independent uniform labels. After $k-1$ replacements retain the last forever, still updating and resetting public parameters. Each fixed list is predictable with at most $k-1$ switches even with repeats. Couple mixture $Q^{[k-1]}$ identically to $Q$ through request $k$. Disagreement bounds TV, hence
\begin{equation}\label{eq:couple}
 \TV(Q^{[k-1]}_{1:n},Q_{1:n})
 \le\Prob_Q(N_n\ge k)
 \le \min\{e^{\gamma n-k\omega},\,\gamma n/(k\omega)\}.
\end{equation}
In fact only requests through $n-1$ matter. The distance is zero
when $k\ge n$. All statements hold conditionally at any common start.

\subsection{Membership of the mixtures}\label{sec:sym}

\begin{lemma}[A rare Bernoulli displacement]\label{lem:rare}
If $U\sim\Be(p)$, $0<p<1$, and $a=\log(1/p)$, then
$\log\E e^{w(U-p)}\le w^2/(2a)$ for every real $w$.
\end{lemma}
\begin{proof}
For $a\le4$ use the range bound. For $a>4,w\le3a/5$, Taylor's remainder even at negative $w$ gives $\log\E e^{w(U-p)}\le p(e^w-1-w)\le w^2pe^{\max(w,0)}/2\le w^2e^{-2a/5}/2\le w^2/(2a)$ since $ae^{-2a/5}$ decreases from below one. For $w>3a/5$ use $\log(1+e^{w-a})\le\log2+(w-a)_+$. Up to $a$ use $9a/50>\log2$, above it $w^2/(2a)-(w-a)=a/2+(w-a)^2/(2a)>\log2$.
\end{proof}
In \eqref{eq:hidden} the mean shift is $-d(U-p_i)/(1-p_i)$ for winner indicator $U$. Independent rows given the index give proxy $1/(4l)$ for a uniform $l$-row average. Condition then apply Lemma~\ref{lem:rare} with $\log(1/p_i)\ge(\log M)/3$ (zero extra cost for degenerate indicators or predictable fixed-list winners). The combined proxy is
\begin{equation}\label{eq:mixproxy}
 \frac1{4l}+\frac{3a_M^2d^2}{\log M}.
\end{equation}
By \eqref{eq:local} this is $\le7/(16L)$ for free and $\le1/q$ for paid winners. Under hypothetical uniform measurement regardless of actual purchases, the ordinary paid average in the free experiment has common law given subset and free block. In the paid experiment free data are independent of subset and paid array. Adding independent proxies gives respectively $\le1/L+1/(4q)$ and $\le1/(4L)+1/(4q)+3a_H^2d^2/\log H\le1/(4L)+1/q$, both $\le5/(4q)$. At $q=L$ every column has proxy $\le1/L$, including ordinary kernels, restarts and history-selected splices. Thus symmetric bounds hold with unchanged constants and locality.

\subsection{Paid switching by reversal of the mixture}\label{sec:paid-switch}
For $H\ge2$ take independent free bits of mean $1/2+b$ and paid family \eqref{eq:hidden} with $M=H$. The public mixture is null (paid means $1/2$). Fixed lists of length $J+1$ give gain $b+d$ forever by retention, with free ties. Take $n=\floor{\min(x,z)/(16\Delta)}$, using $D\ge1$ for zero floors. Restart the null posterior uniformly every $n$ blocks. Some window $[jn+1,(j+1)n]$ has positive entry survival and conditional alarm probability $\le n/A$, else $\Prob_\infty(\tau>jn)\le(1-n/A)^j$ strictly at $j=1$, and $\E_\infty\tau\le n\sum_{j\ge0}\Prob_\infty(\tau>jn)<A$.

Condition on survival there, keep the null prefix and start a uniform list. Time $T$ to alarm, request $J+1$ or window end, whichever first, agrees under both laws including ties. Hence $\E_Q T\le D$ by fixed-list delay. Null survival requires exhaustion by $T$ or coupled list survival. By \eqref{eq:requests} and Markov, $15/16\le1-n/A\le\gamma D/((J+1)\omega)+D/(n+1)\le128\Delta D/z+16\Delta D/\min(x,z)$. Since $144\cdot16/15<160$, including $H=1$,
\begin{equation}\label{eq:paidlb}
 \min(x,z)\le160\Delta D .
\end{equation}

\subsection{Free switching by a stopped splice}\label{sec:splice}
For $m\ge2$ use \eqref{eq:hidden} with $M=m,l=L$ and copy an independent paid bit of mean $1/2-b-d$ per row. Fixed lists of length $s$ give global nulls with minimum $1/2-d$. Under unrestricted $Q$ free risks tie at $1/2$, paid optimum is constant and gain $b+d$. At each deterministic start run the public recursion on a $P^0$ prefix and use the unrestricted continuation. This legal tied-free change has the same future kernels as $Q$, so domination transfers residual bound $D$, giving $\E_Q\tau\le D$ and \eqref{eq:tail}.

For each list splice to $P^0$ after $\sigma$, the earlier of $n$ and request $s$, retaining the last label at the tie. This public splice avoids the forbidden replacement. The null mixture agrees with $Q$ through $\sigma$, so $\E(\tau\wedge\sigma)\le D$ and survival probability there is at most $S_Q(n)+\Prob_Q(N_{n-1}\ge s)$ since only earlier exhaustion shortens the prefix. Apply \eqref{eq:res} conditionally on the stopped history and average. For unspliced lists transfer survival at $n$. Thus
\begin{align}
 A&\le D+B_D[e^{1-(n+1)/D}+E_n],\qquad E_n=\Prob_Q(N_{n-1}\ge s),\label{eq:splice}\\
 e^{-r}(1-n/A)_+&\le e^{1-(n+1)/D}+E_n .\label{eq:early}
\end{align}
For $1\le n\le y/(150\Delta)$, \eqref{eq:requests} gives
\begin{equation}\label{eq:exponent}
 E_n\le e^{25Ld^2 n-s(\log m)/3}\le e^{-Ly/(6q)}\le e^{-y/6}.
\end{equation}
At $n=0$ take $E_0=0$ and splice immediately. The bounds still hold
since $D\ge1$ and $B_D\ge A$.

\subsection{Inverting the survival and mean inequalities}\label{sec:invert}
For any $\zeta\ge0$ suppose \eqref{eq:splice} and \eqref{eq:early}
hold at the following respective horizons with error $\le e^{-\zeta/6}$.
If $\zeta<49$, then $\min(x,W_r(\zeta))\le\min(x,49)\le49v/\log50$
by concavity. This is less than $201\Delta D$ by \eqref{eq:base}.
For $\zeta\ge49$ write $w=\sqrt\zeta$.

\paragraph{Mean.}
Take $n=\floor{\zeta/(150\Delta)}$. If $\Delta D<w/100$, then
$8\Delta D-(n+1)/D\le(8/100-100/150)w<0$
and $8\Delta D-\zeta/6<0$. Since $B_D\le8D e^{8\Delta D}$,
\eqref{eq:splice} yields $A\le[1+8(e+1)]D<32D$.
Thus $\min(x,w)\le100\Delta D$ in all cases.

\paragraph{Early survival.}
For $r\ge w$, $\min(x,\zeta)/(1+r)\le w$. Otherwise take
$n=\floor{\min(x,\zeta)/(150\Delta)}$.
As $\zeta/6-w\ge7/6$ and $149/150-e^{-7/6}>2/3$,
\eqref{eq:early} gives $e^{1-(n+1)/D}\ge(2/3)e^{-r}$.
Thus $\min(x,\zeta)/(1+r)\le150(1+\log(3/2))\Delta D<211\Delta D$.
The use of $n+1$ includes zero floors. We have proved
\begin{equation}\label{eq:freelb}
 \min(x,W_r(\zeta))\le220\Delta D .
\end{equation}
At $\zeta=y$ this is trivial for $m=1$.
Since $M_r(y)\le v+\min(x,z)+\min(x,W_r(y))$, the three bounds add to
$(16+160+220)\Delta D\le400\Delta D$. Taking the infimum and including
the first-block floor completes Theorem~\ref{thm:main}.

\begin{proof}[Proof of Corollary~\ref{cor:collapse}]
For any policy under the corollary's hypotheses, even without \eqref{eq:contract}, let $n=\floor{y/(150\Delta)}$. We show
\begin{equation}\label{eq:collapse}
 \inf_{P_\infty}\Prob_\infty(\tau>n)
 \le\min\{1,e^{1-\sqrt y/(150c_0)}+e^{-Ly/(6q)}\}.
\end{equation}
Some fixed unspliced list has survival no larger than its mixture.
Apply \eqref{eq:tail}, \eqref{eq:exponent} and $n+1>y/(150\Delta)$.
If $n=0$, $\sqrt y<150c_0$ and the bound is one.
With $\alpha_0=\min(1/(150c_0),1/6)$ the bound is at most
$e^{-\alpha_0\sqrt y/2}$ for $\sqrt y\ge2\log(e+1)/\alpha_0$.
\end{proof}
% END APPENDIX B

% BEGIN APPENDIX C
\section{The price of learning the gap}\label{sec:adapt}
\noindent\textbf{Proof of Theorem~\ref{thm:adapt}.}
Fix $A,q,L,m,H,b,K,J,r$. Use Section~\ref{sec:price}'s notation, with
$\mathfrak A_r=\mathfrak A_r((0,\bar d])$ and $R_*=1\vee\min\{A,1+r,x_{\max}/S,T/l\}$.
Binary richness and \eqref{eq:local} at $\bar d$ extend to all smaller positive gaps and enter only the converse. We prove
\begin{equation}\label{eq:adapt}
 R_I/4800\le\mathfrak A_r(I)\le24000R_I,\qquad R_I=1\vee\min\{A,1+r,x_{\max}/S,T/l,S/x_-\}.
\end{equation}
\subsection{A residual constraint forced by small gaps}
For $I=(0,\bar d]$ fix a valid policy with finite supremum ratio $F$. Then $D_d\le FB_r(d)\le FA$. After $P^0$ through deterministic $t$ use $P^1$ at $\delta_k=\bar d/k$. All changed laws have the same prefix marginal. Thus kernel integrals of $(\tau-t)_+\wedge M$ are $\le FA$ outside one $P^0$-null set for integers $t\ge0,k,M\ge1$. By padding and Cauchy--Schwarz on half the absolute likelihood difference, conditional transcript TV through $M$ more blocks is $\le\frac12\sqrt{\exp(4Mq\delta_k^2)-1}$. Integrating level sets bounds the difference in integrals by $M$ times this quantity. Let $k\to\infty$, then $M\to\infty$ by conditional monotone convergence, obtaining simultaneously
\begin{equation}\label{eq:zero}
 \E_0[(\tau-t)_+\mid\HH_t]\le FA\quad P^0\text{-almost surely}.
\end{equation}
Domination at stopped prefixes in Section~\ref{sec:splice} thus gives, for $y>0$, $n=\floor{y/(150\Delta)}$ (splice immediately at zero),
\begin{equation}\label{eq:strongsplice}
 A\le D_d+FA\{e^{1-(n+1)/D_d}+e^{-y/6}\}.
\end{equation}
Write $U=R_*$. For $U\le2$ apply Theorem~\ref{thm:main}. Otherwise $x=US\le y$ is attainable, $\Delta\le S$, $x/(1+r)\le S$, so $W_r(y)\le S$ and $v\le2\sqrt x\le2S$ by integration. Then $D_d\le4FA/U$, $(n+1)/D_d>T/(600F)$. If $F<U/2400$, then $T/U\ge l$ and $y\ge T^2$ imply by \eqref{eq:strongsplice}
$1\le4F/U+F(e^{1-4l}+e^{-T^2/6})\le(4+e+2)/2400<1$
using $U\le T$, $T/(e+T)^4\le1$ and $\sup_{t\ge0}te^{-t^2/6}=\sqrt{3/e}<2$. Hence $\mathfrak A_r\ge R_*/2400$.

\subsection{Grid and deadline adaptation}
For $x<1$, $B_r(d)\ge A\log2$ by concavity of $v$ even at $y=z=0$ where $M_r=v<x$. Schedule if $x_{\max}<1$. Otherwise set $d_j=2^j/\sqrt{Aq}$, $x_j=4^j$, $0\le j\le\floor{\log_4 x_{\max}}$, $\pi_j\propto(1+\log x_j)^{-2}$. For $x\ge1$ the largest $d_j\le d$ exceeds $d/2$, giving $\Delta/4<\Delta_j=qd_j^2\le\Delta$. The integral test bounds the normalizer by $1+1/\log4<2$, hence $\log(1/\pi_j)\le\log2+2\log(1+\log x)\le3v$. Use \eqref{eq:mainrates} at each scale with common $B_F=qs d_m/(12L)\le2y/15$.

Cross $A$ with $(t+e^{-B_F}R_t)/2$, valid by \eqref{eq:optional}, giving delay $\le\ceil{2A}\le5A/2$. For $x\ge1$, \eqref{eq:window} at $T_0=2Ae^{B_F}/\pi_j$, $\log(1+2x_j/160)\le v$ and $2\le4v$ give
\begin{equation}\label{eq:deadgrid}
 \Delta D_d\le\Delta+640(8v+2z/5+2y/15).
\end{equation}
Time alone suffices at $M_r=x$. Otherwise $M_r\ge v+z+\sqrt y\ge S/2$ for $x\ge1$, so time gives ratios $\le5A/2,5x_{\max}/S$. For finite $r$, use $y\le(1+r)M_r$ in \eqref{eq:deadgrid} when $y\le x$, and time with $x\le(1+r)M_r$ otherwise. Including $x<1$, the ratio is at most
\begin{equation}\label{eq:deadprice}
 6000\,[1\vee\min\{A,1+r,x_{\max}/S\}].
\end{equation}
\subsection{An extra clock for the fourth term}
Set $a=l/2$, $B=1\vee(T/l)$. Maximizing $\log u/\sqrt u$ gives $l\le\sqrt{e+T}\le4B$ (use $\sqrt{2e}$ at $0\le T\le e$, otherwise $(e+T)/l\le2T/l$). If $a>r$ then $1+r\le3B$ and \eqref{eq:deadprice} suffices. Else for nonempty grid take $h=1\vee(B_F/a)$, $C=1\vee(2Ae^a/h)$, $\pi_t^{\rm c}=\exp(-U_t/h-1/(2Ae^a))$. By \eqref{eq:budget} and Jensen survival is $\ge e^{-a-n/(Ae^a)}$, dominating the floor and summing to at least $A$. The extra hazard bounds conditional wait by $(1-e^{-1/(2Ae^a)})^{-1}\le1+2Ae^a\le5Ae^a/2$, giving ratio $\le5e^a$ for $x<1$, saturation or $1\le x\le S$ by $M_r\ge S/2$ when unsaturated. Otherwise \eqref{eq:window} with $T_0=C/\pi_j$, $C\le2Ae^a$, $2h\le2+4y/(15a)$ gives $\Delta D_d\le\Delta+640(8v+2z/5+a+4y/(15a))$. Since $2a\le1+T\le S$, $M_r\ge S/2$, $y/(aM_r)\le4T/l$, the ratio is $\le1+640(8+1+16B/15)\le7000B$. Choosing by certified bounds before monitoring gives price $\le24000R_*$ including empty grids.

\subsection{A common cap for a positive minimum}\label{sec:phases}
Since $R_I=\min(R_*,Q_-)$ for $Q_-=1\vee(S/x_-)$, seek price $24000Q_-$. Use $R_*\le1\vee T\le S\le Q_-$ for $0<x_-<1$, and \eqref{eq:deadprice} for $r<1$. For $x_-,r\ge1$ keep one free state and proportionally clip the grid throughout, reading $2B_F/\infty=0$. Set
\begin{align}
 n_0&=\ceil A-1,\quad h_0=1\vee\sqrt y,\quad h_E=h_0\vee(2B_F/r),\quad
 C=Ae^{a+B_F/h_0},\label{eq:phasecap}\\
 \pi_t^{\rm c}&=\exp(-U_t/h_E-a/n_0)\ \ (t\le n_0),\qquad
 \pi_t^{\rm c}=\exp(-U_t/h_0)\ \ (t>n_0).\label{eq:phasecoin}
\end{align}
Take $a=r/2$ for $r\le2h_0$ and $a=0$ otherwise, including $r=\infty$. For $r>2h_0$, $2B_F/r\le B_F/h_0\le2h_0/15$, giving ordinary coins throughout. By \eqref{eq:density}, \eqref{eq:budget} and Jensen, for $1\le n\le n_0$,
\begin{equation}\label{eq:phasefloor}
 \Prob_\infty(\tau>n)\ge
 e^{-B_F/h_E-n/(Ch_E)-an/n_0}\ge e^{-r-n/A}\ge e^{-r}(1-n/A)_+ .
\end{equation}
Indeed $B_F/h_E,a\le r/2$, $Ch_E\ge A$ and the floor then expires. Since $U_t\ge0$, $h_E\ge h_0$ and total deterministic charge is $\le a$, for every $n\ge0$, summing with $1-e^{-u}\le u$ gives
\begin{equation}\label{eq:phasearl}
 \Prob_\infty(\tau>n)\ge e^{-a-B_F/h_0-n/(Ch_0)},\qquad
 \E_\infty\tau\ge Ch_0e^{-a-B_F/h_0}=Ah_0\ge A .
\end{equation}
At any surviving change, bound expected time through $n_0$ (including alarm, zero for later starts) by truncating the tail sum of \eqref{eq:window} since coins are at most ordinary at $h_E$. After $n_0$ use $h_0$ at actual incoming levels. At either $h$, $\delta=\Delta_j/160>\Delta/640$, $T_0=C/\pi_j$, $\log(1+\delta A)\le v$ and $\log(1/\pi_j)\le3v$ give conditional bound $1+640(4v+2z/5+a+B_F/h_0+2h)/\Delta$. Use $a\le h_0\le1+\sqrt y$, $B_F/h_0\le2h_0/15$, $2(h_E-h_0)\le4B_F/r\le8y/(15r)$ and $640\cdot8/15<342$ to take
\begin{equation}\label{eq:phasedelay}
 D_{\rm late}=1+2560(v+S)/\Delta,\qquad D_{\rm early}=D_{\rm late}+342y/(r\Delta).
\end{equation}
For $a=0$ take $D_{\rm early}=D_{\rm late}$. Otherwise also bound early time by $(1-e^{-a/n_0})^{-1}\le1+2A/r$. If $M=M_r(y;d)<x$, $v+S\le M+1\le3M$ by $v\ge\log2$, else $v+S\le x+S\le2Q_-M$. When $a>0$, $M\ge\min(x,y)/(1+r)$ gives $2A/r\le4B_r(d)$ for $x\le y$ or $y/r\le2M$ for $x>y$. Conditioning on boundary survival yields
\begin{equation}\label{eq:phaseprice}
 D_d\le2+5120(v+S)/\Delta+684B_r(d),\qquad
 \frac{D_d}{B_r(d)}\le16046Q_-<24000Q_- .
\end{equation}
Here $2+3\cdot5120+684=16046$. Select the smaller certified price in advance.

\subsection{Two gaps on one list of winners}\label{sec:twogaps}
For $x_->0$ put $F=\sup_{d\in I}D_d(\pi)/B_r(d)$ for a valid policy and $U=R_I$. We prove
\begin{equation}\label{eq:finite}
 U/4800\le F .
\end{equation}
For $U\le2$ apply Theorem~\ref{thm:main}. Suppose $U>2$, $F<U/4800$. Then $T\ge Ul>2$, $y\ge T^2$, $m\ge2$. Take $d_-=d_{\min}$ and $d_+$ with $x_-\le S/U<x_+=US\le x_{\max}$. Write $\Delta_\pm=qd_\pm^2$, $D_\pm=D_{d_\pm}(\pi)$. As before $x_+\le y$, $x_+/(1+r),\Delta_+\le S$ give
\begin{equation}\label{eq:twolengths}
 D_+\le4FA/U,\qquad D_-\le FA,\qquad
 n_\pm=\floor{y/(300\Delta_\pm)},\qquad n=n_++n_- .
\end{equation}
Run Section~\ref{sec:collision}'s free process from uniform with independent rows given label and past, using
\begin{equation}\label{eq:twokernel}
 d_t=\begin{cases}d_+,&1\le t\le n_+,\\ d_-,&n_+<t\le n,\end{cases}
 \qquad \mu_{ji,t}=\tfrac12+d_t\frac{p_{t,i}-\ind\{i=j\}}{1-p_{t,i}} .
\end{equation}
Copy an independent paid bit of mean $1/2-b-d_t$ per row. Under unrestricted $Q$ free risks tie at $1/2$. Each frozen list attains $1/2-d_t$ with predictable label, giving gain $b$. Locality at $\bar d$ gives Section~\ref{sec:sym}'s moments throughout. Retain posterior and label across stages subject only to ordinary requests. The gap change costs no replacement. Likelihoods and resets are measurable functions of transcript and schedule (extend by uniform posterior at zero likelihood). For request count $N_t$, $\omega=(\log m)/3$, \eqref{eq:collision}--\eqref{eq:free-collision} pay $e^\omega$ at each reset. Thus
\begin{equation}\label{eq:twocollision}
 V_m(p_{t+1})\exp\Big(\omega N_t-\sum_{u=1}^t25Ld_u^2\Big)
\end{equation}
is a nonnegative supermartingale starting at one. Since
$n_+\Delta_++n_-\Delta_-\le y/150$ and $s\omega=Ly/(3q)$, Markov gives
\begin{equation}\label{eq:twoexhaust}
 p_E:=\Prob_Q(N_n\ge s)\le
 \exp\{25Ly/(150q)-s\omega\}=e^{-Ly/(6q)}\le e^{-y/6}.
\end{equation}
\textbf{Boundary transfer.}
Extend each stage separately at its own gap indefinitely, starting stage two with the actual posterior at $n_+$. At each deterministic start within that stage or extension compute its scheduled posterior on a $P^0$ prefix and attach the constant-gap continuation. This legal change ties free risks with one fixed paid optimizer. Domination including policy draws transfers the conditional kernel bound $D_\pm$ to each intended past. Disintegrate under the actual $Q$ marginal on $\HH_{n_+}$ for stage two. Each subsequent exceptional event has conditional probability zero almost surely, hence so does their countable union. Thus Lemma~\ref{lem:tail} applies to the residual on almost every surviving boundary history, likewise initially for stage one. Since $n_\pm+1>y/(300\Delta_\pm)$, successive survival probabilities are bounded by
\begin{equation}\label{eq:twotails}
 p_+=e^{1-T/(1200F)},\qquad p_-=e^{1-y/(300Fx_-)} .
\end{equation}
The extensions agree with $Q$ on their respective segments, conditionally for the second. Split $\tau\wedge n=(\tau\wedge n_+)+((\tau-n_+)_+\wedge n_-)$ and apply those conditional means and tails, including zero-time tails for empty stages, to get
\begin{equation}\label{eq:twotruncate}
 \E_Q[\tau\wedge n]\le D_++p_+D_-,\qquad
 \Prob_Q(\tau>n)\le p_+p_- .
\end{equation}
Stop at $\sigma$, the earlier of $n$ and request $s$. For each frozen list use the last active free label (first at zero) on the subsequent tied continuation, so there are $\le s-1=K$ switches even for $K=0$. Since replacement $s$ is unused, averaged prefixes agree through $\sigma$. Survival there requires survival through $n$ or exhaustion. A conditional residual bound $B$ on survival thus gives by averaged ARL
\begin{equation}\label{eq:twosplice}
 A\le D_++p_+D_-+B(p_+p_-+p_E).
\end{equation}
Indeed $\E_Q(\tau\wedge\sigma)\le\E_Q(\tau\wedge n)$, residuals vanish off survival and transfers split over finitely many $\{\sigma=t\}$.

\textbf{When $z\le\sqrt y$.}
Use $P^0$ after the splice. By \eqref{eq:res} at $d_-$ and $D_-\le FA$
we may take $B=8FAe^{8Fx_-}$. Here $S\le3\sqrt y$ and
$Fx_-<S/4800\le\sqrt y/1600$, giving
\begin{equation}\label{eq:twofree}
 8Fx_-\le\sqrt y/200,\qquad
 y/(300Fx_-)>(16/3)\sqrt y,\qquad
 e^{8Fx_-}p_-\le1,\quad e^{8Fx_-}p_E\le e^{-y/12}.
\end{equation}
The last two comparisons use $\sqrt y>2$ and \eqref{eq:twoexhaust}.
\textbf{When $z>\sqrt y$.}
Here $H\ge2$. Continue with Section~\ref{sec:paid-switch}'s public paid null at $d_-$ with independent free means $1/2+b$, restarting uniformly every $u=\floor{2D_-}$ blocks from the splice. The paid means equal $1/2$ and both families tie internally, so the witness remains exact. At each window start attach any fixed retained paid list of length $J+1$. Domination bounds this legal change's conditional wait by $D_-$, giving alarm probability $\ge1-D_-/(u+1)>1/2$. Average fresh lists. By \eqref{eq:couple} and the paid exponent, discrepancy is at most
\begin{equation}\label{eq:twopaid}
 \frac{128u\Delta_-}{z}\le\frac{256Fx_-}{z}
 <\frac{768}{4800}<\frac14 ,
\end{equation}
since $Fx_-<S/4800$, $S\le3z$. Conditional null alarm probability $\ge1/4$ at each countable start gives $B=u\sum_{j\ge0}(3/4)^j=4u\le8FA$.

In either branch \eqref{eq:twosplice} gives the first inequality below ($p_-\le1$ also for paid since $y/(300Fx_-)>16T>1$). Now $T/U\ge l$, $p_+\le e^{1-4l}$, $U\le T$, $y\ge T^2$, so
\begin{equation}\label{eq:twoclose}
 \begin{aligned}
 1&\le4F/U+9Fp_++8Fe^{-y/12}\\
 &\le\frac{4+9eT/(e+T)^4+8Te^{-T^2/12}}{4800}
 \le\frac{4+9e+16}{4800}<1 .
 \end{aligned}
\end{equation}
Here $T/(e+T)^4\le1$ and $\sup_{t\ge0}te^{-t^2/12}=\sqrt{6/e}<2$.
Take the infimum in \eqref{eq:finite}. Restriction to positive minima also gives the open bound with constant $4800$ by monotonicity of each supremum as $x_-\downarrow0$ and $R_I\uparrow R_*$.
% END APPENDIX C

% BEGIN APPENDIX D
\section{Sampling, randomization and extensions}\label{sec:extensions}
\subsection{Strict conditional independence}\label{sec:iid}
\noindent\textbf{Proof of Theorem~\ref{thm:sampling}.}
Given the public past, rows are i.i.d.\ vectors. Write $D_{\rm iid}(\pi;K,J)$ for Lorden delay in this model and $D_{\rm iid}^\cup(\pi;J)=\sup_{K<\infty}D_{\rm iid}(\pi;K,J)$, including all corresponding prefixes. Stars denote infima over policies satisfying \eqref{eq:contract}, simultaneously for all finite $K$ in the union problem. We use the binary experiments below with known $b$. Parts (b)--(d) allow all bounded losses, every binary row law and no extra information.

\textbf{Mixture transfer.}
At each deterministic block a fresh uniform selects parameters measurably from the public past (consecutive intervals for finite probabilities). Freeze all uniforms and index lists in advance, leaving policy draws and row innovations random. Component parameters are predictable and rows conditionally i.i.d. Successive conditioning yields the averaged transcript law. For delay at each start, attach each frozen legal continuation to a $P^0$ prefix. Its truncated residual bound transfers almost surely to any dominated prefix by Section~\ref{sec:bits}. Integrate against each past event, then over auxiliary draws by Tonelli, conditioning first on any finite hidden labels. This proves the conditional bound without intersecting uncountably many exceptional sets. Starts and integer truncations are countable.

Repeat a common block mixture of two finite legal priors independently, giving transcript law $Q$. For union-valid policies take $D=D_{\rm iid}^\cup(\pi;J)<\infty$ throughout. Freezing alternatives gives $\E_Q\tau\le D$. Freeze nulls through $n$, then splice to $P^0$ retaining the last witness at the tie (at most $n-1$ switches). Domination and \eqref{eq:res} give
\begin{equation}\label{eq:union}
 A\le\E_Q(\tau\wedge n)+B_D\Prob_Q(\tau>n).
\end{equation}
Thus $A\le D$ as $n\to\infty$. Fresh stopping probability $1/A$ attains equality with conditional wait $A$ on survival and $(1-1/A)^n\ge(1-n/A)_+$ by induction.

\textbf{Two rows in (a).}
Use an independent paid bit of mean $1/2-b$ and free law
\begin{equation}\label{eq:affine}
 P_{x,y}(a,c)=\{1+2d[(2a-1)x+(2c-1)y]\}/4,\qquad a,c\in\{0,1\}.
\end{equation}
The symmetric priors $\nu_0,\nu_1$ assign the following masses to the offset pairs $(x,y)$.
\[
\begin{array}{c@{\qquad}ccc}
 \nu_0 &(8,0):\frac{25}{64}&(0,8):\frac{25}{64}&(-4,-4):\frac7{32}\\[4pt]
 \nu_1 &(21,1):\frac1{16}&(1,21):\frac1{16}&(1,1):\frac78
\end{array}
\]
Since $|x|+|y|\le22$, the law is positive at $d\le1/64$. Summation gives unit mass and means $1/2+dx,1/2+dy$. The minimum offset is nonpositive under $\nu_0$ and at least one under $\nu_1$. Symmetry reduces moment matching to
\[
 \begin{aligned}
 \E x   &=(200-56)/64=(22+14)/16=9/4,\\
 \E x^2 &=(1600+224)/64=(442+14)/16=57/2,\\
 \E xy  &=16(7/32)=(42+14)/16=7/2.
 \end{aligned}
\]
Each ordered pair probability has degree at most two, so the mixtures coincide entrywise, also after adding paid bits and applying any purchase policy. Apply \eqref{eq:union}.

\subsubsection{Separation and row count}
\textbf{Part (b).}
For $q=L,H=1$, the binary hypotheses are closed in the finite simplex by continuity of risks, hence have compact product images. In dimension $N$, move weights along an affine dependence until one vanishes, iterating to at most $N+1$ points. Each hull is thus a compact image with a weight simplex. Intersection yields finite priors as above. Otherwise choose nearest null and alternative points $u,v$. Differentiating squared distance along feasible segments gives the score $v-u$, centered at its pairing with $(u+v)/2$, conditional means $\le-\epsilon$ and $\ge\epsilon$ respectively, $\epsilon=\|v-u\|^2/2>0$. Independent Bernoulli rounding with each loss as success probability preserves means and row independence. One may average over rounding given the losses.

For a score $X$ of range length $w$, both signs occur, so $|X|\le w$. With $\lambda_0=4\epsilon/w^2$, the range bound gives null $\E_{t-1}e^{\lambda_0 X}\le1$. From zero cross $A$ with $R_t=(1+R_{t-1})e^{\lambda_0 X_t}$, invoking \eqref{eq:optional}. A single changed suffix suffices. Stop its log sum at $\log A$ or $n$ terms. Predictable inclusion bounds its expectation below by $\lambda_0\epsilon$ times expected truncated length and overshoot bounds it above by $\log A+\lambda_0 w$. Monotone convergence and \eqref{eq:base} give both orders for fixed hypotheses. Projection preserves intersection at smaller $L$.

\textbf{Part (c).}
For free means $\mu_i$ and paid mean $P$ put $t_i=\mu_i-P-b-d/2$, $|t_i|\le2$, $J_0=\ceil{\log_2(4/d)}$, $a_j=2^jd/2$.
Let $P_\pm(t)=\prod_{j=0}^{J_0}(t\pm a_j)^2$ and $S=(P_+-P_-)/(P_++P_-)$. The polynomials have no common zero, so $S$ is odd and $|S|\le1$. For $d/2\le t\le2$, some $a_j\le t\le2a_j$ gives a factor at most $1/9$ in $P_-/P_+$, the others at most one. Thus $S(t)\ge4/5$. Some null $t_i\le-d/2$ and both changed $t_i\ge d/2$, giving $S(t_1)+S(t_2)-1\le-4/5$ and $\ge3/5$ respectively. Clearing positive denominators costs degree $4(J_0+1)$. Estimate monomials unbiasedly with one independent row per factor and known constants. Compactness gives strict separation.

Conversely take the largest odd $n_0\le1/(2d)$, independent paid bits of mean $p_g=1/2-b-1/(4n_0)\in[0,1]$ even for $n_0=1$, and $\mu_i=1/2+\sum_{r\le n_0}z_{i,r}/(4n_0)$ for two sign vectors $x,y$. Use offsets $(\mu_i-1/2)/d$ in \eqref{eq:affine}, valid since absolute displacements sum to at most $1/2$. Negative sums give $\mu_i\le p_g+b$, positive sums give $\mu_i\ge p_g+b+1/(2n_0)\ge p_g+b+d$. A separator has expectation $P(x,y)$ of degree at most $L$ (each tuple uses $L$ affine factors), strictly positive for two positive sums and strictly negative otherwise. With true coded $-1$, false $+1$ and majority the sum's sign, oddness gives
\begin{equation}\label{eq:majority}
 \boxed{\operatorname{sgn}[-P(-x,-y)]
 =\operatorname{MAJ}_{n_0}(x)\wedge\operatorname{MAJ}_{n_0}(y).}
\end{equation}
Degree is unchanged, so $L=\Omega(\log n_0)$ \citep[Thm.~1.10]{sherstov2013}.

\subsection{A finite dual certificate}\label{sec:finite-dual}
\textbf{Reflecting a moment vector.}
For an integer $k\ge1$ take $B=101^2$, $s_i=B^i$ and $w_i=B^{-i^2/2}$, $0\le i\le k$. We want to move signed masses from negative to positive nodes while keeping their first $k$ moments and total mass. Set
\[
 V_{hi}=B^{-(h-i)^2/2},\qquad J_{hi}=(-1)^h\ind_{\{h=i\}},\qquad T=V^{-1}JV.
\]
In row-sum norm $\|V-I\|_\infty\le2\sum_{j\ge1}101^{-j}=1/50$. The inverse series therefore gives
\[
 T-J=V^{-1}(JV-VJ),\qquad
 \|T-J\|_\infty\le\frac{2\|V-I\|_\infty}{1-\|V-I\|_\infty}\le2/49<1/20.
\]
Put signed masses $w_i a_i$ at $\pm s_i$ in $\mu_a^\pm$. Since $B^{-h^2/2}w_i s_i^h=V_{hi}$, for $0\le h\le k$,
\[
 B^{-h^2/2}\int x^h\,\dd\mu_a^+(x)=(Va)_h,\qquad
 B^{-h^2/2}\int x^h\,\dd\mu_a^-(x)=(JVa)_h.
\]
The identity $VTa=JVa$ gives the direction of the transfer. Place coefficients $Ta$ on the positive nodes to match $\mu_a^-$ through degree $k$.

\textbf{Positive masses in the positive quadrant.}
Let $e,o$ indicate even and odd indices and $\mathbf1=e+o$. Start with the positive measure outside the positive quadrant
\[
 \mu_e^-\otimes\mu_{\mathbf1}^++\mu_{\mathbf1}^+\otimes\mu_e^-+\mu_o^-\otimes\mu_o^- .
\]
Transfer each negative coordinate. The resulting masses $w_iw_j c_{ij}$ at $(s_i,s_j)$ match through degree $k$ per variable, with
\[
 c_{ij}=(Te)_i+(Te)_j+(To)_i(To)_j.
\]
Replacing $T$ by $J$ gives $e_i+e_j+o_io_j\ge1$. Each of the first two terms changes by at most $1/20$. Expanding the product around $Jo=-o$ gives
\[
 |c_{ij}-(e_i+e_j+o_io_j)|\le 2/20+(2/20+1/400)=0.2025<1 .
\]
Thus every $c_{ij}$ is positive.

\textbf{Normalization.}
The common constant moment is the total mass on either side. Dividing both measures by it gives probability laws, precluding strict polynomial separation through total degree $k$. If $B^k\le n_0$ all nodes are attainable odd sums, so $L_{\rm critical}>\floor{\log_B n_0}$, independently proving the converse since $n_0\asymp1/d$.

\textbf{From moments to rows.}
For finite budgets take $k=L$ and send signed nodes $s$ to offsets $(1+s)/2$. This affine map preserves moment matching. The minimum offset is at most zero outside the positive quadrant and at least one inside it. Equal negative odd-index nodes (including index one) give the low prior tie mass $\tau_0>0$.

The absolute offsets sum to at most $D_L$. Thus \eqref{eq:affine} gives matching $L$-row laws whenever the following bound holds.
\[
 D_L=1+B^L,\qquad d\le d_L=1/[64(1+B^L)].
\]
For $d_2=1/64$ use the explicit priors with $D_2=22,\tau_0=7/32$.

\subsection{Retaining the winner in part (a)}
Lemma~\ref{lem:paired} gives the upper bound. For the converse, hide one family of size $M\ge2$ at a time. The low experiment must preserve its selected minimizer while averaging to the same observations as the high experiment.

\textbf{Two labels.}
Each unique minimum has low mass $(1-\tau_0)/2$ by symmetry. At posterior probability $p$ on label one, allocate it the following share of the tie mass, splitting each tie proportionally.
\[
 \frac{1-\tau_0}{2}\le p\le\frac{1+\tau_0}{2},\qquad
 0\le p-\frac{1-\tau_0}{2}\le\tau_0 .
\]
The explicit two-row priors give $[25/64,39/64]$. Give the other label the rest. Divide joint masses by label probabilities to condition on the low witness. Sample the high prior independently.

\textbf{Antipodal pairing for $M\ge3$.}
Require $\max p_i\le1/2$, tightened to $M^{-1/3}$ for $M\ge8$. Partition the unit circle into consecutive half-open arcs of lengths $p_i$. A uniform point and its antipode select distinct labels, each with marginal $p$. Lengths of intersections with antipodal arcs give measurable unordered pair probabilities $a_{ij}$ satisfying
\[
 p=\sum_{i<j}a_{ij}(e_i+e_j)/2,\qquad
 \Prob(\{i,j\}\mid\text{winner }i)=a_{ij}/(2p_i)\quad(i<j,\ p_i>0).
\]
On each incident pair use equal tie splitting under the low prior and condition on the given winner. At zero mass, including after exhaustion, any partner and this conditional recipe suffice. Each component retains its minimizer. The high experiment draws the marginal pair and high prior. Independent outside bits of mean $1/2+d$ preserve block equality.

\textbf{Likelihood control.}
Draw pair and offsets once per block. For any two components compare row densities relative to fair bits on the union of their pairs. Other bits agree. One affine factor differs from one by at most $2D_Ld$, at most two others by $2d$. Since $D_L\ge22$, $d\le1/64$ and $D_Ld\le22/64$, each density $f$ satisfies
\[
 f\ge (1-44/64)(1-2/64)^2>1/4,\qquad
 |f-1|\le (1+2D_Ld)(1+2d)^2-1\le3D_Ld.
\]
Both densities lie within $3D_Ld$ of one. For either ordering $f,g$, integration with respect to the fair law therefore gives
\[
 \int\frac{(f-g)^2}{g}\le 4(6D_Ld)^2=Gd^2,\qquad G=144D_L^2.
\]
Multiplication for $l=L$ free or $l=q$ paid rows bounds the likelihood second moment by $(1+Gd^2)^l\le e^{Gld^2}$. Padding is valid since unused paid rows are conditionally independent of prior purchases and the opposite family given the component. Joint convexity of chi-square (perspective $v^2/w$) preserves the bound under any coupling of mixing weights, so $\int Q_i^2/Q\le e^{Gld^2}$.

\textbf{When to reset.}
At exit reset uniformly. Before this reset the collision exceeds the applicable threshold below.
\[
 \begin{cases}
 1+\tau_0^2 & M=2,\\
 M(1+1/(M-1))/4\ge9/8 & 3\le M\le7,\\
 M^{1/3} & M\ge8 .
 \end{cases}
\]
The middle line uses Cauchy--Schwarz on the remaining masses. Since $7^{1/32}<9/8$, take
\[
 \kappa=\min\{1/32,\log(1+\tau_0^2)/\log2\},\qquad
 \omega=\kappa\log M,\qquad\gamma=Gld^2,\qquad\epsilon_L'=\kappa/G.
\]
Both sides update the public posterior with low likelihoods. Only this parameter persists on the high side. Block equality through exhaustion gives \eqref{eq:requests}--\eqref{eq:couple} even with sequential purchases.

\textbf{Placements.}
Use $D=D_{\rm iid}(\pi;K,J)<\infty$ without free ties. For free winners, independent paid means $1/2-b$ make low lists null and frozen high components changed (free means $\ge1/2+d$, constant paid minimizer). Conditional transfer with the current posterior gives \eqref{eq:splice} and \eqref{eq:early}. At $n\le\epsilon_L'y/(150\Delta)$ the request error is bounded by
\[
 \exp(-(149/150)\kappa s\log m)\le e^{-\epsilon_L'y/6},
\]
yielding \eqref{eq:freelb} at $\zeta=\epsilon_L'y$.

For paid winners use independent free means $1/2+d+b$. High components are null with constant free minimizer, low lists have predictable paid minimizers and gain $\ge b+d$. Restart high at deterministic windows. Averaging frozen ARLs preserves $A$ and supplies a window. Freeze low there with uniform first index and transfer by prefix domination. At positive $n=\floor{\min(x,\epsilon_L'z)/(16\Delta)}$ the stopped comparison gives
\[
 15/16\le\Delta D/(\epsilon_L'z)+D/(n+1),
\]
hence $\min(x,\epsilon_L'z)\le160\Delta D$ also for zero floors by $D\ge1$. Omit singleton constructions. Since $0<\epsilon_L'\le1$, $W_r(\epsilon_L'y)\ge\epsilon_L'W_r(y)$ also after truncating both costs at $x$. Combine with \eqref{eq:base} for $c_L=\epsilon_L'/400$.

\subsection{Quantitative separation above the critical row count}\label{sec:quantitative}\label{sec:quant-sep}
\textbf{Part (d).}
Write $u=\log(1/d)$, $c=1/(32\log B)$. With $\epsilon_d$ defined in \eqref{eq:margin}, we prove for every $L\ge4(J_0+1)$
\begin{equation}\label{eq:sampleupper}
 D_{\mathrm{iid}}^{*,\cup}(J)
 \le\min\{A,(\log A+\epsilon_d)/\epsilon_d^2\}
 \le\min\{A,\exp(O(\log^2(1/d)))\log A\}.
\end{equation}
Fix $\eta\in(0,2)$ and $C_\eta>0$. For $0<d\le d_0(\eta,C_\eta)$
as in \eqref{eq:dthreshold}, uniformly over $b\in[0,1/4]$ and integers
\begin{equation}\label{eq:samplewindow}
 \boxed{4(J_0+1)\le L\le C_\eta d^{-2+\eta}},
\end{equation}
there are block mixtures in the respective hulls with total variation
$\delta_d$ such that, for $u=\log(1/d)$, $B=101^2$ and $c=1/(32\log B)$,
\begin{equation}\label{eq:sampleseparation}
 \begin{aligned}
 \epsilon_d&\le\operatorname{dist}_{\TV}(\mathcal C_{0,L},\mathcal C_{1,L}(d))
 \le\delta_d\le\tfrac12 e^{-c\eta^2u^2/2},\\
 D_{\mathrm{iid}}^{*,\cup}(J)&\ge A/(1+A\delta_d).
 \end{aligned}
\end{equation}
\textbf{Score.}
Clearing the denominators in part (c) gives, with $P_{\pm i}=P_\pm(t_i)$,
\begin{equation}\label{eq:cleared}
 Q=P_{+1}P_{+2}-P_{+1}P_{-2}-P_{-1}P_{+2}-3P_{-1}P_{-2}.
\end{equation}
Each denominator is at least $\prod_j a_j^2$ by using $P_+(t)$ for $t\ge0$ and $P_-(t)$ for $t<0$. Thus $Q\le-(4/5)\prod_j a_j^4$ on nulls and $Q\ge(3/5)\prod_j a_j^4$ on changes. For each product use $4(J_0+1)$ distinct rows, reusable across terms. Replace $t_i\pm a_j$ by the corresponding free minus paid loss minus $b+d/2$, shifted by $\pm a_j$. Independence gives unbiasedness, each factor has magnitude $\le2+a_j$, and absolute coefficients sum to six. Hence
\begin{equation}\label{eq:margin}
 X=\frac{\widehat Q}{6\prod_{j=0}^{J_0}(2+a_j)^4}\in[-1,1],
 \qquad \epsilon_d=\frac1{10}\prod_{j=0}^{J_0}
 \left(\frac{a_j}{2+a_j}\right)^4
\end{equation}
has conditional means $\le-\epsilon_d$ and $\ge\epsilon_d$ respectively. Since $\log a_j=-u+(j-1)\log2$, $a_{J_0}<4$ and $J_0=u/\log2+O(1)$,
\begin{equation}\label{eq:marginlog}
 \log(1/\epsilon_d)=4(J_0+1)u-2J_0(J_0+1)\log2+O(J_0+1)
 =\frac2{\log2}u^2+O(u).
\end{equation}
Ignore extra rows. Projection cannot increase TV, and integrating level sets of $X+1\in[0,2]$ shows the mean gap $2\epsilon_d$ under mixtures requires TV at least $\epsilon_d$. In (b) use factor $e^{\epsilon_d X_t}$ with null mean $\le e^{-\epsilon_d^2/2}$, changed log drift $\ge\epsilon_d^2$ and overshoot $\le\epsilon_d$. The stopped suffix bound and independent clock give \eqref{eq:sampleupper}.

\textbf{Truncated matching.}
Set $c_*=1/(4B)$ and
\begin{equation}\label{eq:dthreshold}
 \begin{aligned}
 u_0&=\frac1\eta\max\{4\log B,4\log(64C_\eta),\sqrt{32\log B\log(8/c_*)}\},\\
 d_0(\eta,C_\eta)&=e^{-u_0},\qquad c=1/(32\log B),\qquad I_d=e^{-c\eta^2u^2}.
 \end{aligned}
\end{equation}
For $0<d\le d_0$ take the priors of Section~\ref{sec:finite-dual} mapped as in (a) with
\begin{equation}\label{eq:truncdegree}
 k=\floor{\eta u/(4\log B)},\qquad B^k\le e^{\eta u/4}=d^{-\eta/4}.
\end{equation}
Then $k\ge1$, $k+1>\eta u/(4\log B)$ and $dB^k\le d^{1-\eta/4}\le\sqrt d\le1/B<1/64$ since $u\ge u_0>2\log B$. Denote the low and high offset priors by $\nu_0,\nu_1$. Use $P_\theta$ from \eqref{eq:affine} with $\theta=(x,y)$ and independent paid mean $1/2-b\in[1/4,1/2]$. Each free atom has probability $\ge15/64$ since $2d(|x|+|y|)\le4dB^k\le1/16$. Hence $Q_i=\int P_\theta^{\otimes L}\dd\nu_i$ belong to the respective hulls by minimum offsets. The low atom $P_*$ at nodes $(-B,-B)$ has mass before normalization $w_1^2=1/B$ out of at most $3(\sum_{i\ge0}101^{-i})^2<4$ since $w_i\le101^{-i}$. Thus
\begin{equation}\label{eq:anchor}
 Q_0\ge c_*P_*^{\otimes L},\qquad c_*=\frac1{4B},\qquad
 g_\theta=\frac{\dd P_\theta}{\dd P_*}-1,\quad
 \E_*g_\theta=0,\quad \|g_\theta\|_\infty\le8dB^k .
\end{equation}
Indeed densities integrate to one. Cancel the paid factor and common quarter. The denominator exceeds $1/2$ and the numerator difference is $\le4dB^k$ in magnitude since offsets differ by at most $(B^k+B)/2\le B^k$ from $(1-B)/2$.

Expanding the product over rows $X_r$ gives
\begin{equation}\label{eq:subset}
 H_S=\int\prod_{r\in S}g_\theta(X_r)\,\dd(\nu_1-\nu_0)(\theta),
 \qquad \frac{\dd(Q_1-Q_0)}{\dd P_*^{\otimes L}}=\sum_S H_S .
\end{equation}
Because $g_\theta$ is affine in $\theta$, moment matching gives $H_S=0$ for $|S|\le k$. For distinct subsets condition on all but a row in their symmetric difference. Under the anchor product one term then has zero mean by \eqref{eq:anchor}, the other is fixed. Orthogonality, domination and $\|H_S\|_\infty\le2(8dB^k)^{|S|}$ give
\begin{equation}\label{eq:chitail}
 \chi^2(Q_1,Q_0)\le c_*^{-1}\sum_S\E_* H_S^2
 \le\frac4{c_*}\sum_{j>k}\binom Lj(64d^2B^{2k})^j .
\end{equation}
For $1\le L\le C_\eta d^{-2+\eta}$, $\eta u/4\ge\max\{\log(64C_\eta),\log B\}$ implies
\begin{equation}\label{eq:tailratio}
 \rho=64Ld^2B^{2k}\le64C_\eta d^{\eta/2}=64C_\eta e^{-\eta u/2}\le e^{-\eta u/4}\le1/2 .
\end{equation}
Using $\binom Lj\le L^j/j!\le L^j$ (zero for $j>L$) yields, even for $k\ge L$,
\begin{equation}\label{eq:trunctail}
 \sum_{j>k}\binom Lj(64d^2B^{2k})^j
 \le\sum_{j=k+1}^\infty\rho^j
 =\frac{\rho^{k+1}}{1-\rho}\le2\rho^{k+1}.
\end{equation}
Since $\eta^2u^2/(32\log B)\ge\log(8/c_*)$,
\begin{equation}\label{eq:chidecay}
 \chi^2(Q_1,Q_0)\le(8/c_*)\rho^{k+1}\le(8/c_*)e^{-\eta u(k+1)/4}
 \le(8/c_*)e^{-\eta^2u^2/(16\log B)}\le I_d .
\end{equation}
Thus $\delta_d=\TV(Q_0,Q_1)\le\sqrt{I_d}/2$ by Cauchy--Schwarz.

\begin{lemma}[Near-saturation by telescoping]\label{lem:near}
In the setting of (b), let $Q_0,Q_1$ be any finite mixtures in the
respective hulls with $\delta_d=\TV(Q_0,Q_1)$. For each union-valid policy,
\begin{equation}\label{eq:near}
 D=D_{\mathrm{iid}}^\cup(\pi;J)\ge\frac{A}{1+A\delta_d}.
\end{equation}
\end{lemma}
\begin{proof}
Take $D<\infty$ and repeat $Q_i$ independently under $\mathbb P_i$ with common initial law and policy.
Define $h_t$ by integrating $(\tau-t)_+$ over fresh $Q_1$ blocks after each history. It vanishes after alarm. On a $P^0$ prefix every frozen alternative is legal since $H=1$. Mixture transfer and monotone convergence give $0\le h_t\le D$ almost surely. Clip to this interval on exceptional histories. Every finite past under either mixture, and every reference prefix extended by either block, is dominated by the corresponding reference prefix. Thus clipping preserves the recursion under both laws even with different supports.

The common observation and policy kernel integrates event probabilities in $[0,1]$, so transcript kernels satisfy $\TV(K_{0,t},K_{1,t})\le\delta_d$. With $I_t=\ind_{\{\tau>t-1\}}$, count the next block once and integrate differences of probabilities of $\{h_t>s\}$ over $0\le s\le D$ (both vanish off survival). This gives
\begin{equation}\label{eq:onestep}
 h_{t-1}=I_t+K_{1,t}h_t,\qquad
 K_{0,t}h_t-K_{1,t}h_t\le \delta_d D I_t .
\end{equation}
Sum under $\mathbb P_0$, using $\sum_{t\le N} I_t=\tau\wedge N$ even with random initial history,
\begin{equation}\label{eq:telescope}
 \E_0 h_N+(1-\delta_d D)\E_0(\tau\wedge N)
 \le\E_0 h_0\le D .
\end{equation}
If $\delta_d D\ge1$ the claim follows. Otherwise monotone convergence yields $\E_0\tau\le D/(1-\delta_d D)<\infty$. Freeze nulls through $N$ and splice as in \eqref{eq:union}. The reference change is conditionally i.i.d., giving $B_D=4\floor{2D}e^{4\floor{2D}Ld^2}$ independently of $N$. Hence
\begin{equation}\label{eq:nearsplice}
 A\le\E_0(\tau\wedge N)+B_D\mathbb P_0(\tau>N).
\end{equation}
The tail vanishes, giving $A\le D/(1-\delta_d D)$.
\end{proof}
Taking infima and using the independent clock bounds $D_{\rm iid}^{*,\cup}(J)/A$ between $(1+A\delta_d)^{-1}$ and one. For each fixed $p>0$ and $2\le A\le d^{-p}$, $A\delta_d\le e^{pu-c\eta^2u^2/2}/2\to0$. With \eqref{eq:marginlog} this proves (d) uniformly in $b,L$ in \eqref{eq:samplewindow}, eventually nonempty since $C_\eta e^{(2-\eta)u}$ dominates $O(u)$, with $Ld^2\le C_\eta d^\eta\to0$.

For larger $A$, from almost every surviving $\mathbb P_0$ history the $\mathbb P_1$ continuation alarms within $\floor{2D}$ blocks with probability at least $1/2$ by Markov. Before projection the second moment is at most $(1+I_d)^{\floor{2D}}$. Section~\ref{sec:bits}'s window argument gives finite $\E_0\tau$, hence $\E_0\tau\ge A$ by \eqref{eq:nearsplice}, and delay at least $\log(1+AI_d)/(10I_d)$ by its last bound.

\subsection{Tied changes and a quadratic score}
\begin{proposition}[Fourth-power frontier]\label{prop:tie}
For $q=L\ge2$, $H=1$, $m=2$, strict conditional i.i.d.\ rows,
union validity and tied changed free risks, put
$I_{\rm tie}=Ld^2\wedge L^2d^4$ and
$B_{\rm tie}=1\vee[\log(1+AI_{\rm tie})/I_{\rm tie}]$.
Then
$B_{\rm tie}/4000\le D_{\rm tie}^*\le1600 B_{\rm tie}$.
For $L=1$ the exact union value is $A$.
\end{proposition}
\begin{proof}
Use local coordinates $s_t=(\mu_1+\mu_2)/2-P_t-b$,
$u_t=(\mu_1-\mu_2)/2$, suppressing $t$.
For $Q=ds-u^2-d^2/2$, the null $s\le|u|$ gives
$Q\le-d^2/6-u^2/4$ since $d|u|\le d^2/3+3u^2/4$.
The tied change has $u=0,s\ge d$ and $Q\ge d^2/2$.
Use all rows for $\widehat s$, and disjoint halves of sizes
$\floor{L/2},\ceil{L/2}$ for the mean free half-differences
$\widehat u_i=u+E_i$. Then $\widehat Q=d\widehat s-\widehat u_1
\widehat u_2-d^2/2$ is conditionally unbiased. Each $E_i$ has proxy
at most $1/L$ since the groups have size at least $L/3$.
The same proxy works for $\widehat s-s$ by range two.
Independence gives
$\operatorname{Var}(\widehat u_1\widehat u_2\mid\HH_{t-1})
\le2u^2/L+1/L^2$ by expanding the centered product.

For $|t|<L$, conditioning on $E_1$ gives
$\E e^{tE_1E_2}\le\E e^{t^2 E_1^2/(2L)}\le(1-t^2/L^2)^{-1/2}$
conditionally on the past. Indeed insert an independent standard normal
$Z$ in $\E e^{tZE_1/\sqrt L}$ and integrate in the other order,
using the proxy then the Gaussian integral by completing the square.
The linear part $d(\widehat s-s)-u(E_1+E_2)$ has proxy at most
$5(d^2+u^2)/L$ by the scale triangle inequality. Cauchy--Schwarz
and $-\log(1-x)\le2x$ for $0\le x\le1/2$ imply for $|\lambda|\le L/4$
$\log\E_{t-1}e^{\lambda(\widehat Q-Q)} \le5\lambda^2(d^2+u^2)/L+2\lambda^2/L^2 $.
With $\lambda=L\min(1,Ld^2)/128$ the right side is at most
$7\lambda(d^2+u^2)/128$. Thus $\ell_t=\lambda\widehat Q$
has null exponential moment at most one and changed log negative
moment at most $-I_{\rm tie}/512$ at exponent one, since
$\lambda d^2=I_{\rm tie}/128$. Cross $A$ by the scalar uncapped
recursion, using \eqref{eq:optional} and \eqref{eq:window} with
$B_P=0$, $\alpha=1$, $\delta=I_{\rm tie}/512$.
For $AI_{\rm tie}\ge1$ the multiplier is at most
$1+512(1+1/\log2)<1600$. Below one use fresh geometric stopping
and $\log(1+t)\ge t\log2$ for $0\le t\le1$.

For necessity let $t=Ld^2\le1$. Use complementary free bits, fair
on change and with first mean $1/2\pm d$ under a null, choosing the
sign uniformly anew each block. Paid bits have common independent
mean $1/2-b-d$. Each frozen prefix is legal with a finite free budget.
For $L=1$ the averaged null equals the tied change, proving the
claim by \eqref{eq:union}. For larger $L$ the infinite averaged null
has mean wait at least $A$ if $D<\infty$. Indeed splice after $n$ as
in \eqref{eq:union}. If the averaged mean is finite its tail vanishes,
and otherwise the assertion holds directly.

Under the tied product law the averaged null block likelihood $R$ has
$\E R^2=\{(1+4d^2)^L+(1-4d^2)^L\}/2,$ $R\ge(1-4d^2)^{L/2}\ge e^{-8t/3}$.
The second moment follows by multiplying diagonal and opposite-sign
bit moments. The lower bound is the geometric mean of the two likelihoods
and uses $-\log(1-v)\le v/(1-v)$. Keeping even binomial terms gives
$\E(R-1)^2\le\cosh(4t)-1\le t^2(\cosh4-1)$.
The reverse chi-squared divergence is $\E[(R-1)^2/R]\le400t^2$
since $e^{8/3}(\cosh4-1)<400$.
For $t\ge1$ use the ordinary paid-bit comparison with exponent $4t$.
Thus in either case the changed-to-null second moment over $u$ blocks
is at most $e^{400I_{\rm tie}u}$, also after projection. Restart the
tied alternative at every deterministic time using $P^0$ prefixes
and domination. The residual argument following \eqref{eq:base}
with $I=400I_{\rm tie}$ gives the lower bound.
\end{proof}

\subsection{Randomization and full retention}\label{sec:separate}
\textbf{Proof of Theorem~\ref{thm:det}.}
Minimize delay under uniform ARL in Section~\ref{sec:model}, with deterministic initialization, purchases and stopping given the possibly random public history. Put $N=\ceil{e^{16Ld^2}}$. We show
\begin{equation}\label{eq:detpaths}
 D_{\rm det}^*\ge\min\{\ceil A,1+sk\},\qquad k\in\{\floor{(\log_2m)/L},\floor{\log_Nm}\}.
\end{equation}
For $k=0$ use the first-block floor. Otherwise construct immediate changes with zero paid losses. In each of at most $s$ segments of length $k$ through $n=\min\{\ceil A-1,sk\}$ (last possibly partial), one column minimizes all realized free averages at values $\le b$. Freeze these arrays at time zero, choosing the first such column per segment, and continue with zeros retaining the last witness. This gives nulls with zero centered contrasts and at most $K$ switches. For each initial history choose the lexicographically first covered prefix alarming by $n$, or zeros if none. Finiteness and common deterministic maps ensure measurability, even with adaptive purchases. If almost every history admitted such an alarm, this null with common initial law would have mean $\le n<A$. Thus on a set of positive initial probability every changed realization survives, giving essential supremum at least $n+1$.

For $k=\floor{(\log_2 m)/L}$, index columns by all $2^{Lk}\le m$ strings (duplicate as needed). In each successive segment draw a fresh uniform string $Z$. Column $v$ reports $Z_r\oplus v_r$ at row position $r$. Column $Z$ vanishes, yet each fixed column conditionally has independent fair bits per block, proxy $1/(4L)$ and gain $1/2\ge b+d$.

For $k=\floor{\log_N m}$ use all $N^k\le m$ words, again duplicating. Set
\begin{equation}\label{eq:detcounts}
 l_0=\floor{Lb},\qquad
 l_1=l_0+\ceil{\frac{L(b+d)-l_0}{1-1/N}},\qquad w=l_1-l_0 .
\end{equation}
The ceiling argument lies in $(0,2(L/2-l_0)]$, so $0\le l_0<l_1\le L$. Each block draw a fresh uniform symbol. A word matching at this segment position has ones exactly in the first $l_0$ rows, others in the first $l_1$. Repeat words across segments. The realized word attains $l_0/L\le b$. Each average is $l_1/L-(w/L)U$ with conditional $U\sim\Be(1/N)$ and mean $[l_0+(1-1/N)w]/L\ge b+d$ for the average.

Write $t=Ld^2$. For $L\le4$ the range proxy is $\le1/4\le1/L$. For $L\ge5$ and $t\ge1/4$, $Ld=t/d\ge1$, $N\ge3$ and $w\le(3/2)(Ld+1)+1\le4Ld$. Lemma~\ref{lem:rare} gives proxy $w^2/(L^2\log N)\le1/L$. For $t<1/4$, $N\ge3$ gives $w\le(3/4)\sqrt L+5/2\le2\sqrt L$, while $N=2$ forces $t\le(\log2)/16$, hence $w\le2Ld+3\le(\sqrt{\log2}/2)\sqrt L+3\le2\sqrt L$. Both give range proxy $w^2/(4L^2)\le1/L$. Zero paid losses ensure symmetric concentration and contrast proxy $\le1/L\le4/q$.

For $m\ge N$ (automatic under free locality for $m\ge2$ by $e^{16Ld^2}\le m$ and integrality), $\floor{\log_Nm}\ge(\log m)/(2\log N)$ and $\log N\le16Ld^2+\log2$. Hence, also trivially for $m=1$,
\begin{equation}\label{eq:detrate}
 D_{\rm det}^*\gtrsim 1\vee\min\{A,s\log m/(1+Ld^2)\}.
\end{equation}
At $q=L$ and fixed $d>0$, $Ld^2/(1+Ld^2)\ge d^2/(1+d^2)$. Combine with \eqref{eq:base} and \eqref{eq:paidlb}, taking the maximum to cover one third of the truncated sum. Deadline or the schedule with fixed purchase order is deterministic. Thus Theorem~\ref{thm:main} under \eqref{eq:local} yields, also in the symmetric subclass,
\begin{equation}\label{eq:detmatch}
 D_{\rm det}^*\asymp_d D_{0,L}^*\asymp_d
 1\vee\min\{A,(v+z+s\log m)/(Ld^2)\}.
\end{equation}
Indeed $y=s\log m\ge x$ saturates both costs. Otherwise $W_0(y)=\max(\sqrt y,y)$ equals $y$ for $y\ge1$. Below one, $v\ge\log2$ for $x\ge1$ or $v\ge x\log2$ for $x<1$ absorbs the truncated difference.

\begin{remark}[Purchases and the limit of blockwise coverage]\label{rem:obstruction}
For $q<L$, $d\le(L-q)/L$, give all free columns common i.i.d.\ bits of mean $b+d$ with zero paid losses on change. Given the free block and past, simulate deterministic zero-paid purchases before sampling. On the null set each paid column to one on the same $L-q$ unvisited rows and zero elsewhere. Induction gives identical observations with tied free risks and null gain $\le b$. A hypothetical uniform purchase count is hypergeometric regardless of the free block. Its average has proxy $1/(4q)$ since the mean product of $q$ positive exponential factors without replacement is bounded by the power of their mean. Indeed averaging extremes preserves their sum and increases their product, so the elementary symmetric sum cannot decrease as they converge to equality. Apply the independent range bound and add the free proxy. ARL therefore forces $D_{\rm det}^*\ge A$.

For deterministic null coverage of complete realized arrays (including unpurchased losses) at $L=H=1$, $b=K=0$, one fixed witness must satisfy $X_{t,i}\le Y_t$ (free versus paid loss) throughout. Under change the difference has conditional mean $\ge d$ and upper bound one. Iterating conditional probabilities $\le1-d$ and taking a union bound gives coverage through $n$ at most $m(1-d)^n$. Constant probability thus lasts $O((1+\log m)/d)$ blocks, or $O((\log m)/d)$ for $m\ge2$.
\end{remark}

\newcounter{fixedpart}
\renewcommand{\thefixedpart}{\getrefnumber{prop:fixed}(\alph{fixedpart})}
\noindent\refstepcounter{fixedpart}\label{prop:fixed-a}\textbf{Proposition~\thefixedpart} \emph{(Sufficient calibration for fixed retention).}
Allow general $m,H,K,J,b,d$ and $1\le q\le L$ as in Appendix~\ref{sec:model}, without richness or locality. Use Algorithm~\ref{alg:audit} at one scale with uniform initialization and purchases, $R_0=0$, the usual paid update, cap \eqref{eq:cap} and ordinary continuation probability $e^{-U_t/h}$. Take full free steps $(p_{t+1},a_t)=\step(p_t,A_t,\etaf)$. For $C,h\ge1$ assume fixed $\lambda,\etaf,\etal>0$ and normalization $\psi$ satisfying both moment bounds in \eqref{eq:two} for some $\beta,\theta>0$. For exact witnesses put $\alpha=\lambda/\etaf$, $\beta_m=\alpha d_m$ and $g_m=\log((1+e^{\beta_m})/2)$. Then
\[
 \Prob_\infty(\tau>n)\ge\exp\{-(Kg_m+ne^{\beta_m}/C)/h\},\qquad
 \E_\infty\tau\ge Ch\exp(-\beta_m-Kg_m/h).
\]
Hence $C\ge C_*=\max\{1,(A/h)e^{\beta_m+Kg_m/h}\}$ certifies ARL and, if $Kg_m/h\le r$, \eqref{eq:contract}. The changed-window bound \eqref{eq:window} holds at the chosen cap.

\textbf{Proof of part (a).}
Put $a_i(p)=e^{\alpha D_m(e_i,p)}\in[1,e^{\beta_m}]$, $F_i(R,p)=\log(1+Ra_i(p)/C)$. For predictable witness $i$, Lemma~\ref{lem:path} at $\xi=1$ gives
\[
 \Rtil_t a_i(p_{t+1})\le(1+R_{t-1})a_i(p_t)e^{\ell_t^0}.
\]
Jensen and $\E^\circ_{t-1}e^{\ell_t^0}\le1$ bound the expected raw increase by
\[
 \E^\circ_{t-1} F_i(\Rtil_t,p_{t+1})-F_i(R_{t-1},p_t)
 \le\log\left(1+\frac{a_i(p_t)}{C+R_{t-1}a_i(p_t)}\right)\le e^{\beta_m}/C.
\]
Clipping removes $\log((C+a\Rtil_t)/(C+aR_t))\ge U_t$ by monotonicity in $a=a_i(p_{t+1})\ge1$. Switching adds at most $\log((C+Re^{\beta_m})/(C+R))\le g_m$ since $R\le C$. Telescoping from zero to a nonnegative value gives
\[
 \E^\circ\sum_{t\le n}U_t\le Kg_m+ne^{\beta_m}/C .
\]
Use \eqref{eq:density}, Jensen and geometric summation with $1-e^{-e^{\beta_m}/(Ch)}\le e^{\beta_m}/(Ch)$.
The proof of \eqref{eq:window} uses only predictable starts and the paid update, so applies at this cap. Approximation multiplies the raw bound by $e^{\lambda\delta_t}$, adding at most $\lambda\delta_t$ to the log potential. Replace $Kg_m$ by $Kg_m+\lambda\Vef$.

\textbf{Proof of Proposition~\ref{prop:fixed}(b).}
Under the stated binary specialization ($H=1$, $K=J=b=0$, fixed $L,q,d$), put $n=\log m$, $A=n^3$. Suppress subscripts on arbitrary time-constant deterministic $(\lambda_m,\psi_m,\eta_m,C_m,h_m)\in(0,\infty)^5$, with $\eta=\etaf$. Use conditionally i.i.d.\ rows and purchased mean as paid score. Set $\epsilon=1/(128L)$, $\rho=4^{-L}/2$, $\eta_0=2\log(1+1/\rho)/\epsilon$.

\emph{Diffuse weights, $\eta\le\eta_0$.}
For $N_0=\floor{n/(2\eta_0)}$ blocks use independent fair free bits and paid zeros on immediate change. In the shifted update $\kappa\le e^\eta$ since this value gives total mass at least one. Hence $p_{t,i}+1/m\le2e^{(t-1)\eta}/m\le2/\sqrt m$. Conditionally $\ip{p_t}{A_t}$ has mean $1/2$ and proxy $\sum_i p_{t,i}^2/(4L)\le1/(2L\sqrt m)$. Lemma~\ref{lem:path} and exponential Markov give
\[
 \Prob\{\exists t\le N_0:a_t>3/4\}\le N_0e^{-L\sqrt m/16}=o(1).
\]
If $D<N_0/2$, alarm by $N_0$ has probability at least half. Generate data before independent coins. Scores and incoming states ignore coins, so the expected conditional alarm probability $1-\exp(-\sum U_t/h)$ restricted to good data is $\ge1/2-o(1)$.

\emph{One-dimensional update.}
Make losses $A_{t,i}=A_t(f_i)$ identical for $i>1$, denoting them by $A_{t,>1}$. Symmetry and uniqueness preserve equal remaining weights. For $u=1/m$, $x=p_{t,1}+u$, $z(x)=\log(x/(2-x))$, let $Z_t=z(x)$ with endpoints $z_-=-\log(2m-1)$, $z_+=\log((m+1)/(m-1))$. Candidate $y\in[u,1+u]$ leaves $(2-y)/(m-1)$ per remaining shifted mass. The objective is
\[
 f(y)=(y-u)A_{t,1}+(1-y+u)A_{t,>1}
 +\frac{y\log(y/x)+(2-y)\log((2-y)/(2-x))}{\eta}.
\]
Differentiation gives
\[
 \eta f'(y)=\eta(A_{t,1}-A_{t,>1})+z(y)-z(x),\qquad \eta f''(y)=1/y+1/(2-y)>0.
\]
Zero interior derivative, nonnegative left or nonpositive right derivative give
\begin{equation}\label{eq:fixedwalk}
 Z_{t+1}=\operatorname{clip}_{[z_-,z_+]}
    \bigl(Z_t+\etaf(A_{t,>1}-A_{t,1})\bigr).
\end{equation}

\textbf{Exploitation.}
Start each cycle after $S$ blocks with $Z_{S+1}\le z_0=z(2/m)=-\log(m-1)$ (initially equality). Take $m\ge3$, $n\ge4\eta_0$. For $N=\floor{n/(2\eta)}\ge n/(4\eta)\ge1$ deterministic blocks use $A_{t,1}=Y_{t,1}^{(q)}=0$, $A_{t,>1}=1$. The true witness now wins every block, but its weight stays small. No projection binds since the log odds increase to at most $z_0+n/2<0<z_+$. For $0\le j\le N$,
\[
 x_j=p_{S+j+1,1}+u
 =\frac{2e^{Z_{S+1}+j\eta}}{1+e^{Z_{S+1}+j\eta}}
 \le\frac{2\sqrt m}{m-1+\sqrt m}\le\frac2{\sqrt m}.
\]
For $1\le j\le N$, $Q_j=1+x_{j-1}(e^\eta-1)/2$ yields multipliers $e^\eta/Q_j,1/Q_j$. Nonnegativity of the divergence $\eta x_j-2\log Q_j$ gives
\[
 a_{S+j}=1+u-2\log Q_j/\eta\ge1+u-x_j\ge1-2/\sqrt m>3/4
\]
eventually, uniformly even as $2\log Q_j/\eta\to x_{j-1}$ for fixed input and $\eta\downarrow0$.

The retained level and $[\log((C+(1+R)e^\ell)/(2C))]_+$ increase weakly in $R,\ell$. From any $R\ge0$ each full $N_0$ subwindow therefore dominates every good changed path from zero by induction, even with negative increments. Each such subwindow has alarm probability at least $1/2-o(1)\ge1/3$, also at random starts by partitioning on time.

\textbf{Recharge by a reflected walk.}
At $B=S+N$, $Z_{B+1}=Z_{S+1}+N\eta>z_0$ since $z_0-z_-\le\log(5/2)<1<N\eta$. Until $T=\inf\{k\ge0:Z_{B+k+1}\le z_0\}$ give $f_1,g_1$ common fresh fair bits $X_{t,r}$ independent across rows and blocks and of policy draws, others their complements. Restart after $B+T$ without resetting either state. This public free-history kernel continues after hypothetical alarms, making boundaries stopping times inductively. Risks tie during recharge and $f_1,g_1$ attain zero in exploitation, so $G_t=0$ with fixed witness $f_1$.

Measure distance from the upper endpoint. Set $B_0=z_+-z_0=\log(m+1)$ and $W_0=z_+-Z_{B+1}$. For $k<T$, $t=B+k+1$ and row mean $\bar X_t$, put
\[
 \varepsilon_t=\eta(2\bar X_t-1),\qquad W_{k+1}=(W_k+\varepsilon_t)_+ .
\]
Freeze the walk thereafter. By \eqref{eq:fixedwalk}, $W_k=z_+-Z_{B+k+1}$ before passage. Lower clipping below $z_0$ preserves passage, so $T$ is the first crossing of $B_0$. Retaining overshoot gives $W_{k\wedge T}\le B_0+\eta$.

The increment has conditional symmetry and variance $\eta^2/L$. Since $(W_k+\varepsilon_t)_-\le(\varepsilon_t)_-$, before passage
\[
 \E[W_{k+1}^2-W_k^2\mid\HH_{B+k}]
 =\eta^2/L-\E[(W_k+\varepsilon_t)_-^2\mid\HH_{B+k}]\ge\eta^2/(2L).
\]
Sum to $k\wedge T$ and use the overshoot bound to get
\[
 \frac{\eta^2}{2L}\E[k\wedge T\mid\HH_B]\le(B_0+\eta)^2-W_0^2 .
\]
By monotone convergence and $B_0+\eta_0\le n+\log2+n/4\le2n$,
\[
 \E[T\mid\HH_B]\le 2L(B_0+\eta_0)^2/\eta^2\le128LN^2.
\]
Thus the cycle boundaries are finite almost surely.

\textbf{Combining cycles.}
Conditional on entry alive, summing geometric tails including the remainder costs at most $3N_0$ exploitation blocks. Only survivors incur recharge. Their probability is at most $r_N=(2/3)^{\floor{N/N_0}}\le2/3$. Conditioning first at $B$ bounds the expected cycle cost by
\[
 3N_0+128LN^2r_N=O_L(n^2),
\]
since $v^2(2/3)^{\floor v}$ is bounded on $v\ge1$. Entry probability for cycle $j$ is at most $(2/3)^{j-1}$. Tonelli gives ARL $O_L(n^2)$, contradicting $A=n^3$. Thus $D\ge N_0/2$ eventually.

\textbf{Suffix domination for $\eta>\eta_0$.}
Use independent immediate-change bits, free mean $3/4$, paid mean $1/2$. Put $N=\ceil{2n}$, $k=\ceil{32\log n}$, $k'=\ceil{\epsilon k}$. Per block the binomial count of all-zero columns has mean $2\rho m$, so fewer than $\rho m$ has probability at most $e^{-2\rho^2m}$ by the range bound. Otherwise uniform weights there have divergence at most $2\log(1+1/\rho)$ from any incoming state by shifted ratios, giving $a_t\le\epsilon$.

Uniform purchases give independent fair paid bits. With probability at least $1-Ne^{-2\rho^2m}-N^2e^{-qk/8}=1-o(1)$ all blocks are good and all intervals of length at least $k$ through $N$ have purchased mean at least $1/4$. The total contrast is nonpositive for $j\ge k$ and at most $\epsilon j$ otherwise. Thus every length-$j$ log sum satisfies
\[
 \sum_{s=t-j+1}^{t}\ell_s\le\lambda\min(j,k')-j\psi,\qquad 1\le j\le t\le N .
\]
If $D<n$, alarm by $N$ has probability at least half. Some good path and $t\le N$ must have $1-e^{-U_t/h}\ge1/(4N)$. Otherwise, generating observations and purchases before independent coins and summing hazards plus bad probability contradicts this.

\textbf{A null attaining the suffix bounds.}
Repeat groups of $N$ zero blocks then $k'$ blocks with common fair free bits per row and paid complements, independent across rows and blocks. Risks tie. With probability $2^{-Lk'}$ all latter free bits are one. On this event the increments are $-\psi$ then $\lambda-\psi$, so the final suffixes attain the bounds simultaneously.
\[
 \sum_{s=N+k'-j+1}^{N+k'}\ell_s=\lambda\min(j,k')-j\psi,\qquad 1\le j\le N+k'.
\]
From zero the uncapped group sum $Z_{N+k'}$ therefore dominates each changed uncapped sum through $N$ and hence by induction each raw level.

For any incoming null level, even with repeated clipping, \eqref{eq:amgm} gives
\[
 \sum_{\rm group}U_s^{\rm null}\ge[\log(Z_{N+k'}/C)]_+/2\ge U_t^{\rm ch}/2.
\]
Since $1-e^{-v/2}\ge(1-e^{-v})/2$ for $v\ge0$, conditional group alarm probability is at least $2^{-Lk'}/(8N)$. With $k'\le\epsilon(32\log n+1)+1$, mean wait is bounded by
\[
 8N(N+k')2^{Lk'}=O_L(n^{2+(\log2)/4})=o(n^3),
\]
which contradicts ARL. Thus $D\ge n$ eventually, giving $D\ge n/(8\eta_0)$ in either regime.

For $m\ge8$, $p_i\le1/2$ in \eqref{eq:hidden} gives $1/2-d\ge1/4$ and $1/2+dp_i/(1-p_i)\le3/4$ even at $d=1/4$, the only use of $a_md\le1/4$. Eventually $La_m^2d^2\le(\log m)/16$. The free converse and unrestricted upper bound with $y=(q/L)n$, $z=0$, $v=O(\log n)$ and $x=n^3\Delta$ give $D_{\infty,q}^*=\Theta_{L,q,d}(\sqrt{\log m})$.

\subsection{Approximate witnesses}
\begin{corollary}[Cumulative excess]\label{cor:approx}
For the lower bound assume binary richness and \eqref{eq:local} as in
Theorem~\ref{thm:main}. The upper bound requires neither assumption.
For $0\le V<\infty$, keep the null gain bound and require a predictable
path $i_t$ with at most $K$ switches and
$\sum_{t\ge1}(\risk_t(f_{i_t})-F_t)\le V$ almost surely.
Use the corresponding legal prefixes. With $\Vef$ as in
Section~\ref{sec:null}, put $\yef=y+qd\Vef$. Then
$\frac1{400}\left(1\vee\frac{M_r(\yef)}{\Delta}\right) \le D^*_{r,q}(V) \le200\left(1\vee\frac{M_r(\yef)}{\Delta}\right)$.
For $m=1$ the class is unchanged for every admissible $V$ and $\yef=0$.
\end{corollary}
\begin{proof}
The compensated witness in Section~\ref{sec:null} adds $\lambda\Vef$
and the calibration in Section~\ref{sec:cal} proves the upper bound.
The exact class remains included, so \eqref{eq:base} and
\eqref{eq:paidlb} still apply. For $m=1$ this suffices.
For $m\ge2$ put $t_0=qd\Vef$, $\zeta=y+t_0$, $N=\floor{t_0/(2\Delta)}$.
Use the free experiment in Section~\ref{sec:splice}, but start with
$N$ blocks of fresh independent uniform winners, using uniform $p$
in \eqref{eq:hidden}. Then start the usual posterior experiment with
a separate uniform list of length $s$. Freeze all these entries on the
null side. During the initial blocks let the approximate witness be the
first label of the later list. Its excess per block is at most
$dm/(m-1)\le2d$, so the total is at most $V$. It continues as the list
witness without an extra switch. On splicing earlier, retain the current
witness at the tie. The public law remains a tied change throughout and
has the same moment bounds and restart argument as before.

For $1\le n\le\zeta/(150\Delta)$ the coupling error is zero if $n\le N+1$.
Otherwise only the first $n-N-1$ posterior updates can trigger a discrepancy.
The log error is bounded by
$25Ld^2(n-N-1)-s(\log m)/3 \le(L/q)\{25(\zeta/150-t_0/2)-y/3\} \le-L\zeta/(6q)$.
Here $N+1>t_0/(2\Delta)$. Thus both splice bounds hold at the required
horizons and Section~\ref{sec:invert} applies directly to $\zeta$.
\end{proof}

\subsection{Alternative calibrations}\label{sec:rates}
\begin{proposition}[Practical rates for the optimized scores]\label{prop:rates}
Recalibrate \eqref{eq:algorithm}--\eqref{eq:cap}, including $B_F,B_P$, at the following rates. Both prescriptions give \eqref{eq:contract} and multiplier $40000$ in Section~\ref{sec:cal}, also with compensation, without richness or locality.

For conditionally i.i.d.\ paired rows under both hypotheses fix $\bar\kappa\in[\kappa_q,1]$, $\kappa_q=(1+3q/L)/4$. Use
\begin{equation}\label{eq:iidrate}
 \lambda=\frac{qd}{2\bar\kappa},\quad
 \etaf=Ld,\quad\etal=qd/2,\qquad
 \psi=\frac{\lambda^2\bar\kappa}{2q}
      +\ind_{\{H>1\}}\frac{\lambda\etal}{4q}.
\end{equation}
The oracle log drift is $\ge3\Delta/(16\bar\kappa)$ and \eqref{eq:two} holds with $(\beta,\theta)=(1/2,1/(32\bar\kappa))$. Paired uses $\kappa_q$. Constant uses $\bar\kappa=1$, hence $\lambda=\etal=qd/2$, $\psi=\Delta/8+\ind_{\{H>1\}}\Delta/16$, $B_F=qs d_m/(2L)+(qd/2)\Vef$, $B_P=\Zg$. They coincide at $q=L$.

For $q=1$ in the general model take $\upsilon_L=\min(1,L/4)$ and
\begin{equation}\label{eq:onerate}
 \begin{aligned}
 \lambda&=d,\quad \etaf=dL/(3\upsilon_L),\quad \etal=d/4,\\
 \psi_b(\lambda)&=\log(\cosh\lambda+b\sinh\lambda)-b\lambda,\qquad
 \psi=\psi_b(\lambda)+\ind_{\{H>1\}}\lambda\etal/4 .
 \end{aligned}
\end{equation}
The conditional oracle log drift is at least $5\Delta/48$, and
\eqref{eq:two} holds with $\beta=5/48$, $\theta=25/9216$.
For $q=1$ the general-model order is minimax under binary richness and \eqref{eq:local}. For paired rows the upper guarantee alone applies in general.
\end{proposition}
\begin{proof}
With conditional means $\mu_i$ and centered proxies $\sigma^2$, $a(p,l,\eta)\ge\min_i\mu_i-\Gamma_\eta(p,\mu-l)$ by optimization. In \eqref{eq:gamma} the linear term averages to zero and Jensen bounds the expected log sum by $\eta^2\sigma^2/2$. Thus downward bias is at most $\eta\sigma^2$ (zero for singletons). Each feasible objective, hence its minimum, is $1$-Lipschitz in sup norm.

\emph{Paired rows.}
Fix the past including $\bar w_t$ and the uniform subset. A purchased row changes $A_t(f_i)-c_t$ or $a_t-Y_{t,j}^{(q)}$ by at most $1/L+1/q$, another by $1/L$. Revealing independent rows in order gives centered conditional-expectation increments of at most these range lengths by averaging over common future rows. Iterating as in Lemma~\ref{lem:paired} gives proxy $\kappa_q/q\le\bar\kappa/q$. Row permutation makes centers subset-independent. Since $\E_{t-1}c_t\ge P_t-\ind_{\{H>1\}}\etal/(4q)$, $\psi$ covers the centered null moment and paid bias after witness compensation. On change monotonicity transfers free bias $\etaf/(4L)=d/4$ to $a_t$. Thus $\E_{t-1}\lstar\ge\lambda(d-d/4-d/8)-\lambda^2\bar\kappa/(2q)=3\Delta/(16\bar\kappa)$. Proxy $\lambda^2\bar\kappa/q=\Delta/(4\bar\kappa)$ gives log negative moment $\le(-3+1)\Delta/(32\bar\kappa)$ at $\beta=1/2$.

\emph{One purchase.}
For $l\in[0,1]^H$, \eqref{eq:gamma} and the range bound for a draw from $P=(p+\mathbf u)/2$ give $a\ge-\ip{\mathbf u}{l}-(2/\eta)\log\sum_iP_i e^{-\eta l_i}\ge\ip p l-\eta/4$ (use exact loss for $H=1$). Put $X=A_t(f_i)-\ip{p_t^g}{\Yt}-b\in[-1-b,1-b]$. The endpoint law with upper mass $(1+b)/2$ is centered with log moment $0\le\psi_b\le\lambda^2/2$. Its chord gives $e^{\lambda X-\psi_b}\le1+\rho X$ by convexity, exact at endpoints, with $\rho=\tanh\lambda/(1+b\tanh\lambda)\in[0,\lambda]$. Predictability gives $\E_{t-1}X\le\delta_t$, hence corrected null moment $\le1+\rho\delta_t\le e^{\lambda\delta_t}$. By \eqref{eq:free} and boundedness the free proxy is $\le\upsilon_L/L$, giving bias $\le d/3$. Drift is $\ge\lambda(d-d/3)-\lambda^2/2-\lambda\etal/4=5\Delta/48$. Range proxy $\lambda^2=\Delta$ thus gives log negative moment $\le-(5/48)^2\Delta/2=-25\Delta/4608$.

These bounds hold at all predictable states under local continuation. By \eqref{eq:paid} the conditional expected fitted log sum on any deterministic $N$ changed blocks is at least $N$ times oracle drift minus $B_P$. Respectively $\lambda/\etaf\le2q/L,3/L$, with $\lambda/\etal\le4$ and $\lambda\le2qd$. Hence $B_F\le6\zeta$, $B_P\le8z$, $\theta>1/400$, as needed including the early phase.
\end{proof}

\textbf{Paid correction.}
For $q=L=1,b=0$, copy a fair bit $A$ across free rules and use paid $(1-A,A)$. From uniform state consecutive ones multiply shifted odds by $e^{\etal}$ until clipping at $e_1$. There $A=1$ gives $c_t=0$, while $A=0$ gives $c_t<1$ since moving toward coordinate two has negative linear and zero divergence derivative. Thus $\E e^{\lambda(A-c_t)}>\cosh\lambda$ for all $\lambda,\etal>0$ at this tied null.

\textbf{Concentration class.}
At $1\le q\le10$ apply \eqref{eq:onerate} to the purchased average (same range and means), giving drift $\ge5d^2/48$, $\beta=5/48$, $\theta=25/(9216q)$. For $q>10$ use
\begin{equation}\label{eq:robust}
 \lambda=qd/32,\qquad \etaf=Ld/8,\qquad \etal=qd/8,\qquad
 \psi=20\lambda^2/q,\qquad \beta=1/4 .
\end{equation}
Since $\etal=4\lambda$ the null proof applies, and free bias gives $\E_{t-1}\lstar\ge\lambda(d-\etaf/L)-\psi=\Delta/128$. Monotonicity and Lemma~\ref{lem:moment} at full rate ($\etaf\ge4\beta\lambda$) give $\log\E_{t-1}e^{-\beta\lstar}\le-\beta\lambda d+\beta\psi+16\beta^2\lambda^2/q+\beta\lambda\etaf/L=-\Delta/1024$, hence $\theta=1/2048$. Both branches give $\theta\ge1/4000$, $B_F\le6\zeta$, $B_P\le8z$ and compensated validity. Section~\ref{sec:cal} at $B=4000$ gives multiplier $400000$, minimax in order under richness and \eqref{eq:local}. Paired rates require the null assumption too. For example, at $L=10$, $d=0.03$ and $q=1,2,5,10$, $\bar\kappa=\kappa_q$ gives $\etaf=0.3$, $\lambda=3/65,3/40,3/25,3/20$ and $\etal=0.015,0.03,0.075,0.15$, respectively. At $\bar\kappa=1$ keep both learning rates and take $\lambda=\etal$.

\subsection{Detection over all finite switch budgets}
\begin{theorem}[Unknown free budget]\label{thm:unknown}
Assume $m\ge2$, binary richness and the local conditions
\eqref{eq:local} of Theorem~\ref{thm:main}. Then validity
through $K_{\max}$ costs the frontier at $K_{\max}$, even for tied-free
delay. For validity on the union of all finite budgets the exact minimax
delay under every contract is $A$ with fresh randomization.
\end{theorem}
\begin{proof}
For a finite maximum use nesting, the policy for $K_{\max}$ and the tied-free
lower bounds. For the union, fix the unrestricted free mixture $Q$ and
suppose $D<\infty$. Take a free list with $n$ entries, use it for $n$ blocks
and splice to $P^0$, retaining the last label. Every list defines a finite
budget null. The mixture is identical to $Q$ through $n$. With the same
finite $B_D$ for all $n$, \eqref{eq:res} gives
$A\le\E_Q(\tau\wedge n)+B_D\Prob_Q(\tau>n)$.
Since $Q$ is a tied-free change at one, $\E_Q\tau\le D$. Send $n$ to
infinity by monotone convergence and vanishing tail. Thus $D\ge A$.
Conversely stop with fresh probability $1/A$ each block. The survival
$(1-1/A)^n\ge(1-n/A)_+$ follows by induction and nonnegativity.
The mean and every surviving conditional residual mean equal $A$.
\end{proof}
% END APPENDIX D

\section{Experimental protocols and results}\label{app:e}
\newcommand{\res}[5]{\begin{table}[!htb]\centering
\caption{#1}\label{tab:#4}
\setlength{\tabcolsep}{2pt}
\begin{tabular*}{\linewidth}{@{\extracolsep{\fill}}#2@{}}
\toprule #3\\\midrule
#5\bottomrule
\end{tabular*}\end{table}}
The ancillary files (\texttt{anc/}) provide the unabridged proofs (\texttt{unabridged\_proofs.pdf}), all $59$ complete tables (\texttt{complete\_tables.pdf}) and full protocols (\texttt{experimental\_protocols.pdf}). We used Python 3.10.11, NumPy 2.2.6, pandas 2.3.3 and SciPy 1.15.3, with PCG64 seeds for A, B and continuous C of $\ev{seedA},\ev{seedB},\ev{seedC}$. Default intervals use linear $2.5$ and $97.5$ percentiles of $\ev{drawsA}$ paired trial resamples, recomputing before rounding. Couple coins by comparing cumulative log charges with one unit exponential per replicate.

\subsection{Experiment A. Known and unknown gaps}\label{sec:expa}
\res{Large-gap ratios of mean delays with paired intervals. Order guides are $\sqrt y/\log(e+y)$ and $R_*=T/\log(e+T)$.}{rrrrr}{$s$ & Guide & $R_*$ & ARL ratio & Deadline ratio}{ratios}{
$5$ & $1.70$ & $2.64$ & $1.282\;[1.277,\, 1.286]$ & $1.04541\;[1.04540,\, 1.04542]$ \\
$20$ & $2.51$ & $4.45$ & $1.657\;[1.650,\, 1.662]$ & $1.13124\;[1.13124,\, 1.13124]$ \\
$80$ & $3.97$ & $7.49$ & $2.522\;[2.505,\, 2.539]$ & $1.06329\;[1.06329,\, 1.06329]$ \\
$320$ & $6.54$ & $12.73$ & $4.246\;[4.211,\, 4.281]$ & $1.01909\;[1.01909,\, 1.01909]$ \\
$1{,}280$ & $11.13$ & $21.96$ & $7.461\;[7.396,\, 7.524]$ & $1.00522\;[1.00522,\, 1.00522]$ \\
$5{,}120$ & $19.36$ & $38.47$ & $13.344\;[13.228,\, 13.456]$ & $1.00138\;[1.00138,\, 1.00138]$ \\
$20{,}480$ & $34.26$ & $68.32$ & $24.081\;[23.874,\, 24.282]$ & $1.00036\;[1.00036,\, 1.00036]$ \\
$81{,}920$ & $61.46$ & $122.72$ & $43.745\;[43.373,\, 44.107]$ & $1.00009\;[1.00009,\, 1.00009]$ \\
}
In Table~\ref{tab:ratios} pair $\ev{trialsA}$ paths per setting with $m=\ev{dictA}$, $L=q=\ev{rowsA}$, $H=1$, $b=z=0$, $d_{\rm hi}=1/16$, $d_{\rm lo}=1/128$ and $Aqd_{\rm hi}^2=256s/5$. Paid loss is $1/2$. Two equal free groups have loss $1/2+d$ with opposite fair perturbations of magnitude $3/32$ at blocks $1,33,65$. All rows repeat. Symmetry permits grouping. Sign reversal pairs the eight histories. Evaluate deterministic tails directly. Use \eqref{eq:mainrates} with the true gap (Oracle), the grid in Appendix~\ref{sec:adapt}, or the opposite gap (Fixed ARL, including schedule). Each ratio compares grid and Oracle under the same contract. For residual waits, condition on survival through $\ev{prefixA}$ tied null blocks and refresh the exponential budget. At $d_{\rm hi}/4$ the large-gap oracle has zero log increment.

\subsection{Ongoing innovations and shared state}\label{sec:fresh}
\res{Ongoing noise. Same and Sum calibrate Separate differently. Ratios use unrounded means. All runs alarmed.}{rlrr}{$s$ & Method & Mean delay in blocks & Mean / Oracle}{freshchange}{
$5$ & Oracle ARL & $1{,}653.8\;[1{,}563.7,\, 1{,}746.7]$ & $1.0000\;[1.0000,\, 1.0000]$ \\
$5$ & Shared ARL & $2{,}081.0\;[1{,}956.9,\, 2{,}208.6]$ & $1.2584\;[1.2463,\, 1.2694]$ \\
$5$ & Same ARL & $2{,}082.0\;[1{,}957.8,\, 2{,}209.8]$ & $1.2589\;[1.2467,\, 1.2701]$ \\
$5$ & Sum ARL & $2{,}576.3\;[2{,}374.6,\, 2{,}785.7]$ & $1.5578\;[1.5173,\, 1.5950]$ \\
$5$ & Oracle DL & $1{,}393.5\;[1{,}390.2,\, 1{,}396.9]$ & $1.0000\;[1.0000,\, 1.0000]$ \\
$5$ & Shared DL & $1{,}301.6\;[1{,}301.5,\, 1{,}301.7]$ & $0.9340\;[0.9318,\, 0.9362]$ \\
$5$ & Separate DL & $1{,}300.9\;[1{,}300.8,\, 1{,}301.0]$ & $0.9335\;[0.9314,\, 0.9357]$ \\
\addlinespace[3pt]
$20$ & Oracle ARL & $3{,}901.8\;[3{,}658.8,\, 4{,}149.9]$ & $1.0000\;[1.0000,\, 1.0000]$ \\
$20$ & Shared ARL & $6{,}452.5\;[5{,}993.6,\, 6{,}922.6]$ & $1.6537\;[1.6365,\, 1.6690]$ \\
$20$ & Same ARL & $6{,}454.1\;[5{,}995.3,\, 6{,}924.3]$ & $1.6541\;[1.6368,\, 1.6694]$ \\
$20$ & Sum ARL & $13{,}847.4\;[12{,}621.1,\, 15{,}094.5]$ & $3.5490\;[3.4503,\, 3.6378]$ \\
$20$ & Oracle DL & $5{,}298.8\;[5{,}290.3,\, 5{,}307.2]$ & $1.0000\;[1.0000,\, 1.0000]$ \\
$20$ & Shared DL & $5{,}418.7\;[5{,}417.8,\, 5{,}419.5]$ & $1.0226\;[1.0211,\, 1.0241]$ \\
$20$ & Separate DL & $5{,}413.5\;[5{,}412.4,\, 5{,}414.6]$ & $1.0217\;[1.0202,\, 1.0231]$ \\
\addlinespace[3pt]
$80$ & Oracle ARL & $7{,}651.5\;[7{,}144.3,\, 8{,}166.1]$ & $1.0000\;[1.0000,\, 1.0000]$ \\
$80$ & Shared ARL & $19{,}447.7\;[17{,}769.9,\, 21{,}146.6]$ & $2.5417\;[2.4874,\, 2.5891]$ \\
$80$ & Same ARL & $19{,}449.3\;[17{,}771.7,\, 21{,}148.2]$ & $2.5419\;[2.4876,\, 2.5893]$ \\
$80$ & Sum ARL & $64{,}840.8\;[58{,}740.4,\, 71{,}035.1]$ & $8.4743\;[8.2221,\, 8.6952]$ \\
$80$ & Oracle DL & $19{,}568.4\;[19{,}552.3,\, 19{,}585.1]$ & $1.0000\;[1.0000,\, 1.0000]$ \\
$80$ & Shared DL & $20{,}497.9\;[20{,}484.8,\, 20{,}510.9]$ & $1.0475\;[1.0471,\, 1.0478]$ \\
$80$ & Separate DL & $20{,}459.3\;[20{,}445.8,\, 20{,}472.9]$ & $1.0455\;[1.0453,\, 1.0458]$ \\
\addlinespace[3pt]
$320$ & Oracle ARL & $14{,}811.8\;[13{,}932.0,\, 15{,}746.6]$ & $1.0000\;[1.0000,\, 1.0000]$ \\
$320$ & Shared ARL & $63{,}540.4\;[58{,}405.2,\, 68{,}988.8]$ & $4.2898\;[4.1898,\, 4.3828]$ \\
$320$ & Same ARL & $63{,}541.6\;[58{,}406.3,\, 68{,}989.9]$ & $4.2899\;[4.1899,\, 4.3829]$ \\
$320$ & Sum ARL & $292{,}884.3\;[268{,}446.6,\, 318{,}734.5]$ & $19.7737\;[19.2571,\, 20.2538]$ \\
$320$ & Oracle DL & $75{,}197.2\;[75{,}165.6,\, 75{,}229.6]$ & $1.0000\;[1.0000,\, 1.0000]$ \\
$320$ & Shared DL & $76{,}462.0\;[76{,}431.5,\, 76{,}493.6]$ & $1.0168\;[1.0167,\, 1.0169]$ \\
$320$ & Separate DL & $76{,}408.3\;[76{,}377.7,\, 76{,}440.2]$ & $1.0161\;[1.0160,\, 1.0162]$ \\
\addlinespace[3pt]
$1{,}280$ & Oracle ARL & $28{,}666.6\;[26{,}889.4,\, 30{,}430.8]$ & $1.0000\;[1.0000,\, 1.0000]$ \\
$1{,}280$ & Shared ARL & $215{,}390.8\;[196{,}964.5,\, 233{,}729.7]$ & $7.5136\;[7.3235,\, 7.6811]$ \\
$1{,}280$ & Same ARL & $215{,}392.4\;[196{,}966.1,\, 233{,}731.6]$ & $7.5137\;[7.3235,\, 7.6812]$ \\
$1{,}280$ & Sum ARL & $1{,}285{,}144.2\;[1{,}174{,}012.8,\, 1{,}395{,}706.6]$ & $44.8306\;[43.6549,\, 45.8676]$ \\
$1{,}280$ & Oracle DL & $296{,}448.7\;[296{,}386.7,\, 296{,}511.3]$ & $1.0000\;[1.0000,\, 1.0000]$ \\
$1{,}280$ & Shared DL & $297{,}853.3\;[297{,}792.4,\, 297{,}916.2]$ & $1.0047\;[1.0047,\, 1.0048]$ \\
$1{,}280$ & Separate DL & $297{,}796.6\;[297{,}735.4,\, 297{,}859.6]$ & $1.0045\;[1.0045,\, 1.0046]$ \\
}
In Table~\ref{tab:freshchange} perturb every block at $d=1/16$ ($\ev{freshN}$ paired trials). Keep $m,L,q,A$ and use $x_j=4^j\in[1,256s/5]$, masses proportional to $(1+\log x_j)^{-2}$ and $\lambda_j=qd_j/80$, $\eta_{f,j}=12\lambda_j$, $\psi_j=20\lambda_j^2/q$. Shared uses Algorithm~\ref{alg:audit}. Separate updates learner $j$ by fraction $w_{t,j}/\bar w_t$ under joint clipping and fully under Deadline (DL). Both grids use $(t+e^{-B_F}R_t)/2$ for DL, Oracle pure evidence. For ARL put $B_F=s\log(m+1)/12$. Lemma~\ref{lem:path} charges $B_F$ per separate vector by telescoping over witness segments, hence $B=N_gB_F$ for Sum with $N_g$ scales. Same borrows Shared's $B=B_F$ without a certificate. Use $a=\log(e+y/(1+\sqrt y))/2$, $h=1\vee(B/a)$, $C=1\vee(2Ae^a/h)$ and hazard $1/(2Ae^a)$. Oracle uses $h=1\vee(\sqrt y/3)$, $C=1\vee(Ae^{B_F/h}/h)$ and no extra hazard.

On rotating nulls ($u=1$, else $0$), swap means $1/2,3/4$ by parity of $\floor{(t-1)s/\ceil{2A}}$, keeping noise and paid loss. Count alarms through $\ceil{2A}$. Seed $30$-bit words by $1024(702027+2s+u)+i$ for replicate $i\ge0$, budgets by $(702027,s,u)$ and $4096$ paired resamples by $(702027,89,s,u)$. For the $s=20$ change use $(602027,88)$ for budgets then $65536\times512$ time-major binary int8 draws before continuing. Bootstrap the short panel with $(602027,89)$.

\subsection{Positive minima}\label{sec:minima}
With $m=4096$, $L=q=96$, $H=1$, $b=z=0$, $s=\ev{phaseRuns}$, $\bar d=1/16$, $x_{\max}=4^{13}$, keep the grid through $j=13$. Evaluate deterministic free and paid losses $1/2+d,1/2$ at powers of two from $1$ to $2^{26}$ in $x$, replacing $2^7,2^{14}$ by $y^{1/4},S$ and inserting $S/R_*$. Ordinary takes $h_0=\sqrt y,C_0=Ae^{B_F/h_0}$ without extra hazard. Clocked takes $a=\log(80R_*)$, $h_1=B_F/a,C_1=2Ae^a/h_1$ and hazard $1/(2Ae^a)$. For $Z=1\vee(\Rtil_t/C_1)$, Clocked uses the smaller clipping charge $\log(Z)/(2h_1)\le\log((1+Z)/2)/h_1$. Use Clocked through $S/R_*$, then Ordinary. Share $\ev{phaseN}$ exponential draws (seed $702028$). Maximize mean delay relative to $B_\infty(d)$ or Oracle over $x\ge x_-$, repeating in each of $4096$ paired resamples with seed $(702028,1)$.

\subsection{Scaling and list exhaustion}
In panels A and C of Figure~\ref{fig:scale} use \eqref{eq:iidrate} at $L=10$, $m=H=4$, $b=0$, $A=10^7$, $d=0.03$. Free bits are independent fair, the paid winner has mean $1/2-d$, others are fair or follow \eqref{eq:hidden}. Hold the winner fixed for free sweeps and $s=16$ for paid sweeps. Rotate every $512$ blocks retaining the final winner, or use $J+1$ independent uniform labels and posterior resets above $H^{-1/3}$, retaining repeated labels. Couple purchases by prefixes of a shared uniform permutation and share winning innovations across identities. Use SplitMix64 finalization with seed $4272027$, indexed by replicate, block and draw. Identifier ranges start at $0,10000,100000,200000,300000,400000,500000$ for ablation, scaling, prefixes, continuations, variance, null and change respectively. Fit log slopes with intercept using adjacent mean increments versus the smaller run count or extreme-run differences versus $q$. Refit on $\ev{nboot}$ joint multinomial resamples (seed $20270121$).

\subsection{Experiment B. Independent rows}\label{sec:expb}
Enumerate ordered outcomes by multiplying \eqref{eq:affine} and averaging over the three atoms per prior using rational arithmetic. For the binary comparison draw a fresh atom of $\nu_0$ or $\nu_1$ per block, then independent rows given that atom. Couple laws by shared uniforms. All primary binary runs were censored at $\ev{horizonB}$ blocks. The separate diagnostic crosses $\ev{diagB}$ without a saturation fallback. For tied changes pair $\ev{trialsB}$ paths across gaps. Paid loss is $1/2$ and free losses $1/2+d\pm U$ with independent row draws, $U=0$ except for probability $1/2048$ split equally between $\pm1/4$. From zero cross $A=10^{\ev{expB}}$ with $R_t=(1+R_{t-1})\exp(L\min(1,Ld^2)\widehat Q_t/128)$ using Proposition~\ref{prop:tie}. Fit log mean delay on $\log d$ with intercept, optionally dividing first by $\log[1+A(1-e^{-I_{\rm tie}/256})]$. For dependence tests use $m=H=1$, $K=J=b=0$, $d=0.09$, $C=A=512$, $h=1$ and $\ev{nnull}$ paired trials per law and hypothesis. Compare \eqref{eq:iidrate} with the concentration-class extension following Proposition~\ref{prop:rates}, which applies \eqref{eq:onerate} to the purchased average at $q=2,8$ and uses \eqref{eq:robust} at $q=16$.

\subsection{Matched controls and disjoint windows}\label{sec:matching}
For Table~\ref{tab:controls} use $q=L=H=1$, $m=4$, $b=0$, $d=0.09$ and $A=10^7$. Use paired streams of free bits of mean $1/2$ and paid bits of mean $0.41$. Use \eqref{eq:onerate} at $(\lambda,\etaf,\etal)=(0.09,0.12,0.0225)$, $\psi=\log\cosh\lambda$, $h=1\vee\sqrt{B_F}$. Compare interpolation, damping with $\bar w_t=1$ and full retention at $C=(A/h)e^{B_F/h}$, also full retention at $C_*$ from Proposition~\ref{prop:fixed-a}. All $\ev{nwin}$ streams per cell stopped within $1{,}500{,}000$ blocks.
Under the rotating null the paid rule and one free witness have loss $0$ and the other three free rules have loss $1$. Cycle through witnesses $1,2,3,4$ in $64$-block segments and retain the final witness after $s$ segments.
Survival is $\exp(-\sum_{t\le65536}U_t/h)$.

For Windows (Table~\ref{tab:windows}) require minimum cumulative free loss over paths with at most $\ev{wK}$ internal switches minus paid total to reach $\ev{cutoff}$ in $w=\ev{width}$ blocks.
With independent, identically distributed changed blocks and an independent $1/2$ trigger on each pass, the number of disjoint windows until alarm is geometric with mean $2/p_{\rm pass}$, where $p_{\rm pass}$ is the pass probability.
Estimate $\widehat D_{\rm win}=2w/\widehat p_{\rm pass}$ from full first windows even after online alarms ($\ev{passes}$ passes in $\ev{nwin}$ streams). Recompute savings on $\ev{winboot}$ paired resamples (seed $\ev{wseed}$).
The null ARL certificate allows adaptive dependence by conditional iteration.

\begin{samepage}
\noindent\textbf{ARL certificate.} Of the first $j$ windows, $N_j$ have over $\ev{wK}$ internal witness switches, so $N_j\le\lfloor1023/28\rfloor=36$.\\
Given the past, Hoeffding's bound for the witness gives $\Pr(\text{pass and no excess})\le p:=\exp[-\ev{cutoff}^2/(2\cdot\ev{width})]$.\\
The independent $1/2$ trigger gives $\E_\infty[2^{N_j}\ind{\tau>jw}]\ge(1-p/2)^j$ by induction, doubling the weight on excess.\\
Summing survival probabilities yields $\E_\infty\tau\ge 2^{-36}\cdot 2\cdot\ev{width}/p\approx 3.65\times10^{10}>10^7$ \citep{hoeffding}.
\par\end{samepage}
\res{Matched comparisons at $s=1024$. Savings use comparator means as denominators and paired intervals.}{lrrr}{Comparator & Mean delay & Blocks saved & Reduction (\%)}{windows}{
Fixed, $C_*$ & $45{,}274\;[43{,}886,\, 46{,}691]$ & $12{,}740\;[12{,}293,\, 13{,}194]$ & $28.14\;[27.91,\, 28.36]$ \\
ARL Windows & $56{,}581\;[56{,}032,\, 57{,}171]$ & $24{,}047\;[22{,}930,\, 25{,}169]$ & $42.50\;[40.69,\, 44.29]$ \\
}
\subsection{Delayed onset}\label{sec:stress}
In Table~\ref{tab:delayed} keep these rates with $K=J=0$. Give $f_1$, the remaining identical free rules and the paid rule losses $(X,1-X,X)$ for fresh fair $X$. In Held, once the fixed update assigns $f_1$ zero mass, supply zeros to all rules through $T_0$. Retain every prefix. From $\nu=T_0+1$ use $(X,Z,1-X)$ with independent fresh $X,Z\sim\Be(0.545)$. Average $(\tau-\nu+1)_+$ over $\ev{futures}$ paired continuations then $\ev{histories}$ histories, computing standard errors (SEs) across histories after pairing differences. No prefix alarm or censoring occurred.
\res{Delay after a fair or held prefix, in blocks (SE). Hit counts histories reaching the fixed boundary by $T_0$, End those at it at $T_0$. Savings subtract Algorithm~\ref{alg:audit} from Fixed $C_*$, first with separate caps and then at common $C_*$.}{rlrrrrrrrr}{$m$ & Prefix & $T_0$ & Hit & End & Alg.~1 & Fixed $C_*$ & Alg.~1 at $C_*$ & Saved & Same cap}{delayed}{
$4$ & Fair & $0$ & $0$ & $0$ & $3{,}433.6\,(11.3)$ & $4{,}367.0\,(18.3)$ & $3{,}459.7\,(11.5)$ & $933.4\,(10.5)$ & $907.4\,(10.4)$ \\
$4$ & Fair & $2{,}000$ & $255$ & $14$ & $3{,}233.8\,(13.1)$ & $4{,}239.1\,(18.2)$ & $3{,}262.0\,(13.4)$ & $1{,}005.3\,(12.0)$ & $977.1\,(11.9)$ \\
$4$ & Fair & $10{,}000$ & $256$ & $15$ & $3{,}226.5\,(12.9)$ & $4{,}235.1\,(18.2)$ & $3{,}254.1\,(13.0)$ & $1{,}008.6\,(11.9)$ & $981.0\,(11.9)$ \\
$4$ & Held & $0$ & $0$ & $0$ & $3{,}433.6\,(11.3)$ & $4{,}367.0\,(18.3)$ & $3{,}459.7\,(11.5)$ & $933.4\,(10.5)$ & $907.4\,(10.4)$ \\
$4$ & Held & $2{,}000$ & $255$ & $255$ & $3{,}278.7\,(11.4)$ & $4{,}204.5\,(18.2)$ & $3{,}306.0\,(11.5)$ & $925.8\,(10.6)$ & $898.5\,(10.5)$ \\
$4$ & Held & $10{,}000$ & $256$ & $256$ & $3{,}280.2\,(11.2)$ & $4{,}203.9\,(18.2)$ & $3{,}307.8\,(11.3)$ & $923.7\,(10.7)$ & $896.1\,(10.6)$ \\
\addlinespace[3pt]
$64$ & Fair & $0$ & $0$ & $0$ & $3{,}729.3\,(13.3)$ & $4{,}555.6\,(18.3)$ & $4{,}063.2\,(14.3)$ & $826.2\,(9.4)$ & $492.4\,(8.1)$ \\
$64$ & Fair & $2{,}000$ & $234$ & $8$ & $3{,}487.6\,(17.6)$ & $4{,}449.3\,(18.8)$ & $3{,}820.5\,(18.2)$ & $961.6\,(15.1)$ & $628.8\,(14.8)$ \\
$64$ & Fair & $10{,}000$ & $256$ & $7$ & $3{,}472.8\,(17.2)$ & $4{,}458.2\,(18.6)$ & $3{,}805.9\,(17.4)$ & $985.3\,(15.7)$ & $652.2\,(15.3)$ \\
$64$ & Held & $0$ & $0$ & $0$ & $3{,}729.3\,(13.3)$ & $4{,}555.6\,(18.3)$ & $4{,}063.2\,(14.3)$ & $826.2\,(9.4)$ & $492.4\,(8.1)$ \\
$64$ & Held & $2{,}000$ & $234$ & $234$ & $3{,}558.5\,(14.7)$ & $4{,}388.3\,(18.3)$ & $3{,}890.3\,(15.6)$ & $829.8\,(12.0)$ & $498.0\,(11.6)$ \\
$64$ & Held & $10{,}000$ & $256$ & $256$ & $3{,}576.5\,(13.2)$ & $4{,}377.6\,(18.0)$ & $3{,}909.6\,(14.0)$ & $801.1\,(9.2)$ & $468.0\,(8.2)$ \\
\addlinespace[3pt]
$256$ & Fair & $0$ & $0$ & $0$ & $3{,}879.5\,(14.4)$ & $4{,}768.6\,(18.6)$ & $4{,}402.3\,(15.5)$ & $889.1\,(8.9)$ & $366.2\,(7.0)$ \\
$256$ & Fair & $2{,}000$ & $228$ & $7$ & $3{,}635.3\,(18.6)$ & $4{,}692.8\,(19.7)$ & $4{,}150.8\,(19.7)$ & $1{,}057.6\,(16.4)$ & $542.0\,(16.0)$ \\
$256$ & Fair & $10{,}000$ & $255$ & $6$ & $3{,}617.6\,(18.0)$ & $4{,}711.4\,(19.9)$ & $4{,}138.3\,(18.7)$ & $1{,}093.8\,(17.3)$ & $573.1\,(16.3)$ \\
$256$ & Held & $0$ & $0$ & $0$ & $3{,}879.5\,(14.4)$ & $4{,}768.6\,(18.6)$ & $4{,}402.3\,(15.5)$ & $889.1\,(8.9)$ & $366.2\,(7.0)$ \\
$256$ & Held & $2{,}000$ & $228$ & $228$ & $3{,}704.8\,(15.9)$ & $4{,}608.3\,(19.1)$ & $4{,}220.1\,(17.2)$ & $903.5\,(13.1)$ & $388.3\,(12.1)$ \\
$256$ & Held & $10{,}000$ & $255$ & $255$ & $3{,}725.2\,(14.2)$ & $4{,}591.0\,(18.8)$ & $4{,}242.8\,(15.6)$ & $865.8\,(9.1)$ & $348.1\,(7.3)$ \\
\addlinespace[3pt]
$1{,}024$ & Fair & $0$ & $0$ & $0$ & $4{,}023.4\,(15.5)$ & $5{,}011.0\,(19.0)$ & $4{,}744.1\,(16.3)$ & $987.6\,(8.6)$ & $266.9\,(6.3)$ \\
$1{,}024$ & Fair & $2{,}000$ & $226$ & $7$ & $3{,}775.7\,(19.5)$ & $4{,}951.5\,(20.9)$ & $4{,}492.7\,(20.2)$ & $1{,}175.7\,(17.9)$ & $458.8\,(16.8)$ \\
$1{,}024$ & Fair & $10{,}000$ & $252$ & $5$ & $3{,}761.4\,(18.8)$ & $4{,}990.8\,(21.5)$ & $4{,}480.5\,(19.8)$ & $1{,}229.4\,(18.9)$ & $510.4\,(18.0)$ \\
$1{,}024$ & Held & $0$ & $0$ & $0$ & $4{,}023.4\,(15.5)$ & $5{,}011.0\,(19.0)$ & $4{,}744.1\,(16.3)$ & $987.6\,(8.6)$ & $266.9\,(6.3)$ \\
$1{,}024$ & Held & $2{,}000$ & $226$ & $226$ & $3{,}843.5\,(17.1)$ & $4{,}860.5\,(19.9)$ & $4{,}562.5\,(17.8)$ & $1{,}017.0\,(14.4)$ & $298.0\,(12.9)$ \\
$1{,}024$ & Held & $10{,}000$ & $252$ & $252$ & $3{,}866.4\,(15.6)$ & $4{,}837.3\,(19.5)$ & $4{,}584.4\,(16.5)$ & $971.0\,(9.2)$ & $253.0\,(7.2)$ \\
}

\subsection{ACS cohorts, plans and predictors}\label{sec:protocol}
Use unweighted one-year ACS person records in file order \citep{census}. Develop in California, Florida, New York and Texas (household IDs unavailable), then evaluate the other $47$ jurisdictions. Fix the Income features and training choice before evaluation. The annual samples are cross sections. Remote Work predicts code $11$ among transportation codes $1$--$12$. Income predicts nominal personal income above $\$50{,}000$ for age $>16$, income $>100$, positive usual hours and person weight $\ge1$. Within task and jurisdiction let $B_{\rm tr}$ be the minimum eligible count across $2019,2021,2022,2023$ divided by $40$ and floored. Train on the first $10B_{\rm tr}$ per year. Remove remaining training-household members. For remaining counts $N_y$, take $T=5\min_y\floor{N_y/50}$ ten-person blocks per year, evaluating $2019,2021$.

Buy one uniform row per training block. For plans $0$--$63$ use PCG64 entropy $(20261231,\chi_1,\chi_2,1,\mathrm{id})$ with uppercase jurisdiction character codes $\chi_i$. In evaluation keep the first draw and shuffle the other nine positions with purpose code $5$ replacing $1$. Use the first $q$ positions to buy rows. Share permutations across budgets, years and rules. Use shared exponential clocks from $(20270122,\chi_1,\chi_2)$. Record alarm by $T$, restricted wait $\tau\wedge T$ and $q$ times that wait. On a fixed stream the conditional survival for capped coins is $\exp(-\sum_{i=1}^t U_i/h)$. For integrated rates subtract final survival from one and sum survival at $0,\ldots,T-1$ for restricted mean wait.

\textbf{Free rules.}
On age, sex, race and marital status use histogram boosting ($55$ rounds, $15$ leaves maximum, minimum $40$ cases, seed $41$, no early stopping), standardized logistic regression ($400$ iterations maximum), a clipped tree correction with discounted past block residuals, and online logistic initialized from the second fit (standardized inputs clipped at four deviations, mean gradient step $0.1$ including intercept). Add their lagged Brier leader (first tie, both discounts $0.98$), tree refits every $10000$ rows on up to $40000$ preceding cases and demographic means shrunk toward the Laplace global mean with weight $20$.

\textbf{Paid rules.}
Remote shrinks occupation groups (code divided by $100$ and floored) toward the Laplace global rate with weight $20$. Average detailed occupation and group by income by schooling predictions, each shrunk to group with weight $10$. Cut income in thousands at $0,25,50,75,100,150$ and schooling at $16,19,21,22$, ties upward. Income uses sparse logistic regression on five-year age bins, sex, their interaction, race, marital status, occupation group and detail, education, hours bins (cuts $20,30,35,40,41,45,50,60$) and intercept. Start at zero with unit accumulators. Add squared residual to each active accumulator and step by rate times residual over its updated square root. Minimize frozen loss equally over development jurisdictions, years and first eight plans, preferring lower rates then fewer passes. This selects $0.2$ and four passes on the same purchases. Raw is unclipped. Frozen and Adaptive clip within $0.35$ of the fifth free prediction. Only Adaptive updates after all ten predictions, using purchase-order counts or raw pre-block residuals with persistent accumulators.

\subsection{Experiment C. Paired replays}\label{sec:expc}
Use $m=7,H=1,K=1,J=0,b=0.0025,d=0.03$. Annual Deadline uses $q=10,A=T/0.04$. Average over paired plans then jurisdictions, resampling jurisdictions jointly $\ev{bootACS}$ times (seed $\ev{seedACS}$). Continuous monitoring retains state with $q=L=10,A=2T/0.04$. A refits annually, B keeps the $2019$ predictors and skips the $2021$ training prefix. Halve $d_j$ from $1/4$ while $Aqd_j^2\ge1$, using the prior in Appendix~\ref{sec:fresh}. Take $\lambda_j=5d_j,\eta_{f,j}=10d_j,\psi_j=\lambda_j^2/20,B_F=\log8$. Cross $A$ with $R_t/8$ (Pure) or $(t+R_t/8)/2$ (Half). Shared uses $C=0$, Separate one learner per scale. For each pair surviving year one charge $(\tau-T)\wedge T$. Resample jurisdictions with plans intact $4096$ times (seed $602019$), recomputing common denominators.
For Income B with pure evidence, Shared and Fixed recorded $916$ and $731$ second-year alarms among $1{,}426$ common survivors, a lift of $100(916-731)/1426\approx12.97$~pp (Ancillary Table~S12). Table~\ref{tab:acs} reports marginal counts over all plans.

\section{Extended Related Work}\label{app:related}

\textbf{Delay and early survival.}
In the classical known-law setting, Page's cumulative sum rule \citep{page1954continuous} minimizes worst conditional delay \citep{lorden1971procedures,moustakides1986optimal}. \citet{pollak1985optimal} averages over histories surviving to each possible onset. We take the worst such history and separately control the null probability of reaching it. Information bounds relate delay to the rate of distinguishing laws \citep{lai1998information,tartakovsky2014sequential,xie2021sequential}. Moving anomalies can change affected sensors after onset \citep{rov}. Here a free minimizer can also switch before onset while the gain stays below tolerance. Mixing these paths can reproduce changed observations.

Fixed-horizon protection limits how many early alarms a long mean can conceal \citep{yakir}. In a countable composite model, \citet{ramdas2026arl} separates optimal delays under ARL, added horizon protection and strong e-detectors. Our continuous transition from ARL to Deadline raises the free switching cost while leaving the paid term unchanged. Corollary~\ref{cor:collapse} quantifies the loss of early survival required for the square-root rate. Theorem~\ref{thm:det} shows why randomization matters even at full feedback and fixed gap. Under binary richness a null can reproduce short deterministic paths.

\textbf{Tracking and adaptation.}
Online learners bound regret against experts \citep{cesabianchi2006prediction}. Fixed Share allows switches \citep{herbster1998tracking}, mixing past posteriors exploits recurrence \citep{bousquet2002tracking}, and data-dependent and minimax bounds quantify tracking costs \citep{lz,gk}. \citet{mp2024} use expert tracking for score-based detection. Our free witness controls false alarms and our paid winner controls delay. Full steps can spend witness budget on blocks that barely affect alarms (Proposition~\ref{prop:fixed}). Algorithm~\ref{alg:audit} sets rates predictably and bases retention on realized evidence. Table~\ref{tab:controls} compares updates at matched caps.

Adaptive regret measures excess loss on each interval \citep{hazan2009efficient,adamskiy2016closer}. Strongly adaptive bounds scale with its length \citep{daniely2015strongly}. Theorem~\ref{thm:adapt} compares one rule to a known-gap oracle. A later weak signal on the same list limits survivors' waits and constrains detection of the earlier strong signal.

\textbf{Sequential evidence.}
Sequential tests stop at boundary crossings \citep{wald1945sequential}. Confidence sequences give simultaneous coverage \citep{howard2021time}. E-values admit averaging \citep{vovk2021evalues} and support safe testing under optional continuation \citep{grunwald2024safe,ramdas2023game}. Bounded betting \citep{waudbysmith2024estimating} motivates the exponential chord calibration in Appendix~\ref{sec:matching}. At $b=0$ the linear bet bounds the normalized exponential from above. A concentration bound certifies the disjoint windows \citep{hoeffding}.

The Shiryaev--Roberts recursion adds a start at every observation \citep{shiryaev,roberts}. E-detectors bound expected null evidence at stopping by expected monitoring time \citep{shin2024edetectors}. \citet{saha2026common} aggregate across starts before minimizing over a common no-change distribution. Algorithm~\ref{alg:audit} pools evidence across starts and scales, charging the shared free state once per segment. Table~\ref{tab:freshchange} shows the cost of separate charges. The unabridged proofs in the ancillary files cover exact paths, nested reports and terminal tests with reference estimation.

\textbf{Polynomial separation.}
\citet{ramdas2026testability} connects finite-block separation to sequential testability and detection for i.i.d.\ streams. In Theorem~\ref{thm:sampling} row laws may vary predictably between blocks. The conditional score mean must keep the required sign. Row independence makes it polynomial in row probabilities with degree at most $L$. Part (c) combines rational sign approximations \citep{newman1964rational} by clearing positive denominators as in the conjunction construction of \citet{beigel1995pp}. On \eqref{eq:affine} a separator sign-represents two intersecting majorities, requiring logarithmically many rows \citep[Thm.~1.10]{sherstov2013}.

In unseen-symbol estimation approximation bounds differences between targets under moment-matched priors \citep{wu2019chebyshev}. Here opposite risk inequalities can give identical two-row probabilities (exact enumeration in the ancillary files). Even after separation, part (d) gives mixtures close enough to force nearly full-horizon delay. For tied changed risks Proposition~\ref{prop:tie} measures heterogeneity across independent halves and isolates the fourth-power regime.

\textbf{Predictive monitoring and acquisition.}
Dataset-shift tests detect distributional changes \citep{rabanser2019failing}. Risk monitoring asks whether they harm a predictor \citep{podkopaev2022tracking}. Our purchase decision depends on a gain that can stay fixed as both risks move. Active testing allocates labels to estimate performance \citep{kossen2021active}, while active statistical inference uses predictions to guide costly measurements \citep{zrnic2024active}. Variable importance compares optimal prediction across information sets \citep{williamson2023general}. We compare specified banks over time, revealing all paid losses on a purchased row. Theorem~\ref{thm:main} permits adaptive purchases in the converse and attains the rate by sampling rows uniformly. The Census replays pair plans across policies on public microdata \citep{census}, including an income task informed by \citet{ding2021retiring}.

\end{document}